\documentclass[10pt,a4paper]{article}
\pdfoutput=1

\usepackage{cmap}
\usepackage[top=0.88in, bottom=0.88in, left=0.92in, right=0.92in]{geometry}
\usepackage[T1]{fontenc}
\usepackage[utf8]{inputenc}
\usepackage{lmodern}
\usepackage{microtype}
\usepackage{amsmath,amssymb}
\usepackage{booktabs}
\usepackage{multirow}
\usepackage{array}
\usepackage{xcolor}
\usepackage{graphicx}
\usepackage{enumitem}
\usepackage{titlesec}
\usepackage{fancyhdr}
\usepackage{placeins}
\usepackage[font=small,labelfont=bf,labelsep=period]{caption}
\usepackage[numbers,sort&compress]{natbib}
\usepackage[colorlinks=true,linkcolor=citeblue,citecolor=citeblue,urlcolor=citeblue,pdftitle={Scaling Physical Intelligence through Verifiable Experience},pdfauthor={Synthoid.ai Physical Intelligence Research Team}]{hyperref}

\definecolor{pureblack}{HTML}{000000}
\definecolor{brandblue}{HTML}{0052A2}
\definecolor{citeblue}{HTML}{0052A2}
\definecolor{accentblue}{HTML}{0052A2}
\definecolor{tocred}{HTML}{0052A2}
\definecolor{inkblack}{HTML}{111827}
\definecolor{tbdred}{HTML}{B91C1C}
\definecolor{mutedgray}{HTML}{64748B}
\newcommand{\tbd}[1]{\textcolor{mutedgray}{Ongoing}}
\AtBeginDocument{\color{pureblack}}

\makeatletter
\renewcommand*\@pnumwidth{1.85em}
\renewcommand*\@tocrmarg{2.65em}
\newcommand{\blacktocleaders}{\leaders\hbox{$\m@th\mkern 4.5mu\hbox{\textcolor{pureblack}{.}}\mkern 4.5mu$}\hfill}

\renewcommand*\l@section[2]{%
  \ifnum \c@tocdepth >\z@
    \addpenalty\@secpenalty
    \addvspace{10.5pt \@plus 1.5pt}%
    \setlength\@tempdima{1.8em}%
    \begingroup
      \parindent \z@ \rightskip \@pnumwidth
      \parfillskip -\@pnumwidth
      \leavevmode \bfseries
      \advance\leftskip\@tempdima
      \hskip -\leftskip
      \textcolor{tocred}{#1}\nobreak\hfill\nobreak\hb@xt@\@pnumwidth{\hss\textbf{\textcolor{pureblack}{#2}}}\par
      \vspace{2.5pt}%
    \endgroup
  \fi}
\renewcommand*\l@subsection[2]{%
  \ifnum \c@tocdepth >1\relax
    \vskip 4.2pt \@plus 0.8pt
    \begingroup
      \leftskip 1.8em\relax
      \rightskip \@tocrmarg
      \parfillskip -\@tocrmarg
      \parindent \z@\relax\@afterindenttrue
      \interlinepenalty\@M
      \leavevmode
      \@tempdima 2.4em\relax
      \advance\leftskip \@tempdima \null\nobreak\hskip -\@tempdima
      {\normalfont\color{tocred}#1}\nobreak\blacktocleaders\nobreak\hb@xt@\@pnumwidth{\hss\normalfont\color{pureblack}#2}\par
    \endgroup
  \fi}
\renewcommand*\l@subsubsection[2]{%
  \ifnum \c@tocdepth >2\relax
    \vskip 3.2pt \@plus 0.6pt
    \begingroup
      \leftskip 4.2em\relax
      \rightskip \@tocrmarg
      \parfillskip -\@tocrmarg
      \parindent \z@\relax\@afterindenttrue
      \interlinepenalty\@M
      \leavevmode
      \@tempdima 3.2em\relax
      \advance\leftskip \@tempdima \null\nobreak\hskip -\@tempdima
      {\normalfont\color{tocred}#1}\nobreak\blacktocleaders\nobreak\hb@xt@\@pnumwidth{\hss\normalfont\color{pureblack}#2}\par
    \endgroup
  \fi}
\makeatother

\setlist[itemize]{leftmargin=1.6em, itemsep=2.2pt, topsep=3.5pt}
\setlist[enumerate]{leftmargin=1.6em, itemsep=2.6pt, topsep=3.5pt}

\titleformat{\section}{\large\bfseries\color{inkblack}}{\thesection}{0.8em}{}
\titleformat{\subsection}{\normalsize\bfseries\color{inkblack}}{\thesubsection}{0.7em}{}
\titleformat{\subsubsection}{\normalsize\bfseries\color{inkblack}}{\thesubsubsection}{0.6em}{}
\titlespacing*{\section}{0pt}{16.5pt plus 3pt minus 2pt}{6.0pt plus 1pt}
\titlespacing*{\subsection}{0pt}{13.0pt plus 2.5pt minus 1.5pt}{4.5pt plus 1pt}
\titlespacing*{\subsubsection}{0pt}{9.5pt plus 2pt minus 1pt}{3.0pt}
\titlespacing*{\paragraph}{0pt}{6.5pt plus 1.5pt minus 1pt}{0.6em}

\begin{document}
\thispagestyle{empty}
\vspace*{-18pt}

{\noindent\includegraphics[height=11.2pt]{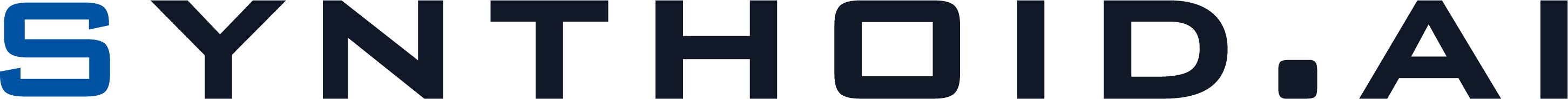}\hfill{\small\textcolor{mutedgray}{\today}}\par}
\vspace{4pt}
\noindent{\color{brandblue}\rule{0.22\linewidth}{1.1pt}}{\color{mutedgray!45}\rule{0.78\linewidth}{0.5pt}}\par
\vspace{8pt}

{\noindent\raggedright\hyphenpenalty=10000\exhyphenpenalty=10000\fontsize{16.0}{20.0}\selectfont\bfseries\color{brandblue} Scaling Physical Intelligence through Verifiable Experience\par}
\vspace{8pt}

{\noindent\fontsize{10.5}{13.5}\selectfont\bfseries\color{pureblack}Synthoid.ai Physical Intelligence Research Team\par}
\vspace{4pt}
{\noindent\small\color{pureblack}Project Page:~\href{https://www.synthoid.cn/verifiable-experience-rsi/}{https://www.synthoid.cn/verifiable-experience-rsi/}\par}

\vspace{12pt}

{\noindent\normalsize\color{pureblack}\textbf{Abstract:} Deploying physical intelligence in the real world faces a practical dilemma.
End-to-end policies demand massive demonstration data whenever tasks change, whereas running frontier models live in the control loop introduces latency and recurring API bills that are untenable for customers.
We address both bottlenecks by front-loading frontier-model exploration into parallel simulation.
By \emph{scaling verifiable experience} offline, our system turns open-ended model reasoning into reliable local policies that run on-device with lightweight perception models, requiring zero cloud inference at deployment.
To ensure this simulated experience transfers to the real world, we introduce a closed-loop Recursive Self-Improvement (RSI) pipeline.
It first reconstructs physics-calibrated simulation scenes from real captures.
Within these scenes, an agent evolves policies using only hardware-available sensors under injected noise, blocking privileged simulator shortcuts.
Converged policies then deploy Zero-Shot onto physical hardware without rewrites.
In turn, real-world rollouts form a closed experience loop that enables the agent to continuously self-improve the system.
What generalizes in this paradigm is the self-improving loop itself, not a single universal policy: given any verifiable environment, the same RSI engine rapidly discovers high-performing controllers without demonstrations.
It reaches 100.0\% on LIBERO (87.7\% on LIBERO-Plus, 87.6\% on LIBERO-PRO~1.0, and 79.3\% on Pro~2.0), 80.08\% on NVIDIA RoboLab-120, 86.6\% on RoboDojo, and 94.80\% on RoboTwin~2.0---and extends directly beyond robotics to autonomous driving, scoring 95.84 PDMS on NAVSIM~v1 and 56.98 Combined EPDMS on NAVSIM~v2.
In this report, we detail the complete RSI architecture, verification protocols, and empirical insights behind these evolved policies.\par}

\vspace{11pt}

\noindent\begin{minipage}{\linewidth}
\centering
\includegraphics[width=0.995\linewidth]{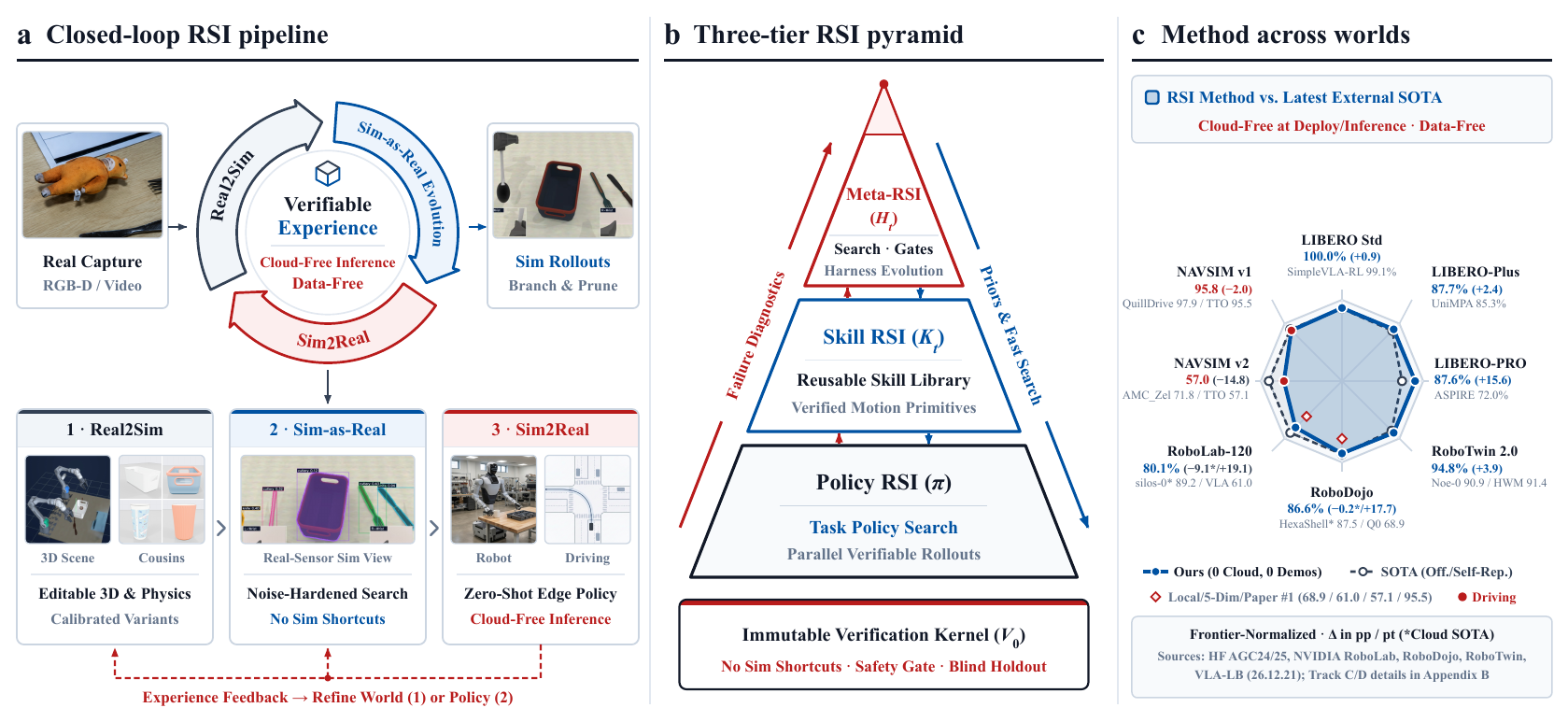}
\vspace{-2pt}
\makeatletter\def\@captype{figure}\makeatother
\caption{\textbf{Closed-loop RSI overview, hierarchical pyramid, and method generality.} \textbf{a,} Three-stage verifiable-experience loop (cloud-free at inference, data-free). \textbf{b,} Coupled Policy, Skill, and Meta-RSI pyramid over $V_0$. \textbf{c,} Frontier-normalized comparison vs.\ live Dec-21-2026 official leaderboards ($\Delta$ in pp/pt; $^{\ast}$cloud SOTA; NAVSIM shows Track~D test-selected scores; full sources in Section~\ref{sec:results}).}
\label{fig:page1_hero}
\end{minipage}

\vfill
\noindent{\color{mutedgray!55}\rule{\linewidth}{0.4pt}}\par
\vspace{2pt}
{\noindent\footnotesize\textcolor{mutedgray}{\copyright{} 2026 Synthoid.ai. All rights reserved.}\par}

\clearpage
\setcounter{tocdepth}{2}
\noindent{\LARGE\bfseries\color{pureblack} Contents}\par
\vspace{9pt}
{\noindent\normalsize\color{pureblack}This report presents our end-to-end verifiable-experience Recursive Self-Improvement (RSI) pipeline for inference-time cloud-free physical intelligence. \hyperref[sec:intro]{\textcolor{tocred}{Sec.~1}} motivates why offline code evolution solves the data-vs.-API dilemma. \hyperref[sec:method_overview]{\textcolor{tocred}{Sec.~2}} details our unified methodology spanning Real2Sim, Sim-as-Real tree search, and zero-edit Sim2Real deployment. \hyperref[sec:experimental_setup]{\textcolor{tocred}{Sec.~3}} and \hyperref[sec:results]{\textcolor{tocred}{Sec.~4}} present the benchmark protocols, live Dec-2026 leaderboard comparisons, autonomous driving evaluation, physical robot deployment, and runtime latency analyses. \hyperref[sec:related]{\textcolor{tocred}{Sec.~5}} and \hyperref[sec:conclusion_future]{\textcolor{tocred}{Sec.~6}} review related work and outline our future roadmap, followed by \hyperref[sec:contributions]{\textcolor{tocred}{Authors and Team Contributions}}, references, and supplementary experimental setups, extended leaderboards, policy anatomy case studies, and evolution dynamics in \hyperref[app:repo]{\textcolor{tocred}{Appendices~A--C}}.\par}
\vspace{10pt}
{\hypersetup{linkcolor=tocred}%
\normalsize
\makeatletter
\@starttoc{toc}
\makeatother}
\clearpage
\setlength{\parskip}{2.1pt plus 0.8pt minus 0.4pt}
\setlength{\textfloatsep}{10.5pt plus 2.5pt minus 2.0pt}
\setlength{\floatsep}{10.0pt plus 2.0pt minus 2.0pt}
\setlength{\intextsep}{9.5pt plus 2.0pt minus 2.0pt}
\captionsetup{aboveskip=4.5pt, belowskip=1.0pt}
\widowpenalty=10000
\clubpenalty=10000

\section{Introduction}
\label{sec:intro}

\begingroup
\setlength{\parskip}{4.0pt plus 1.0pt}

Recent frontier vision-language models---including Claude Fable~5~\cite{anthropic2026fable5}, GPT-Ada~\cite{openai2026gptada}, Gemini Robotics~1.5~\cite{geminirobotics15_2025}, and embodied agentic systems~\cite{yang2026astranomy,huang2024rekep}---have demonstrated striking Zero-Shot competence in physical environments, reasoning continuously over live camera feeds on real robots, diagnosing errors on the fly, and iteratively correcting their own actions until complex tasks succeed.
In parallel, end-to-end Vision-Language-Action (VLA) and World-Action Model (WAM) architectures~\cite{brohan2023rt2,kim2025openvlaoft,black2024pi0,intelligence2025pi05,nvidia2025groot,wu2026lingbotvla,wu2026lingbotvla2,li2026lingbotva,wang2026wam,huang2026longwam,wang2026hwm0} have made strong progress on fine-grained contact skills and long-horizon manipulation by coupling visual dynamics directly to continuous motor actions.
Yet when moved from laboratory demos into real-world deployment, both paradigms encounter prohibitive barriers: VLA and WAM policies require costly demonstration collection and retraining whenever tasks shift, whereas keeping a frontier model live inside the control loop introduces multi-second latency and recurring API bills that are unacceptable in production (Figure~\ref{fig:paradigm_pareto}).

Why do frontier models exhibit such surprising effectiveness on physical robots despite operating over discrete tokens?
We argue that the core reason is simple: broad world knowledge, paired with continuous interaction and environmental feedback, allows physical control to be factored into sufficiently coarse-grained representations.
When reaching for a cup, a human never specifies in one shot how many millimeters the hand must travel along each coordinate axis; similarly, a frontier model can approach roughly, observe the updated view, and complete the grasp through coarse directional adjustments---slightly left, a little lower.
Closed-loop feedback thus projects continuous mechanics into a text-operable decision space, allowing the emergent reasoning capabilities of text to transfer naturally into physical embodiment.

\begin{figure}[!ht]
\centering
\includegraphics[width=\linewidth]{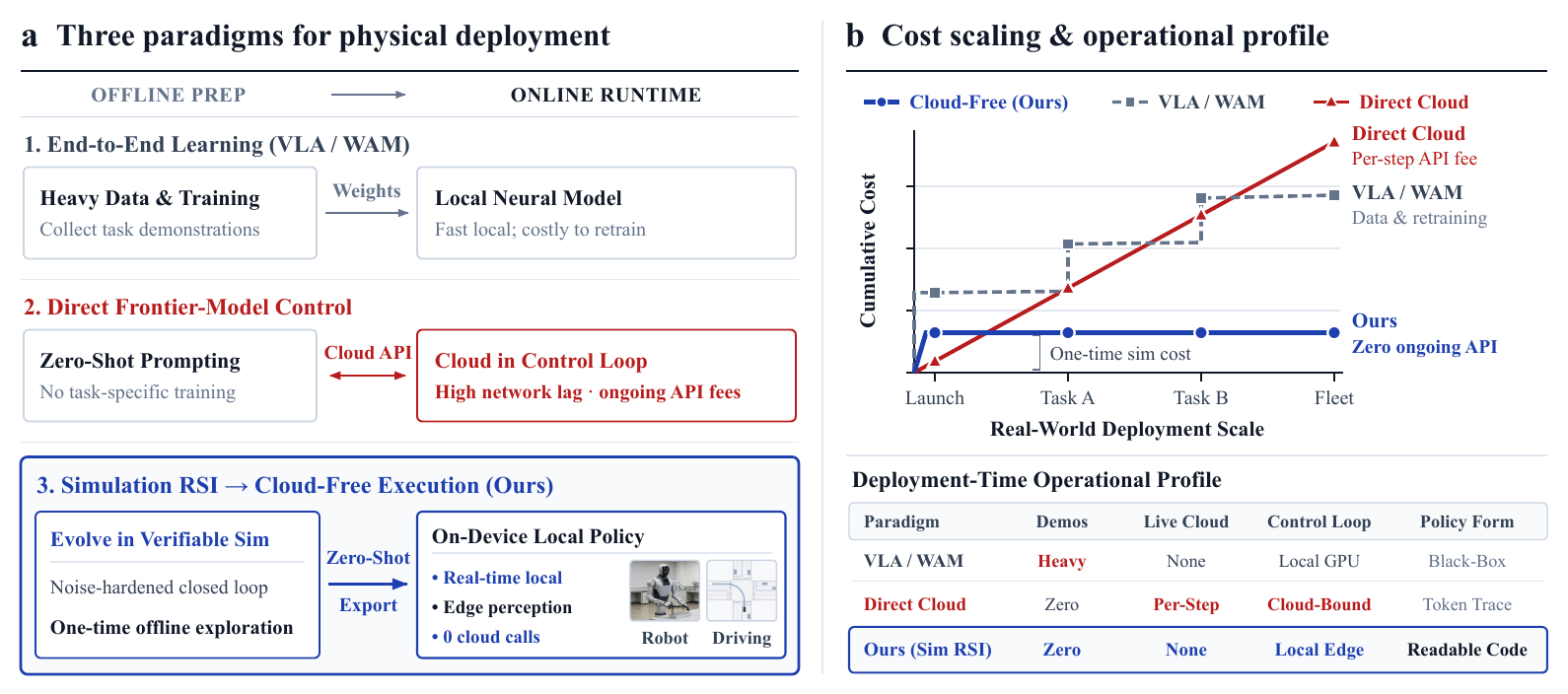}
\caption{\textbf{Comparison of physical deployment paradigms.} \textbf{a,} Offline preparation versus online runtime across end-to-end learning, direct cloud control, and our RSI pipeline (cloud-free at deployment). \textbf{b,} Deployment cost scaling and runtime operational profile.}
\label{fig:paradigm_pareto}
\end{figure}

A parallel trajectory in video generation reinforces why structured text---and executable code in particular---is so powerful.
Visual generation progressed from early frame-level pixel diffusion, which suffered from temporal drift, to large spacetime Diffusion Transformers such as Sora~\cite{brooks2024sora} that act as implicit visual world simulators, and most recently toward programmatic, code-driven video and 3D scene synthesis where geometry, camera motion, and temporal logic are governed directly by code.
Across these stages, code-based text representations consistently deliver deterministic precision, compositional editability, and broad generalization that pure black-box generation struggles to match.
Embodied AI needs this controllability and human readability even more acutely, because physical execution demands behavior that is safer to verify and directly steerable by humans.

\begin{figure}[!ht]
\centering
\includegraphics[width=\linewidth]{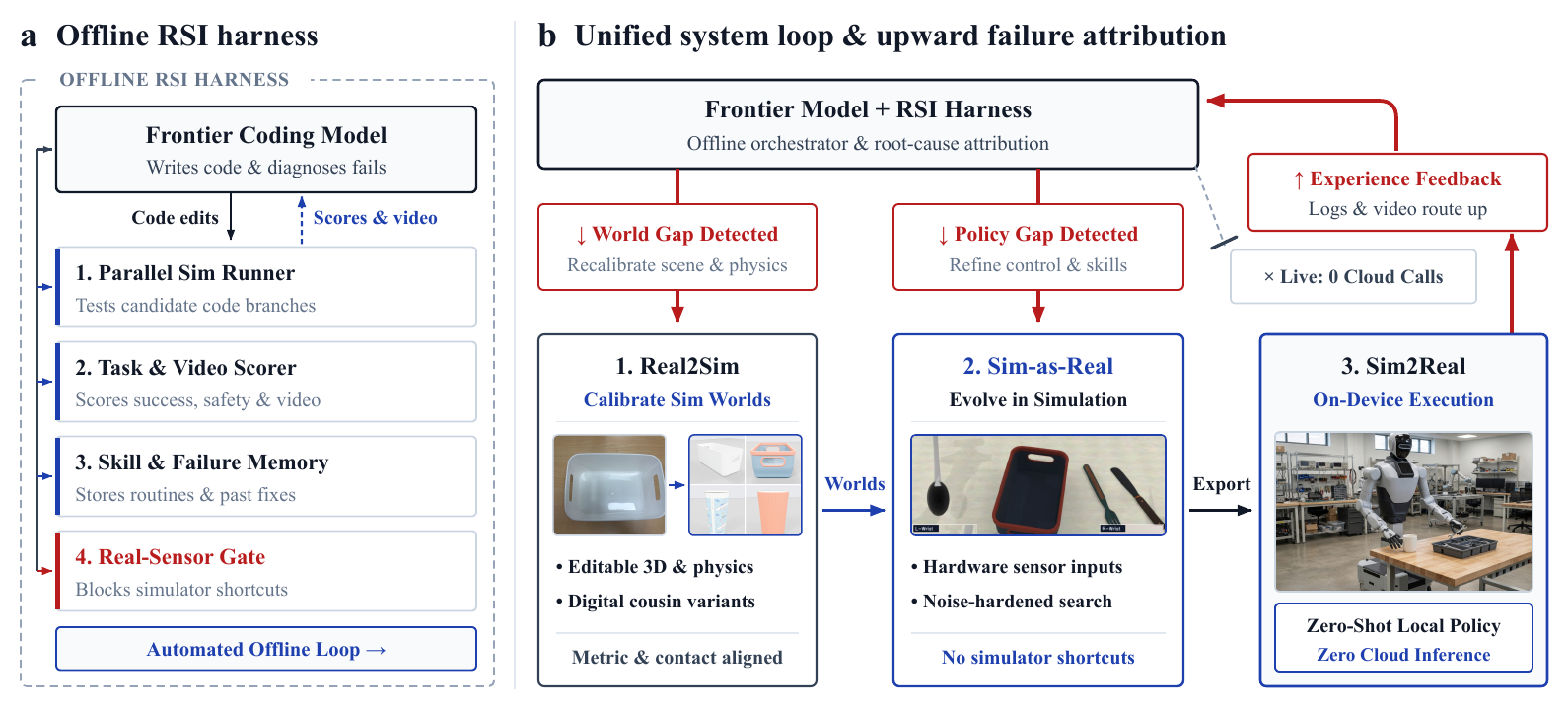}
\caption{\textbf{Unified Code-Based RSI System Loop.} \textbf{a,} Offline RSI harness connecting parallel simulation, video evaluation, memory, and export gating. \textbf{b,} Three-stage pipeline with upward root-cause failure attribution.}
\label{fig:dual_loop_flywheel}
\end{figure}

Facing the deployment dilemma of embodied AI---and drawing on these successful lessons from adjacent domains---we propose our macro technical route (Figure~\ref{fig:dual_loop_flywheel}): using simulation to scale continuous interaction experience and feedback as data, so text and executable code serve as the core representation for physical intelligence.
Our closed-loop Recursive Self-Improvement (RSI) pipeline front-loads frontier-model exploration into parallel verifiable simulation and deploys converged policies Zero-Shot on local hardware with lightweight on-device perception models and zero cloud inference.
Our system reconstructs physics-calibrated simulation scenes from real captures (\texttt{Real2Sim}), evolves policies and reusable skills strictly through hardware-available sensors under injected noise (\texttt{Sim-as-Real}), and executes Zero-Shot on physical hardware (\texttt{Sim2Real}), where real-world rollouts close an experience loop that lets the agent continuously self-improve the simulator and/or the policy.
We validate this single route across LIBERO and three OOD suites~\cite{liu2023libero,fei2025liberoplus,zhou2025liberopro}, NVIDIA RoboLab-120~\cite{yang2026robolab}, RoboDojo~\cite{robodojo2026}, RoboTwin~2.0~\cite{chen2025robotwin2}, NAVSIM~v1/v2 autonomous driving~\cite{dauner2024navsim}, and physical robot hardware.

\paragraph{Core Contributions.}
Our main contributions are fourfold:
\begin{enumerate}[itemsep=2.2pt, topsep=2.5pt]
\item \textbf{Scaling Verifiable Experience as a New Paradigm:} We front-load frontier-model exploration into parallel simulation, turning interaction feedback into readable, cloud-free code policies that run on-device with lightweight perception models and zero demonstrations.
\item \textbf{Automated End-to-End Pipeline Slashing Deployment Time and Cost:} Our fully automated pipeline links real-to-sim reconstruction, realistic in-simulation evolution, and Zero-Shot hardware deployment with experience feedback---dramatically shortening deployment cycles while eliminating recurring cloud API costs.
\item \textbf{Efficient Closed-Loop RSI Engine and Policies:} Within this paradigm, we design a fast, shortcut-free RSI loop that jointly evolves policies, reusable skills, and its own search harness---producing compact, reliable closed-loop controllers for real-time on-device execution.
\item \textbf{Cross-Domain Transfer and Foundational Potential:} Beyond robotic manipulation, we find that our methodology also performs strongly when transferred across domains to verifiable autonomous driving benchmarks (NAVSIM~v1/v2), providing encouraging evidence of its broader generality and offering a promising foundational paradigm for bringing intelligence into the physical world.
\end{enumerate}

\paragraph{Report Organization.}
Section~\ref{sec:method_overview} details our methodology across our scalability and RSI overview (Section~\ref{sec:verifiable_worlds}), \texttt{Real2Sim} (Section~\ref{sec:real2sim}), \texttt{Sim-as-Real} evolution (Section~\ref{sec:bridge_sim_as_real}), and \texttt{Sim2Real} feedback (Section~\ref{sec:sim2real}).
Section~\ref{sec:experimental_setup} defines protocols and metrics; Section~\ref{sec:results} presents benchmark, driving, hardware, and ablation results; Sections~\ref{sec:related}--\ref{sec:conclusion_future} cover related work, limitations, and our cross-world scaling roadmap; and Appendices~\ref{app:repo}--\ref{app:policy_anatomy} archive experimental setups, extended leaderboards, on-device policy case studies, and evolution dynamics.

\endgroup

\clearpage
\section{Method}
\label{sec:method_overview}

\subsection{Scalability \& RSI Overview}
\label{sec:verifiable_worlds}
\label{sec:unified_world_formalism}
\label{sec:transfer_taxonomy}

\begin{figure}[!ht]
\centering
\includegraphics[width=\linewidth]{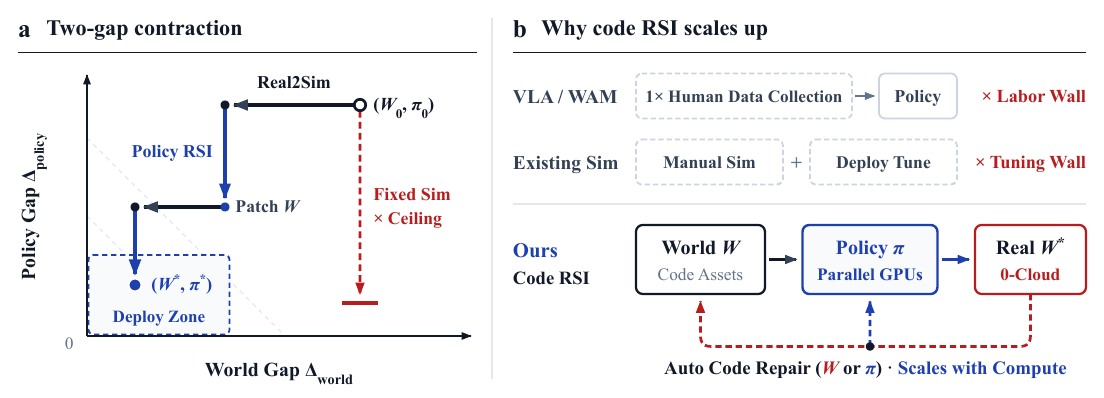}
\caption{\textbf{Rapid vertical scale-up via pipeline-wide code RSI.} \textbf{a,} Optimizing a policy inside a fixed simulator reduces only $\Delta_{\text{policy}}$ and stalls at an uncalibrated $\Delta_{\text{world}}$ ceiling, whereas updating both world and policy code contracts both axes toward $(W^{\star}, \pi^{\star})$. \textbf{b,} Replacing $1\times$ human data collection and manual simulation tuning with a closed code loop.}
\label{fig:unified_world_arch}
\end{figure}

\paragraph{The Challenge of Scaling Physical Intelligence.}
To \textbf{scale} physical intelligence, existing routes face two practical bottlenecks (Figure~\ref{fig:unified_world_arch}b, top).
First, \textbf{VLA and WAM routes fail to scale cleanly in real-world data collection}, remaining bound to human labor and the $1\times$ physical-time wall: because closed-loop robotic contact data cannot be scraped from the web, expanding to new scenes or tasks demands proportional human data collection on physical hardware.
Second, \textbf{existing simulation routes scale incompletely}: building and calibrating simulation assets still relies heavily on manual modeling and parameter tuning, and bridging the Sim2Real gap typically still requires real-world deployment tuning and human data to patch simulator inaccuracies.

\paragraph{Vertical Scale-Up via Pipeline-Wide Code RSI.}
To bypass both bottlenecks, we explore a closed-loop route that expresses both simulation world construction ($W$) and policy development ($\pi$) as \emph{executable code} inside verifiable environments (Figure~\ref{fig:unified_world_arch}b, bottom).
In this setup, parallel, resettable simulation replaces $1\times$ manual data collection with offline compute; frontier coding models automate much of the 3D asset assembly, physics parameter adjustment, and iterative policy refinement that conventionally require manual tuning; and real-world failure traces route backward to patch upstream world or policy code without human demonstration co-training.
We frame this finding conservatively.
Our current RSI loop is fundamentally \emph{vertical}: it rapidly \textbf{scales up} performance within a given verifiable task or environment, yet being able to \textbf{scale up} does not automatically imply horizontal \textbf{scale-out} across open-ended, unmodeled regimes, nor guarantee the broader effectiveness of \textbf{scaling} once reliable verification is absent---both of which remain open, unstudied questions.
What our results do show is that across concrete real-robot tasks and diverse verifiable benchmarks in manipulation and autonomous driving, this closed-loop mechanism consistently and rapidly produces strong, deployable local policies.

\paragraph{Unified Verifiable World and System State Formalism.}
To make this vertical scale-up operational in different physical environments without task-specific re-engineering, we first formalize what constitutes a verifiable world and which system components remain locked versus open to self-improvement.
Each verifiable physical environment $i$ is exposed through a standardized seven-component world specification:
\begin{equation}
W_i = \bigl(S_i,\, O_i,\, A_i,\, T_i,\, V_i,\, D_i,\, C_i\bigr),
\label{eq:world_tuple}
\end{equation}
where $S_i$ denotes latent simulator state (sealed from runtime policies), $O_i$ is the hardware-equivalent observation space, $A_i$ is the control action space, $T_i$ governs rigid and articulated transition physics, $V_i$ is an automated task verifier, $D_i$ extracts post-episode diagnostic traces, and $C_i$ specifies perturbation regimes and execution budgets across uniform episode lifecycle stages.
Built atop this specification, the complete self-evolving system state at offline generation $t$ is captured by an eight-component tuple:
\begin{equation}
M_t = \bigl(\{W_i\}_t,\, I,\, V_0,\, F,\, \Pi_{\text{local}},\, K_t,\, H_t,\, L_t\bigr),
\label{eq:global_system_tuple}
\end{equation}
where $\{W_i\}_t$ is the verifiable world pool bound by uniform runtime interface $I$; $V_0$ is the \textbf{immutable verification kernel} enforcing independent task scoring, runtime-versus-offline privilege isolation, deterministic replay, and sealed blind holdouts; $F = (F_{\text{frontier}}, F_{\text{local}})$ pairs the weight-frozen offline frontier model with lightweight on-device models and planning/control tools (e.g., segmentation or compact vision-language models alongside kinematic, motion-planning, and trajectory-control solvers); and $\Pi_{\text{local}}$ is the space of standalone deployable policies operating with zero online cloud calls.
Crucially, keeping $V_0$ and base model weights $F$ strictly frozen confines all self-improvement to inspectable, version-controlled code and memory artifacts: editable world programs $\{W_i\}_t$, active task policy $\pi_t \in \Pi_{\text{local}}$, the reusable skill library $K_t$, the evolutionary acquisition harness $H_t$, and the traceable experience ledger $L_t$.

\paragraph{Two-Gap Decomposition and Pipeline-Wide RSI Loop.}
These tuples make explicit why self-improvement must span the entire pipeline rather than policy code alone.
When a local policy $\pi_t \in \Pi_{\text{local}}$ evolved inside simulated world $W_t \in \{W_i\}_t$ is deployed into physical reality $W^{\star}$, its real-world performance gap relative to $J^{\star} = \max_{\pi' \in \Pi_{\text{local}}} J(\pi';\, W^{\star})$ decomposes into two coupled residuals:
\begin{equation}
J^{\star} - J(\pi_t;\, W^{\star})
\;\le\;
\underbrace{\bigl|J(\pi_t;\, W_t) - J(\pi_t;\, W^{\star})\bigr|}_{\Delta_{\text{world}}(W_t)\;:\;\text{World Gap}}
\;+\;
\underbrace{\Bigl(\max_{\pi' \in \Pi_{\text{local}}} J(\pi';\, W_t) - J(\pi_t;\, W_t)\Bigr)}_{\Delta_{\text{policy}}(\pi_t \mid W_t)\;:\;\text{Policy Gap}}.
\label{eq:two_gap_bound}
\end{equation}
Optimizing $\pi_t$ inside a static simulator contracts only $\Delta_{\text{policy}}$ and stalls whenever $\Delta_{\text{world}}(W_t)$ is large (Figure~\ref{fig:unified_world_arch}a).
Because all mutable components of $M_t$ are executable programs gated by $V_0$, our pipeline advances world, policy, skills, harness, and memory within one closed-loop update:
\begin{equation}
\bigl(W_{t+1},\, \pi_{t+1},\, K_{t+1},\, H_{t+1},\, L_{t+1}\bigr) = \mathcal{F}_{V_0, F}\bigl(M_t;\, \mathcal{E}_t^{\text{sim}},\, \mathcal{E}_t^{\text{real}}\bigr),
\label{eq:checkpoint_promotion}
\end{equation}
driven by simulation rollout diagnostics $\mathcal{E}_t^{\text{sim}}$ (from $D_i$) and physical deployment traces $\mathcal{E}_t^{\text{real}}$.
\texttt{Real2Sim} (Section~\ref{sec:real2sim}) constructs and refines editable 3D scenes, digital cousins, and dynamics parameters $W_t$ to contract $\Delta_{\text{world}}$; \texttt{Sim-as-Real} (Section~\ref{sec:bridge_sim_as_real}) evolves $(\pi_t, K_t, H_t)$ strictly over noisy hardware-equivalent observations $O_i$ to contract $\Delta_{\text{policy}}$; and \texttt{Sim2Real} (Section~\ref{sec:sim2real}) runs $\pi_t$ Zero-Shot on local hardware in $W^{\star}$, logging failure traces into $L_t$ and routing repairs backward through $\mathcal{F}_{V_0, F}$ to patch $W_t$ when reality mismatches dominate or $(\pi_t, K_t)$ when control errors dominate.
In real workspaces without a native simulator, this loop updates $W_t$ and $\pi_t$ end to end from raw captures; on established manipulation and autonomous driving benchmarks, $W_t$ specializes to a hardware-equivalent, anti-shortcut interface $(O_i, V_i, D_i, C_i)$ around the native simulator so the same policy evolution engine applies directly in different domains.

\subsection{Real2Sim}
\label{sec:real2sim}

For physical workspaces without a native simulator, our \texttt{Real2Sim} stage adopts the skill-guided agentic world-building pipeline and toolset of Real2Worlds2Real~\cite{gu2026real2worlds2real}, distilling its most essential modules while placing primary emphasis on \emph{code-level editability} so constructed worlds $W_t$ can be locally patched both during construction and under upward \texttt{Sim2Real} feedback (Figures~\ref{fig:skill_tool_tree}--\ref{fig:cousins_and_physics}).

\subsubsection{Skill-Guided Tool Orchestration and Editable World Construction}
\label{sec:skill_tool_tree}
\label{sec:real2sim_advantages}

\begin{figure}[!ht]
\centering
\includegraphics[width=\linewidth]{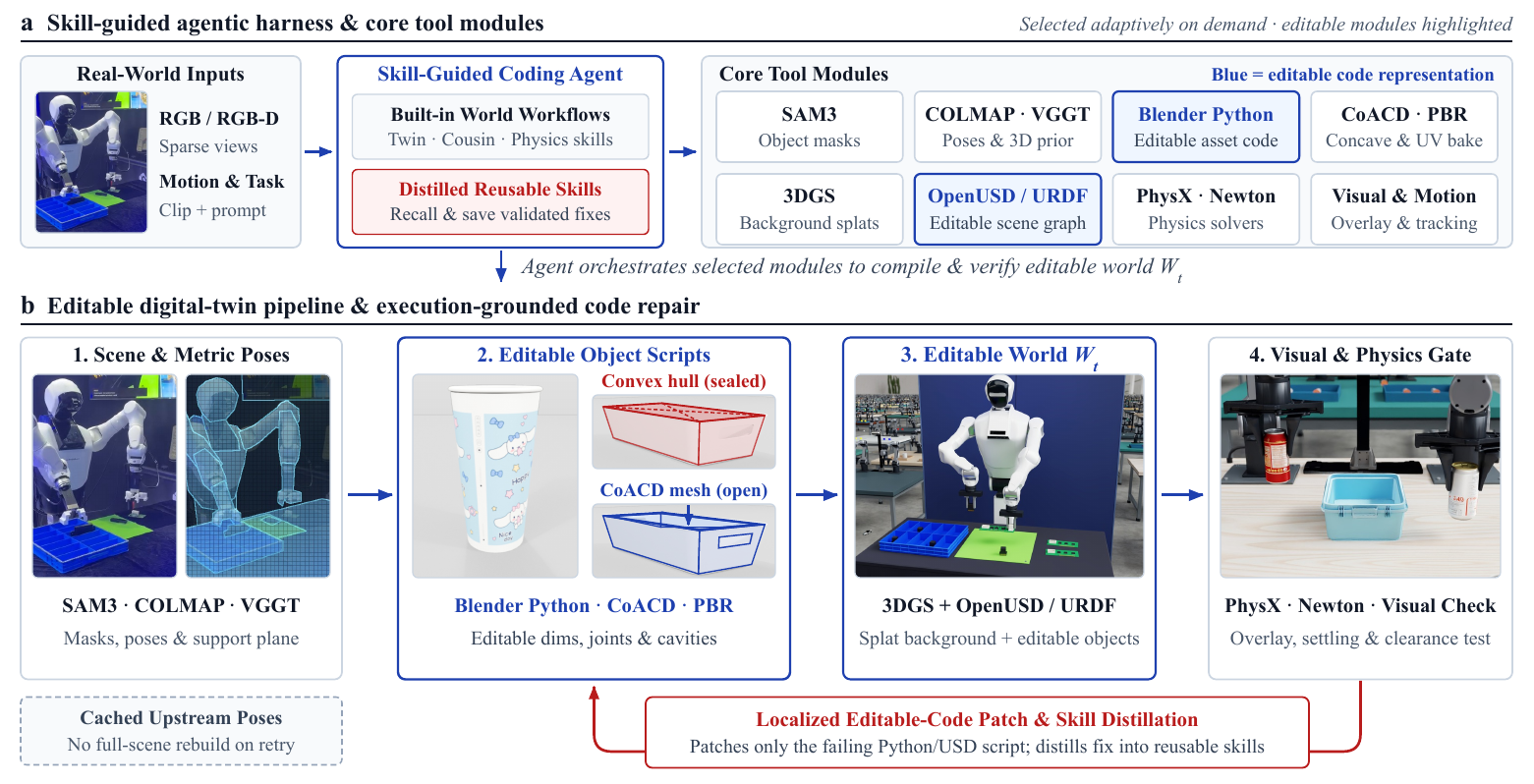}
\caption{\textbf{Skill-guided \texttt{Real2Sim} tool orchestration and editable world construction.} \textbf{a,} Following Real2Worlds2Real~\cite{gu2026real2worlds2real}, a coding agent guided by built-in workflows and distilled skills selects from eight core tool modules on demand, with editable code modules highlighted in blue. \textbf{b,} Four core stages compile real captures into an editable hybrid \texttt{3DGS}/\texttt{OpenUSD} world $W_t$, where visual or contact failures patch only the faulty asset script without rebuilding cached upstream poses.}
\label{fig:skill_tool_tree}
\label{fig:real2sim_pipeline}
\end{figure}

Rather than running a rigid one-way reconstruction script, a coding agent guided by built-in world-building workflows (digital twin, cousin expansion, physics calibration) and continually distilled reusable skills adaptively invokes eight core tool modules on demand (Figure~\ref{fig:skill_tool_tree}a): \texttt{SAM3} instance segmentation, \texttt{COLMAP} and \texttt{VGGT} camera poses and 3D priors, \texttt{Blender Python} parametric modeling, \texttt{CoACD} concave collision fitting and UV/PBR baking, \texttt{3DGS} background splatting, \texttt{OpenUSD}/\texttt{URDF} scene assembly, \texttt{PhysX}/\texttt{Newton} simulation, and visual/motion alignment checks.
Orchestrating these modules turns sparse RGB/RGB-D observations and an optional interaction clip into an editable digital twin across four core steps (Figure~\ref{fig:skill_tool_tree}b):
\begin{enumerate}[leftmargin=1.5em, itemsep=1.5pt, topsep=2.5pt]
\item \textbf{Scene separation and metric poses} (\texttt{SAM3}, \texttt{COLMAP}, \texttt{VGGT}): isolates movable objects from the static room and recovers metric camera extrinsics and the gravity-aligned support plane;
\item \textbf{Editable object scripts} (\texttt{Blender Python}, \texttt{CoACD}, PBR): authors interactive and articulated objects as explicit, editable Python scripts with open concave collision parts rather than scan-only triangle soups~\cite{torne2024rialto,jain2025polaris} or cavity-sealing convex hulls~\cite{dai2024acdc,ranawaka2026simfoundry};
\item \textbf{Hybrid \texttt{3DGS} + editable \texttt{OpenUSD} world $W_t$}: pairs photorealistic \texttt{3DGS} surroundings (removing dynamic object splats) with parameterized \texttt{OpenUSD}/\texttt{URDF} assets inside one inspectable scene graph;
\item \textbf{Visual and physics execution gate} (\texttt{PhysX}, \texttt{Newton}, visual overlay): checks multi-view rendering alignment alongside gravity settling, joint travel, and mating clearance.
\end{enumerate}
Because interactive objects and layouts live as modular code while upstream poses and backgrounds stay cached, any visual discrepancy or contact jam triggers a localized patch on \emph{only} the failing Python/USD asset, and validated repair procedures are distilled into reusable skills for subsequent scenes~\cite{gu2026real2worlds2real}.

\subsubsection{Functional-Invariant Digital Cousins and Physics Calibration}
\label{sec:worlds_calibration}

\begin{figure}[!ht]
\centering
\includegraphics[width=\linewidth]{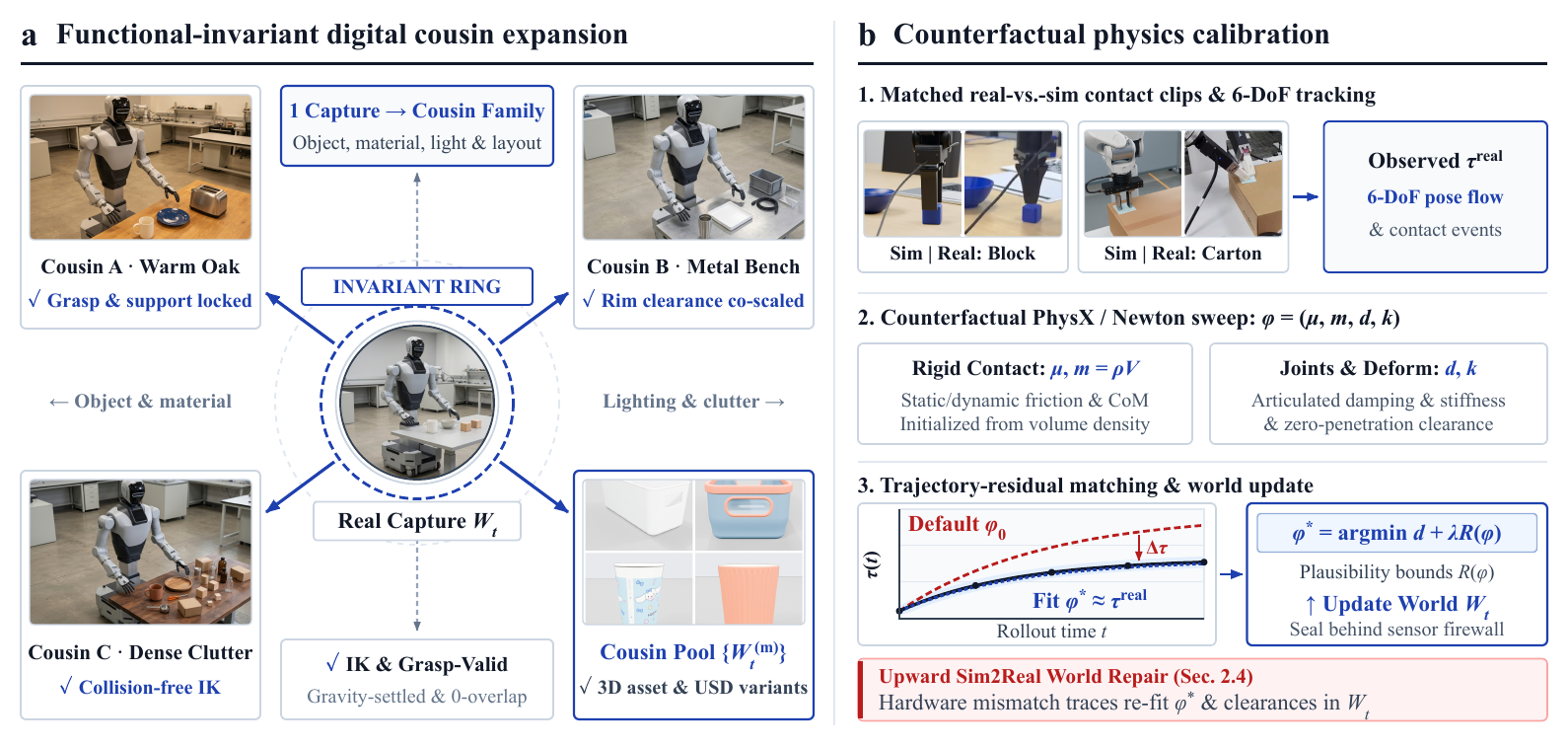}
\caption{\textbf{Functional-invariant digital cousin expansion and counterfactual physics calibration.} \textbf{a,} One verified workspace capture expands across locked affordance invariants into diverse object, material, lighting, and clutter digital cousins $\{W_t^{(m)}\}$. \textbf{b,} Matched real-vs.-sim interaction clips and counterfactual \texttt{PhysX}/\texttt{Newton} sweeps calibrate $\phi^* = (\mu, m, d, k)$ via trajectory residuals and support upward \texttt{Sim2Real} world repair.}
\label{fig:cousins_and_physics}
\end{figure}

To prevent policies from overfitting to a single reconstructed tabletop, the agent expands the verified twin $W_t$ into a family of executable digital cousins $\{W_t^{(m)}\}$ (Figure~\ref{fig:cousins_and_physics}a).
It locks task-critical functional invariants in code---joint connectivity, receptacle cavities, mating clearances, stable support, and collision-free robot IK---while varying object geometry and materials alongside tabletop layouts, backgrounds, lighting, and distractor clutter, retaining only scenes that pass visual and simulation checks.

Geometric variation is paired with video-grounded physics calibration rather than solver defaults or ungrounded VLM guesses (Figure~\ref{fig:cousins_and_physics}b).
Initialized from volume-density priors ($m = \rho V$), counterfactual \texttt{PhysX}/\texttt{Newton} trials align simulated trajectories against tracked real interaction clips across rigid, articulated, and deformable parameters $\phi = (\mu, m, d, k)$:
\begin{equation}
\phi^* = \arg\min_{\phi} \sum_{i} d\bigl(\tau_i^{\text{real}},\, \tau_i^{\text{sim}}(\phi)\bigr) + \lambda R(\phi),
\label{eq:outer_sysid}
\end{equation}
under plausibility bounds $R(\phi)$ enforcing analytical friction limits and zero static penetration.
Two interfaces bind the resulting editable worlds into our global RSI operator $\mathcal{F}_{V_0, F}$ (Eq.~\ref{eq:checkpoint_promotion}): collision meshes and privileged states are sealed behind the runtime sensor firewall before \texttt{Sim-as-Real} evolution (Section~\ref{sec:bridge_sim_as_real}), while asset clearances and $\phi^*$ remain directly editable whenever physical \texttt{Sim2Real} traces attribute a failure to world mismatch (Section~\ref{sec:sim2real}).

\FloatBarrier
\subsection{Sim-as-Real \& Policy Evolution}
\label{sec:bridge_sim_as_real}

Atop verifiable world specification $W_i$ and immutable verification kernel $V_0$, offline capability acquisition organizes self-improvement across \textbf{three coupled RSI tiers}:
\begin{enumerate}[leftmargin=1.5em, itemsep=1.5pt, topsep=2.5pt]
\item \textbf{Policy RSI} ($\pi_{q,r+1} = \mathrm{Search}_{H_t}(\pi_{q,r}, E_{q,r}, K_t, b_r)$), refining executable task-level control programs under simulation budget $b_r$;
\item \textbf{Skill RSI} ($K_{t+1} = \mathrm{Register}(K_t, \mathrm{Abstract}(E_t, \Pi_t), V_{\text{skill}})$), distilling and verifying reusable cross-task perceptual, planning, and recovery operators into a cumulative library $K_t$; and
\item \textbf{Meta-RSI}, evolving the acquisition harness $H_t = (G_t, A_t, X_t, R_t, U_t, Q_t)$ across candidate generation, root-cause failure analysis, experiment design, memory retrieval, budget scheduling, and skill abstraction.
\end{enumerate}
To ensure simulation-evolved capabilities transfer Zero-Shot to reality without a post-hoc rewrite, all three tiers operate across an \textbf{asymmetric \texttt{Sim-as-Real} boundary} (Figure~\ref{fig:rsi_harness_global}a).
During online rollout step $t$, candidate policy $\pi \in \Pi_{\text{local}}$ observes only perturbed hardware-equivalent inputs $\tilde{o}_t = \Phi_{\text{real}}(s_t) + \epsilon_t$ ($\epsilon_t \sim \mathcal{D}_{\text{real}}$) and outputs $a_t = \pi(\tilde{o}_t)$ with zero cloud calls; only after the episode terminates does a weight-frozen offline \textbf{frontier model} inspect full simulator diagnostics $D(\tau) = \Psi_{\text{diag}}(\tau) \perp \pi$ to guide subsequent search without exposing latent state $s_t$ or $D(\tau)$ to $\pi$:
\begin{equation}
\pi^* = \arg\max_{\pi \in \Pi_{\text{local}}} \; \mathbb{E}_{\epsilon \sim \mathcal{D}_{\text{real}}}\bigl[\mathcal{V}(\mathcal{W}_\epsilon, \pi)\bigr],
\quad \text{s.t.}\;\;
\operatorname{Calls}_{\text{Frontier}}(\pi) = 0,\;\;
\operatorname{Latency}_{\text{ctrl}}(\pi) \le \Delta t_{\max}.
\label{eq:zero_tax_obj}
\end{equation}

\begin{center}
\vspace{1pt}
\footnotesize
\renewcommand{\arraystretch}{1.06}
\setlength{\tabcolsep}{4.5pt}
\begin{tabular}{@{}lp{0.325\linewidth}lp{0.335\linewidth}@{}}
\toprule
\multicolumn{4}{@{}l@{}}{\textbf{Notation Summary for Three-Tier RSI and Program-Space Tree Search}} \\
\midrule
$\pi_{q,r},\; K_t,\; H_t$ & Task policy, skill library, search harness &
$\mathcal{T}_k = (\mathcal{V}_k, \mathcal{E}_k)$ & Evolutionary search tree / DAG \\
$E_{q,r},\; b_r,\; V_{\text{skill}}$ & Counterexamples, budget, skill verifier &
$v_i = (\pi_i, H_i, \mathcal{G}_i)$ & Node: program, harness state, gated score \\
$s_t,\; \tilde{o}_t,\; a_t$ & Latent state, noisy input, action $\pi(\tilde{o}_t)$ &
$\mathcal{M},\; \mathcal{X}$ & Diagnostic mutation \& crossover operators \\
$\Phi_{\text{real}},\; \epsilon_t,\; D(\tau)$ & Sensor map, perturbation, post-ep.\ trace &
$F(\pi),\; \mathcal{G}(\pi)$ & Robust fitness \& hard-gated score \\
\bottomrule
\end{tabular}
\vspace{1pt}
\end{center}

\subsubsection{What Evolves vs.\ What Stays Locked}
\label{sec:sensor_boundary}

\begin{figure}[!ht]
\centering
\includegraphics[width=\linewidth]{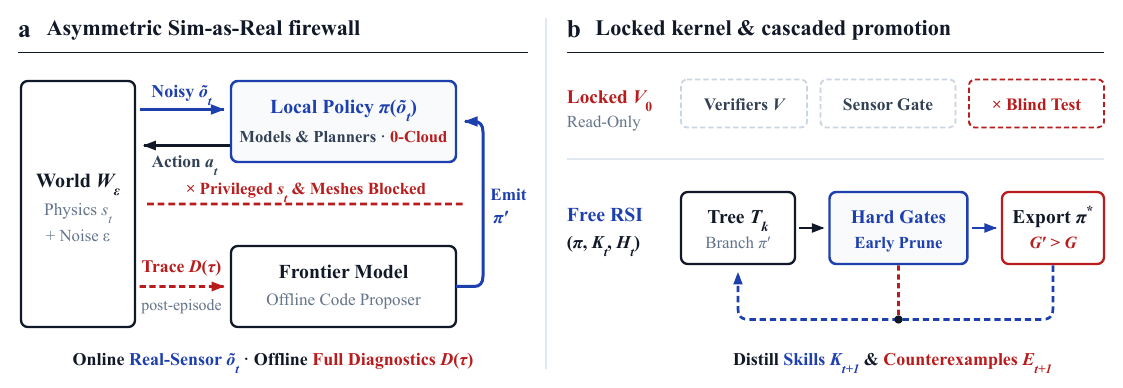}
\caption{\textbf{Asymmetric \texttt{Sim-as-Real} firewall and cascaded promotion.} \textbf{a,} Online execution exposes only noisy hardware-equivalent inputs $\tilde{o}_t$ to standalone local policy $\pi(\tilde{o}_t)$ (composing local models and planners at zero cloud cost), whereas full post-episode diagnostics $D(\tau)$ feed the offline frontier proposer to emit $\pi'$. \textbf{b,} Immutable kernel $V_0$ locks verifiers, sensor gates, and blind holdouts while free RSI evolves $(\pi, K_t, H_t)$ through hard gates.}
\label{fig:rsi_harness_global}
\end{figure}

Separating honest physical capability from simulator reward hacking requires drawing a sharp line between a minimal locked floor and an open-ended mutable program space (Figure~\ref{fig:rsi_harness_global}b).
Inside $V_0$, we lock strictly three read-only invariants:
\emph{(1)~evaluation integrity} (immutable task verifiers $\mathcal{V}$ and sealed write-only blind holdouts);
\emph{(2)~the asymmetric runtime sensor firewall} (pre-flight static syntax checks blocking any reference to latent simulator state $s_t$, offline collision meshes, or internal reward flags inside $\pi(\tilde{o}_t)$, while wrappers inject realistic sensor and actuation perturbations $\epsilon_t \sim \mathcal{D}_{\text{real}}$; Appendix~\ref{app:info_audit}, Tables~\ref{tab:info_reachability}--\ref{tab:perturbation_spec}); and
\emph{(3)~reversible lineage} (isolated node snapshots in $\mathcal{T}_k$ supporting deterministic replay and atomic rollback).

Crucially, $V_0$ locks \emph{only external validity}---what constitutes an honest task score and a legal hardware-equivalent policy---and never locks \emph{how search itself is conducted}.
Outside those three invariants, evolution spans all three tiers of executable artifacts:
\begin{itemize}[leftmargin=1.5em, itemsep=1.5pt, topsep=2.5pt]
\item \textbf{Task policy programs ($\pi \in \Pi_{\text{local}}$):} white-box control code that freely selects, parameterizes, and orchestrates lightweight models and motion-control planners as callable on-device tools---such as open-vocabulary segmentation and 3D perception models, compact local vision-language models, analytical or numerical inverse-kinematics (IK) solvers, collision-free motion planners (e.g., \texttt{cuRobo} or sampling-based planners), grasp synthesizers, closed-loop recovery guards, and MPC or impedance trajectory controllers;
\item \textbf{Reusable skill library ($K_t$):} generalized, regression-tested geometric, planning, and closed-loop verification subroutines shared across tasks (concrete manipulation primitives distilled into $K_t$ during our benchmark runs are detailed in Appendix~\ref{app:evolved_primitives});
\item \textbf{Search harness ($H_t$):} failure-diagnosis critics, proposal and crossover operators, progressive rollout budget schedulers, caching hooks, and branch-selection strategies.
\end{itemize}

\subsubsection{Preserving Diversity with Fast, Low-Cost Convergence}
\label{sec:population_evolution}

\begin{figure}[!ht]
\centering
\includegraphics[width=\linewidth]{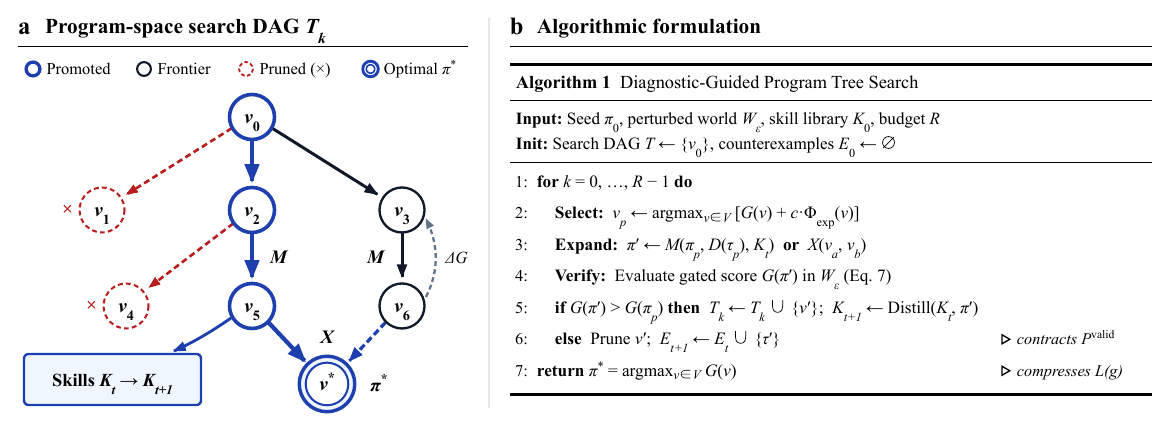}
\caption{\textbf{Diagnostic-guided evolutionary tree search in program space.} \textbf{a,} Program-space search DAG $\mathcal{T}_k$ illustrating frontier selection, diagnostic mutation $\mathcal{M}$, sibling crossover $\mathcal{X}$, early pruning ($\times$), and skill distillation $K_t \to K_{t+1}$. \textbf{b,} Algorithmic formulation (\textbf{Algorithm~1}) summarizing selection, expansion, hard-gated verification, counterexample contraction, and library compression.}
\label{fig:rsi_tree_search}
\end{figure}

Open-ended code evolution faces a classic tension between \emph{premature diversity collapse}---where greedy single-branch edits get trapped in local optima whenever fixing one failure mode regresses another---and \emph{prohibitive evaluation cost} when testing large populations of blind mutations across full rollout suites.
We reconcile structural diversity with fast, low-cost convergence through a \textbf{diagnostic-guided program-space tree / DAG search} over frozen foundation-model weights~\cite{koza1992gp,romera2024funsearch,novikov2025alphaevolve} (Figure~\ref{fig:rsi_tree_search}, \textbf{Algorithm~1}).

\paragraph{Maintaining Diversity.}
Rather than mutating only the most recent candidate, frontier selection chooses parent node(s) $v_p = \arg\max_{v \in \mathcal{V}} \bigl[\mathcal{G}(v) + c\,\Phi_{\text{exp}}(v)\bigr]$ balancing verified performance $\mathcal{G}(v)$ with structural and failure-cluster exploration $\Phi_{\text{exp}}(v)$, keeping distinct perception and motion-planning hypotheses alive in parallel.
When sibling branches solve complementary sub-problems, multi-parent crossover $\pi' = \mathcal{X}(v_a, v_b)$ merges their verified modules into a single DAG node without rediscovering orthogonal fixes sequentially.

\paragraph{Driving Fast, Low-Cost Convergence.}
Three coupled mechanisms keep search sample- and compute-efficient:
\begin{enumerate}[leftmargin=1.5em, itemsep=1.5pt, topsep=2.5pt]
\item \textbf{Root-cause diagnostic expansion:} replacing blind syntactic perturbations, $\pi' = \mathcal{M}(\pi_p, D(\tau_p), K_t)$ targets specific physical failure mechanisms isolated from post-episode traces $D(\tau_p)$, sharply reducing wasted candidate proposals;
\item \textbf{Cascaded early-pruning verification:} candidates pass sequentially from zero-GPU clean-room syntax checks and low-budget smoke trials to full perturbed suites under three hard pass-fail vetoes---clean-room compliance ($\operatorname{AST}(\pi)=0$), smooth contact quality ($\operatorname{PQG}(\pi)=1$), and causal sensor-to-action video verification ($\operatorname{VideoAudit}(\pi)=1$):
\begin{equation}
\mathcal{G}(\pi) = \mathbb{I}\bigl[\operatorname{AST}(\pi) = 0\bigr] \cdot \mathbb{I}\bigl[\operatorname{PQG}(\pi) = 1\bigr] \cdot \mathbb{I}\bigl[\operatorname{VideoAudit}(\pi) = 1\bigr] \cdot F(\pi),
\label{eq:hard_gate_contract}
\end{equation}
pruning broken or regressing branches ($\mathcal{G}(\pi') \le \mathcal{G}(\pi_p)$) early at a small fraction of full evaluation cost (concrete funnel budgets and multi-GPU serving details in Appendix~\ref{app:harness_eng});
\item \textbf{Monotonic space contraction and library compression:} recording falsifying rollouts $E_t \subseteq E_{t+1}$ monotonically contracts admissible program space $\mathcal{P}^{\text{valid}}(E_{t+1}) \subseteq \mathcal{P}^{\text{valid}}(E_t)$~\cite{solarle2006sketching,romera2024funsearch} so refuted failure modes are not re-explored, while registering verified skills $K_t \subseteq K_{t+1}$ compresses minimal task-program description length $L_{K_{t+1}}(g) \le L_{K_t}(g)$~\cite{ellis2021dreamcoder,schmidhuber2013powerplay,wang2023voyager}, allowing later rounds to compose proven building blocks rather than synthesizing policies from scratch.
\end{enumerate}

\paragraph{Bi-Level Evolution of the Search Scaffold.}
\label{sec:meta_rsi_unconstrained}
Every operational rule inside \textbf{Algorithm~1}---the exploration bonus $\Phi_{\text{exp}}$, expansion operators $(\mathcal{M}, \mathcal{X})$ in $G_t$, diagnostic critics $A_t$, progressive budget allocator $U_t$, and memory retrieval $R_t$---is parameterized by $H_t$ and snapshotted inside each node $v_i = (\pi_i, H_i, \mathcal{G}_i)$.
Search therefore operates bi-level~\cite{zelikman2023stop,zhang2026dgm}: Policy and Skill RSI search \emph{within} the current harness $H_t$, while Meta-RSI draws on search-wide telemetry (branch stagnation, smoke-stage false rejections, diagnostic blind spots, or execution contention) to rewrite $\mathrm{Search}_{H_t} \to \mathrm{Search}_{H_{t+1}}$ itself.
Because $H_t$ has zero write access to $V_0$, rate-limited harness patches cannot inflate scores by relaxing verifiers or peeking at blind holdouts; they survive paired validation if and only if they yield higher verified $\mathcal{G}$ per unit simulation budget or higher runtime stability under the unchanged kernel $V_0$, making \textbf{Algorithm~1} an evolvable scaffold rather than a fixed ceiling.

\FloatBarrier
\subsection{Sim2Real \& Experience Feedback Loop}
\label{sec:sim2real}

\begin{figure}[!ht]
\centering
\includegraphics[width=\linewidth]{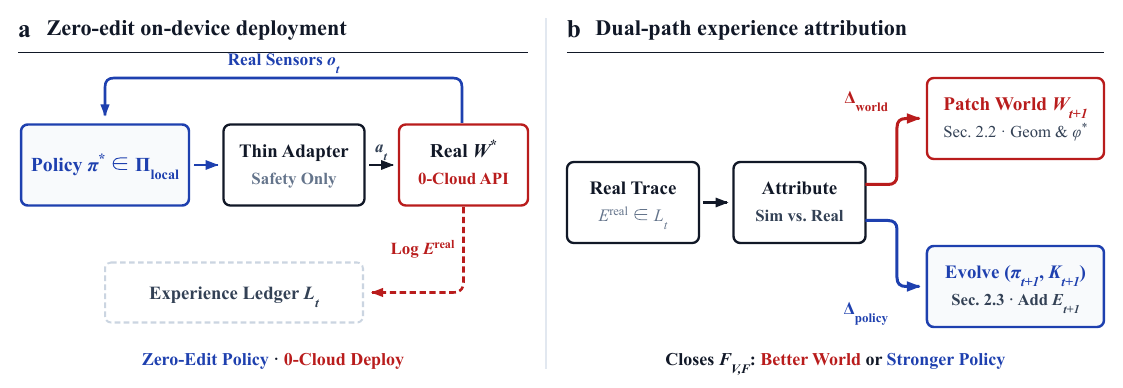}
\caption{\textbf{Zero-edit on-device deployment and dual-path experience attribution.} \textbf{a,} Converged local policy $\pi^* \in \Pi_{\text{local}}$ drives physical hardware $W^{\star}$ through a thin safety-only adapter with zero policy edits and zero cloud API calls, logging real traces $\mathcal{E}_t^{\text{real}}$ into ledger $L_t$. \textbf{b,} Comparing physical failures against simulated stress rollouts routes repairs along Eq.~\ref{eq:two_gap_bound} either to patch editable world $W_{t+1}$ (Section~\ref{sec:real2sim}) or to evolve $(\pi_{t+1}, K_{t+1})$ (Section~\ref{sec:bridge_sim_as_real}).}
\label{fig:sim2real_loop}
\end{figure}

Once offline acquisition converges inside perturbed verifiable worlds, the deployment stage exports the promoted standalone program $\pi^* \in \Pi_{\text{local}}$ directly onto on-device compute to operate in physical reality $W^{\star}$, while routing real-world execution traces $\mathcal{E}_t^{\text{real}}$ back into our pipeline-wide RSI operator $\mathcal{F}_{V_0, F}$ (Eq.~\ref{eq:checkpoint_promotion}; Figure~\ref{fig:sim2real_loop}).

\subsubsection{Zero-Edit On-Device Deployment}
\label{sec:exported_runtime}
\label{sec:hardware_transport}

Because $\pi^*$ is evolved from iteration zero strictly over noisy hardware-equivalent observations $\tilde{o}_t$ behind the runtime sensor firewall (Section~\ref{sec:bridge_sim_as_real}) and invokes only on-device perception models and motion/control planners as local tools, transferring from simulation to physical hardware requires \textbf{zero modifications to policy logic} and \textbf{zero online cloud API calls} ($\operatorname{Calls}_{\text{Frontier}}(\pi^*) = 0$; Figure~\ref{fig:sim2real_loop}a).
At the hardware boundary, a thin host adapter separates policy intelligence from low-level motor drivers and enforces an independent physical safety envelope---joint and workspace limits, velocity-smoothed command stepping, and drop-proof interrupt damping---regardless of upstream policy outputs (concrete runtime architecture, hardware adapter implementation, and kinematic video self-audit details are documented in Appendix~\ref{app:runtime_audit}).

\subsubsection{Experience Rollback and Dual-Path Attribution}
\label{sec:dual_loop}

Even when offline evolution contracts the modeled performance residual $\Delta J_t = J^{\star} - J(\pi_t;\, W^{\star})$ (Eq.~\ref{eq:two_gap_bound}) sufficiently close to zero across simulated stress regimes, real-world deployment can still encounter unforeseen conditions and unexpected gaps.
Rather than treating deployment as a static one-way export or relying on manual ad-hoc debugging, our system closes the loop through automated frontier-agent attribution and continual refinement.
Whenever an on-robot trial in $W^{\star}$ fails or exhibits degraded contact quality, synchronized multi-view observations, joint tracking residuals, and safety-guard triggers are recorded as a structured trace $\mathcal{E}_t^{\text{real}}$ in experience ledger $L_t$.
Offline, the frontier agent compares $\mathcal{E}_t^{\text{real}}$ against matched simulated stress rollouts $\mathcal{E}_t^{\text{sim}}$ to route repairs along the two terms of our Two-Gap decomposition (Eq.~\ref{eq:two_gap_bound}; Figure~\ref{fig:sim2real_loop}b):
\begin{enumerate}[leftmargin=1.5em, itemsep=1.5pt, topsep=2.5pt]
\item \textbf{World-gap attribution ($\Delta_{\text{world}}$ dominates --- simulator mismatch):} when $\pi^*$ succeeds consistently across simulated perturbation suites yet fails systematically on physical hardware---exposing an unmodeled clearance jam, surface friction discrepancy, or unhandled sensor dropout---further policy search inside an inaccurate world is futile. Attribution routes backward to \texttt{Real2Sim} (Section~\ref{sec:real2sim}), patching the editable scene script or re-calibrating dynamics $\phi^*$ in $W_t \to W_{t+1}$ (and updating $\mathcal{D}_{\text{real}}$ if needed) before re-verifying policies;
\item \textbf{Policy-gap attribution ($\Delta_{\text{policy}}$ dominates --- control fragility):} conversely, when simulated geometry and contact dynamics agree with physical observations yet $\pi^*$ falters on an unvisited clutter configuration, occlusion angle, or external disturbance, attribution routes backward to \texttt{Sim-as-Real} (Section~\ref{sec:bridge_sim_as_real}), converting $\mathcal{E}_t^{\text{real}}$ into a falsifying counterexample in $E_{t+1}$ so tree search hardens $(\pi_{t+1}, K_{t+1})$.
\end{enumerate}
Every real-world deployment thus runs standalone at zero cloud inference cost, while any unexpected reality gap encountered in the field is automatically attributed and absorbed offline into either a more faithful editable simulator $W_{t+1}$ or a stronger local policy and skill library $(\pi_{t+1}, K_{t+1})$.

\FloatBarrier
\section{Experimental Setup}
\label{sec:experimental_setup}

Section~\ref{sec:method_overview} argued that front-loading frontier-model search into verifiable simulation converts open-ended reasoning into fast, demonstration-free, deployment-time cloud-free local policies.
Rather than evaluating a single robot or benchmark in isolation, our empirical study is organized to systematically investigate \textbf{five core capabilities}---testing what physical competencies emerge from verifiable experience alone, how reliably they generalize across perturbations, embodiments, and domains, and whether offline compilation resolves the runtime latency-and-cost bottleneck of foundation models.
Section~\ref{sec:benchmarks_setup} outlines these five capability questions and how each is experimentally tested, while Section~\ref{sec:eval_protocol} summarizes our evaluation environments, baseline families, and unified fair-comparison protocol (a consolidated environment summary table, full per-benchmark split specifications, compute hardware configurations, and internal readiness diagnostics are archived in Appendices~\ref{app:setup_details} and~\ref{app:internal_metrics}).

\subsection{Evaluated Capabilities and Experimental Design}
\label{sec:benchmarks_setup}

To evaluate both the strengths and boundaries of our framework in a structured manner, we design five targeted experimental probes that map directly to Sections~\ref{sec:evolution_chronicles}--\ref{sec:ablations}:
\begin{enumerate}[leftmargin=1.5em, itemsep=2.6pt, topsep=3.0pt]
\item \textbf{Zero-Demonstration Policy Synthesis and Compute Scaling (Section~\ref{sec:evolution_chronicles}):}
\emph{Can offline search over verifiable rollouts synthesize competitive local policies from scratch with zero human demonstrations, and how does capability scale with active compute?}
Starting from minimal clean-room seeds behind the sensor firewall, we run the exact same three-tier RSI loop across manipulation and driving benchmarks, recording branching candidate trajectories, cascaded pruning efficiency, and root-cause failure attributions against measured \emph{active} offline GPU-hours.

\item \textbf{Contact-Rich Precision and Multi-Stage Manipulation (Section~\ref{sec:cross_domain_benchmarks}):}
\emph{Can compiled local code-and-tool policies handle millimeter contact tolerances, articulated mechanisms, long horizons, and dual-arm coordination?}
We freeze converged local policies ($\pi^* \in \Pi_{\text{local}}$) and evaluate them without subsampling across four standardized manipulation suites spanning single-arm tabletop and recessed-shelf tasks (LIBERO and NVIDIA RoboLab-120) as well as coordinated dual-arm tasks (RoboDojo and RoboTwin~2.0).

\item \textbf{Out-of-Distribution (OOD) Generalization and Perturbation Robustness (Section~\ref{sec:cross_domain_benchmarks}):}
\emph{Does evolving under noisy, privilege-free observations produce genuine 3D geometric and semantic invariance rather than memorized trajectories?}
We test frozen policies across unseen initial states, camera viewpoints, lighting, distractor clutter, and dynamic runtime shifts (LIBERO-Plus, LIBERO-PRO~1.0/2.0, the RoboTwin~2.0 randomized split, and RoboDojo clutter and blind splits), explicitly separating zero-shot OOD transfer, sealed blind holdouts, and full frozen evaluations.

\item \textbf{Cross-Domain Method Generality and Zero-Edit Hardware Transfer (Sections~\ref{sec:navsim_spotlight}--\ref{sec:real_robot_results}):}
\emph{Does the RSI methodology itself generalize beyond robotic manipulation, and do evolved policies deploy Zero-Shot onto real hardware?}
First, carrying over zero manipulation code, we apply the identical causal RSI loop to autonomous driving planning on non-reactive NAVSIM~v1 and reactive 3DGS-based NAVSIM~v2.
Second, we deploy converged manipulation policies onto a physical 7-DoF RGB-D workcell through a thin safety-only adapter with zero policy edits and zero cloud calls, validating hardware execution and upward residual attribution.

\item \textbf{Mechanism Contributions, Deployment Latency, and Cost Amortization (Section~\ref{sec:ablations}):}
\emph{Which emerged mechanisms drive accuracy, and how does our deployment state compare in runtime latency and cumulative cost under transparent hardware protocols?}
We perform controlled single-mechanism ablations, evaluate suite-wide per-episode neural inference time ($T_{\text{infer/ep}}$), step-amortized latency ($\bar{\Delta t}_{\text{step}}$), and control-loop blocking pauses ($\Delta t_{\text{call}}$) against chunked VLAs and multi-turn Robot-Use Agents (RUAs) with explicit GPU testbed disclosure and call-count scaling analysis, and compute offline-vs.-cloud break-even volume $N^*$.
\end{enumerate}

\subsection{Environments, Baselines, and Unified Protocol}
\label{sec:eval_protocol}

\paragraph{Evaluation Environments and Clean-Room Protocol.}
Our experiments span five standardized verifiable simulation suites---LIBERO and its three OOD suites~\cite{liu2023libero,fei2025liberoplus,zhou2025liberopro} ($24{,}200$ episodes), NVIDIA RoboLab-120~\cite{yang2026robolab} ($1{,}200$ ten-seed episodes), RoboDojo~\cite{robodojo2026} ($6{,}300$ three-seed episodes), RoboTwin~2.0~\cite{chen2025robotwin2} ($10{,}000$ hundred-seed episodes), and NAVSIM~v1/v2~\cite{dauner2024navsim,cao2025navsimv2} ($18{,}058$ traffic scenes)---together with a physical 7-DoF RGB-D robot workcell (summarized in Appendix~\ref{app:setup_details}, Table~\ref{tab:benchmark_overview}).
Across all six environments, every experiment enforces four invariant rules: (i)~zero demonstration data; (ii)~deployment-time cloud-free execution, where exported policies $\pi^* \in \Pi_{\text{local}}$ run standalone on a single local GPU co-hosting compact open-vocabulary perception models and motion-planning tools; (iii)~strict sensor-firewall isolation, prohibiting runtime access to ground-truth object poses, offline CAD meshes, simulator termination flags, or future traffic trajectories ($t > t_0$); and (iv)~three-way split isolation, restricting iterative search to small development cohorts while withholding sealed blind holdouts and locking checkpoints prior to full-scale evaluations (on-device VRAM budgets, parallel evaluation server specifications, and per-suite split rules appear in Appendix~\ref{app:setup_details}).

\paragraph{External Baseline Families and Metrics.}
We benchmark converged local policies against two primary external paradigms: (1)~demonstration-trained local models, spanning end-to-end VLAs, World-Action Models (WAMs), diffusion/imitation policies, and driving transformers trained on thousands of domain trajectories~\cite{chi2023diffusionpolicy,kim2024openvla,kim2025openvlaoft,black2024pi0,intelligence2025pi05,intelligence2026pi1,nvidia2025groot,li2025simplevlarl,li2026unimpa,wang2026hwm0,hu2023uniad,li2024hydramdp,li2025gtrs,rao2026drivetto}; and (2)~runtime-reasoning agents, including online cloud frontier agents and multi-turn local or streaming Robot-Use Agents (RUAs) that invoke language models inside the live control loop~\cite{guo2026fastrua,si2026pyruacoder,yao2026flashrua,yao2026streamrua}, alongside live December~2026 official leaderboard leaders.
Section~\ref{sec:results} reports official domain metrics across all suites---episodic success rate (\%) on manipulation benchmarks, Predictive Driver Model Score (PDMS)~\cite{dauner2024navsim} on NAVSIM~v1, and two-stage multiplicative Combined EPDMS~\cite{cao2025navsimv2} on reactive NAVSIM~v2---paired with active offline search GPU-hours, unified per-episode and step-equivalent runtime inference latency (Eq.~\ref{eq:unified_episode_latency}), and cost break-even volume $N^*$ (internal physical-contact and retention diagnostics are documented in Appendix~\ref{app:internal_metrics}).

\definecolor{mutedgray}{HTML}{64748B}
\FloatBarrier
\section{Results}
\label{sec:results}
\label{sec:experiments}
\label{sec:evaluation}

We evaluate our RSI pipeline under the clean-room protocols and inference-time cloud-free constraints defined in Section~\ref{sec:experimental_setup}.
Section~\ref{sec:evolution_chronicles} examines offline self-evolution dynamics and active compute scaling; Section~\ref{sec:cross_domain_benchmarks} compares converged manipulation policies against demonstration-trained models and online agents across four manipulation ecosystems (complete numerical tables appear in Appendix~\ref{app:manip_tables}); Section~\ref{sec:navsim_spotlight} evaluates cross-domain autonomous driving planning on NAVSIM~v1 and v2 (Appendix~\ref{app:driving_table}); Section~\ref{sec:real_robot_results} reports zero-edit physical robot deployment; and Section~\ref{sec:ablations} analyzes mechanism ablations, cost amortization, and unified deployment-time inference latency.

\subsection{Self-Evolution Chronicles and Emerged Capabilities}
\label{sec:evolution_chronicles}
\label{sec:evolved_capabilities}

\begin{figure}[!ht]
\centering
\includegraphics[width=0.93\linewidth]{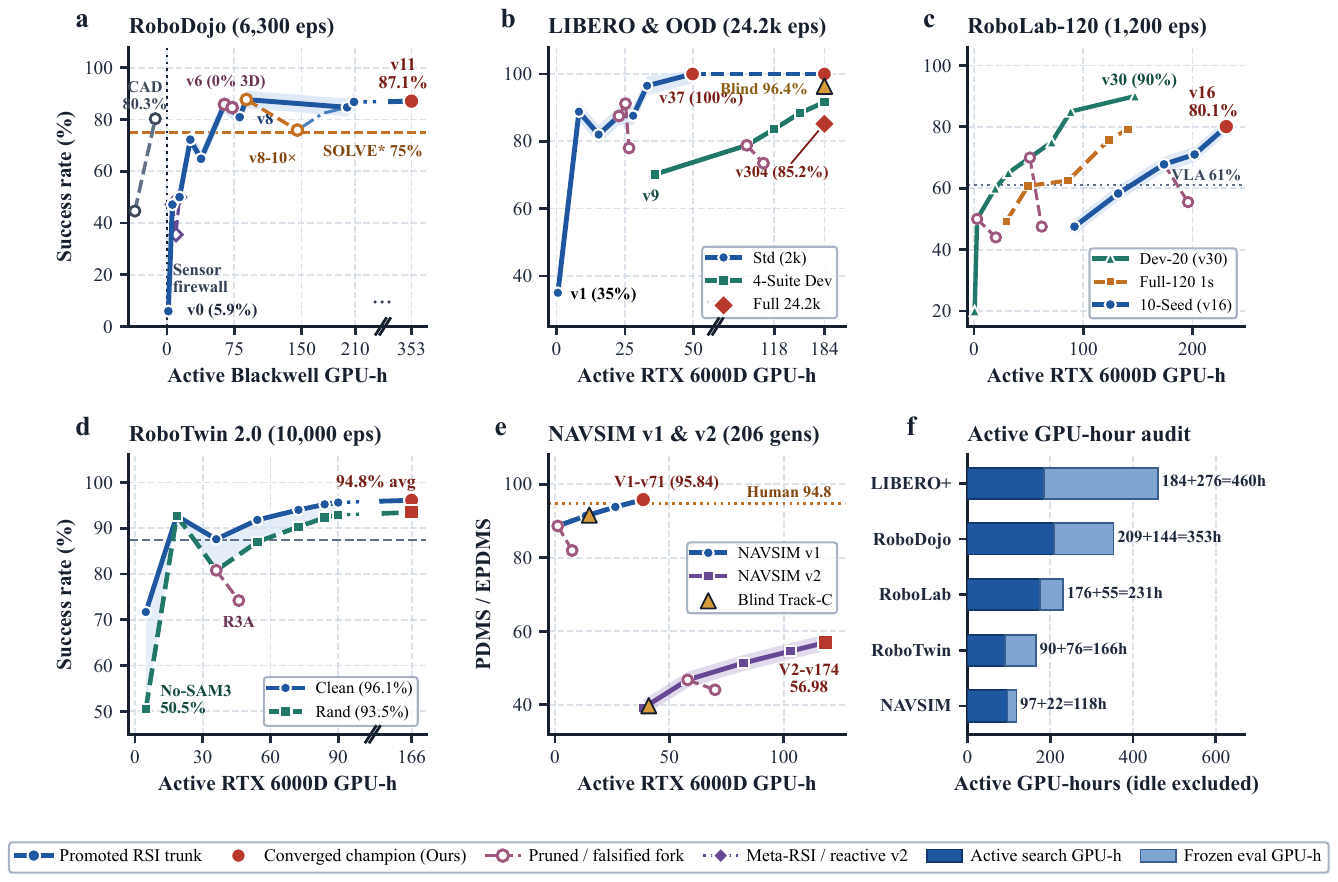}
\vspace{-2pt}
\caption{\textbf{Branching RSI trajectories across all five benchmarks vs.\ active GPU-hours.} \textbf{a--e,} Promoted trunks, pruned forks (hollow circles), Meta-RSI/crossover merges, and converged champions (\texttt{//} $\cdots$: axis breaks). \textbf{f,} Active offline search vs.\ frozen full-evaluation GPU-hours.}
\label{fig:three_chronicles}
\end{figure}

\begin{figure}[!ht]
\centering
\includegraphics[width=0.83\linewidth]{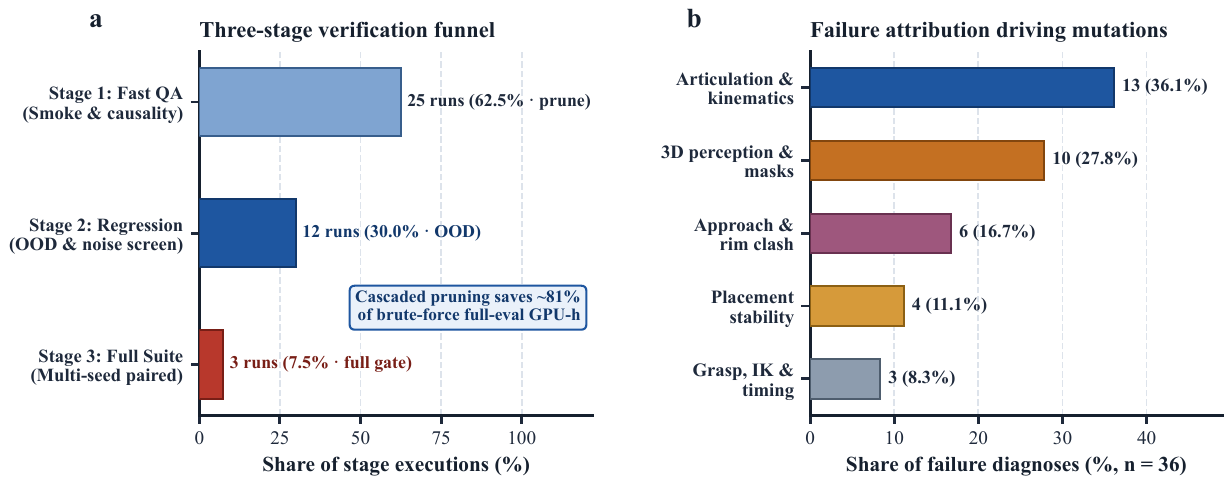}
\vspace{-2pt}
\caption{\textbf{Cascaded verification funnel and root-cause failure attribution.} \textbf{a,} Three-stage verification funnel ($25 \to 12 \to 3$ stage runs), saving $\sim 81\%$ brute-force GPU-hours. \textbf{b,} Empirical distribution of root-cause failure diagnoses driving code mutations.}
\label{fig:inter_intra_engine}
\end{figure}

Figures~\ref{fig:three_chronicles}--\ref{fig:inter_intra_engine} trace how one invariant three-tier harness evolves task policies, reusable skills, and Meta-RSI infrastructure across all five simulation suites, strictly separating small development cohorts, sealed blind holdouts ($17/17 = 100.0\%$ on RoboDojo and $54/56 = 96.4\%$ on Blind LIBERO-Plus), and frozen full-benchmark evaluations (converged perception-and-planning stacks are summarized in Appendix~\ref{app:converged_stack}, Table~\ref{tab:cross_domain_emergence}).
Because parallel rollout workers execute bursty verification funnels rather than running continuously across calendar days, Figure~\ref{fig:three_chronicles} plots capability directly against measured active GPU-hours with idle intervals excluded.

Across the five domains (Figure~\ref{fig:three_chronicles}f), active offline search consumes $90\text{--}209$ GPU-hours per benchmark ($90\,\text{h}$ on RoboTwin~2.0, $97\,\text{h}$ on NAVSIM~v1/v2, $176\,\text{h}$ on RoboLab-120, $184\,\text{h}$ across LIBERO and its three OOD suites, and $209\,\text{h}$ on RoboDojo), followed by $22\text{--}276$ GPU-hours for full frozen verification.
Every domain follows a consistent three-phase trajectory: rapid initial gains as closed-loop 3D grounding (pairing local Qwen3-VL-4B semantic parsing with SAM3 RGB-D segmentation and kinematic planners) replaces brittle open-loop heuristics; pruned offshoot branches or brief contraction dips whenever shortcut-reliant mutations fail causality, video-audit, or OOD gates; and steady Pareto convergence to frozen local champions reaching $87.1\%$ on RoboDojo, $100.0\%$ Standard / $85.2\%$ four-suite average on LIBERO, $80.08\%$ ten-seed accuracy on RoboLab-120, $94.80\%$ on RoboTwin~2.0, and $95.84$ PDMS / $56.98$ EPDMS on NAVSIM~v1/v2.

\paragraph{Verification Funnel and Failure Attribution (Figure~\ref{fig:inter_intra_engine}).}
Cascaded pruning keeps offline branching tractable: Stage~1 smoke and causality checks account for $62.5\%$ of stage executions and discard broken mutations within seconds, leaving only $7.5\%$ of candidates for full multi-seed Stage~3 sweeps and saving roughly $81\%$ of brute-force GPU-hours (Figure~\ref{fig:inter_intra_engine}a).
Post-episode failure diagnostics concentrate mutations on the dominant physical bottlenecks---articulation kinematics ($36.1\%$), 3D mask-to-point-cloud grounding ($27.8\%$), and approach or rim clearance ($16.7\%$; Figure~\ref{fig:inter_intra_engine}b, with event-driven local VLM role separation in Appendix~\ref{app:qwen_interface} and early-pruning / dip-to-emergence dynamics in Appendix~\ref{app:rsi_dynamics}).

\FloatBarrier
\subsection{Robotic Manipulation Benchmarks}
\label{sec:cross_domain_benchmarks}

\begin{figure}[!ht]
\centering
\includegraphics[width=0.81\linewidth]{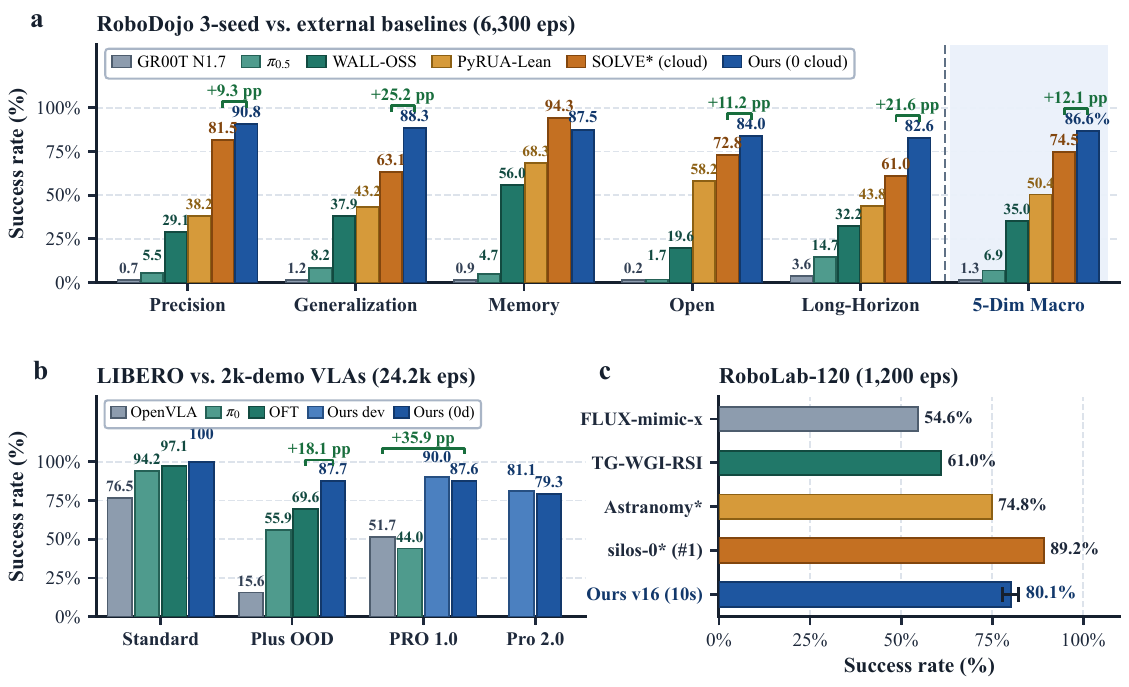}
\vspace{-3pt}
\caption{\textbf{External baseline comparisons across manipulation benchmarks.} \textbf{a,} RoboDojo ($6{,}300$ eps) vs.\ VLAs and agents. \textbf{b,} LIBERO OOD ($24{,}200$ eps, $0$ demos) vs.\ $2\text{k}$-demo VLAs. \textbf{c,} RoboLab-120 ten-seed evaluation ($80.08\%$) vs.\ official leaderboard.}
\label{fig:external_sota}
\end{figure}

\begin{figure}[!ht]
\centering
\includegraphics[width=0.83\linewidth]{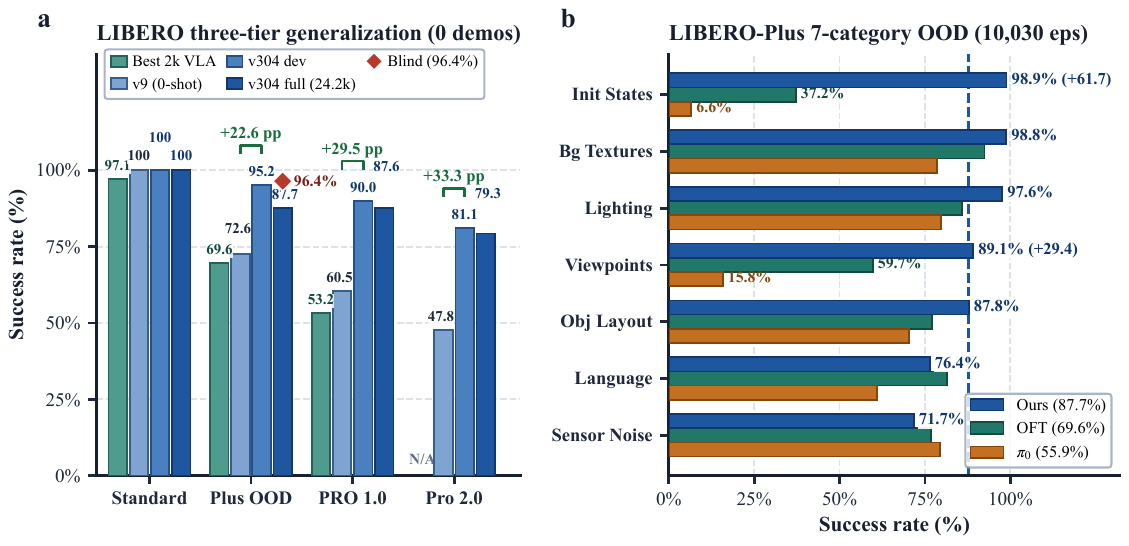}
\vspace{-3pt}
\caption{\textbf{Three-tier LIBERO rigor progression and 7-category OOD breakdown ($0$ demos).} \textbf{a,} Tier~1 zero-shot (v9), Tier~2 dev + $54/56$ blind (v304), and Tier~3 frozen $24{,}200$-ep scale ($100.0\%$ Std) vs.\ $2\text{k}$-demo VLAs. \textbf{b,} LIBERO-Plus 7-category accuracy ($10{,}030$ eps).}
\label{fig:libero_ood_breakdown}
\end{figure}

\begin{figure}[!ht]
\centering
\includegraphics[width=0.86\linewidth]{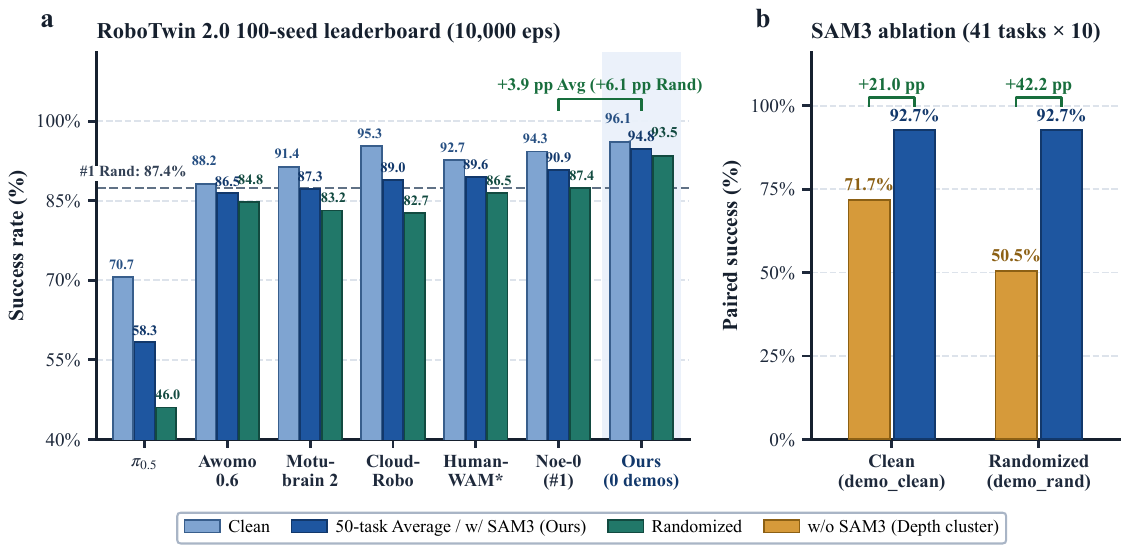}
\vspace{-3pt}
\caption{\textbf{Zero-demonstration evaluation on RoboTwin~2.0~\cite{chen2025robotwin2} ($50$ tasks, $10{,}000$ eps).} \textbf{a,} Clean, 50-task average, and randomized accuracy vs.\ top 39-model leaderboard entries ($0$ demos, cloud-free at inference). \textbf{b,} Paired SAM3 3D grounding ablation ($41$ tasks $\times 10$ seeds).}
\label{fig:robotwin2_results}
\end{figure}

Figures~\ref{fig:external_sota}--\ref{fig:robotwin2_results} compare our zero-demonstration, deployment-time cloud-free policies against demonstration-trained VLAs/WAMs and online foundation agents across all four manipulation benchmarks (full leaderboard tables appear in Appendix~\ref{app:manip_tables}, Tables~\ref{tab:robodojo_main}--\ref{tab:robotwin2_main}).

\paragraph{RoboDojo (Figure~\ref{fig:external_sota}a).}
Across $6{,}300$ official three-seed episodes spanning $54$ dual-arm configurations (Table~\ref{tab:robodojo_main}; per-task three-seed reliability and step-budget distributions in Appendix~\ref{app:manip_tables}, Figure~\ref{fig:robodojo_54task_scatter}), our converged local policy v11 achieves $86.6\%$ five-dimension macro accuracy ($87.1\%$ 54-task mean, with $30/54$ tasks $\ge 90\%$ and $100.0\%$ on the $17$-task blind holdout).
This exceeds end-to-end VLAs---including GR00T~N1.7~\cite{nvidia2025groot} ($1.3\%$), $\pi_{0.5}$~\cite{intelligence2025pi05} ($6.9\%$), WALL-OSS ($35.0\%$), and PhysBrain-1.5-VLA-3B ($45.8\%$)---by more than $40\,\text{pp}$, outperforms the online cloud agent NVIDIA SOLVE* ($75.0\%$) by $+11.6\,\text{pp}$ and the live five-dimension leader Q0-Preview ($68.9\%$) by $+17.7\,\text{pp}$, and matches the top cloud w/o-Open agent HexaShell* ($87.3\%$ vs.\ $87.5\%$, surpassing HyperBrain-RSI* at $86.1\%$~\cite{robodojo2026}) with zero runtime cloud calls.

\paragraph{NVIDIA RoboLab-120 (Figure~\ref{fig:external_sota}c).}
Under pure-language ten-seed evaluation across $1{,}200$ episodes (Table~\ref{tab:libero_robolab_main}, Panel~B), our local policy v16 reaches $80.08 \pm 2.24\%$.
Without demonstration data or cloud calls, it outperforms the top local VLA/WAM TG-WGI-RSI ($61.0\%$, $+19.1\,\text{pp}$), FLUX-mimic-x ($54.6\%$, $+25.5\,\text{pp}$), FLUX~3 Action ($42.9\%$, $+37.2\,\text{pp}$), post-trained local RUAs (PyRUA-Coder~1.0 at $61.2\%$~\cite{si2026pyruacoder} and Fast-RUA at $50.8\%$~\cite{guo2026fastrua}), and third-ranked online cloud agent Astranomy Agentic ($74.8\%$, $+5.3\,\text{pp}$), trailing only online cloud agents AMP1 ($86.0\%$) and silos-0 ($89.2\%$).

\FloatBarrier

\paragraph{LIBERO and Three OOD Perturbation Suites (Figures~\ref{fig:external_sota}b and \ref{fig:libero_ood_breakdown}).}
Supervised VLAs trained on $2{,}000$ demonstrations approach saturation on Standard LIBERO---reaching $99.1\%$ for SimpleVLA-RL~\cite{li2025simplevlarl}, $98.6\%$ for UniMPA~\cite{li2026unimpa}, and $97.1\%$ for OpenVLA-OFT~\cite{kim2025openvlaoft} (Table~\ref{tab:libero_robolab_main}, Panel~A)---yet drop sharply under OOD perturbations ($69.6\%$ for OpenVLA-OFT on Plus and $72.0\%$ for ASPIRE on PRO~\cite{lu2026aspire}).
Evolved on Standard tasks alone, our Tier~1 zero-shot policy (v9) already surpasses OpenVLA-OFT on Plus ($72.6\%$) and $\pi_{0.5}$ on PRO~1.0 ($60.5\%$).
At full frozen scale across all $24{,}200$ official episodes (Tier~3, v304, zero demonstrations), our policy achieves $100.0\%$ ($2{,}000/2{,}000$) on Standard LIBERO ($+0.9\,\text{pp}$ over SimpleVLA-RL), $87.7\%$ on LIBERO-Plus ($+2.4\,\text{pp}$ over UniMPA and $+18.1\,\text{pp}$ over OpenVLA-OFT), $87.6\%$ on LIBERO-PRO~1.0 ($+15.6\,\text{pp}$ over ASPIRE), and $79.3\%$ on dynamic Pro~2.0 ($85.2\%$ four-suite overall; $96.4\%$ on sealed Blind Plus).
As Figure~\ref{fig:libero_ood_breakdown}b shows, explicit 3D hand-eye geometry and wrist close-up checks preserve $98.9\%$ accuracy under robot initial-state shifts ($+61.7\,\text{pp}$ over OpenVLA-OFT) and $89.1\%$ under viewpoint shifts ($+29.4\,\text{pp}$).

\FloatBarrier

\paragraph{RoboTwin~2.0 (Figure~\ref{fig:robotwin2_results}).}
Across $50$ tasks $\times 100$ seeds ($10{,}000$ episodes; Table~\ref{tab:robotwin2_main}), our zero-demonstration local policy reaches $96.08\%$ on clean layouts, $93.52\%$ under strong domain randomization, and $94.80\%$ overall ($97.3\%$ randomization retention, holding $95.96\% / 93.04\%$ across $90$ unseen seeds per task).
This ranks first among all $39$ official leaderboard models, surpassing $\pi_{0.5}$ by $+36.5\,\text{pp}$, top board-evaluated CloudRobo-WM ($88.98\%$) by $+5.8\,\text{pp}$, first-place Noe-0-Preview ($90.87\%$, trained on $2{,}419$ demonstrations) by $+3.9\,\text{pp}$ ($+6.1\,\text{pp}$ randomized), and HWM-0 ($91.35\%$~\cite{wang2026hwm0}) by $+3.5\,\text{pp}$.
Paired $41$-task ablations (Figure~\ref{fig:robotwin2_results}b) confirm that open-vocabulary SAM3 grounding lifts randomized accuracy by $+42.2\,\text{pp}$ ($50.5\% \to 92.7\%$).

\FloatBarrier
\subsection{Beyond Robotics: Autonomous Driving Planning on NAVSIM v1/v2}
\label{sec:navsim_spotlight}

Evaluating autonomous driving planning on NAVSIM~v1 and v2~\cite{dauner2024navsim,cao2025navsimv2} directly tests cross-domain method generality (Figure~\ref{fig:navsim_results}; complete submetrics in Appendix~\ref{app:driving_table}, Table~\ref{tab:navsim_and_real}).
Sharing zero manipulation policy code, the exact same causal RSI loop---blocking future leakage ($t > t_0$) via static and zeroed-sensor causality gates, diagnosing failures counterfactually, pruning candidates in stages, and exporting standalone local planners---steadily improves closed-loop driving performance across both suites.

\begin{figure}[!ht]
\centering
\includegraphics[width=0.82\linewidth]{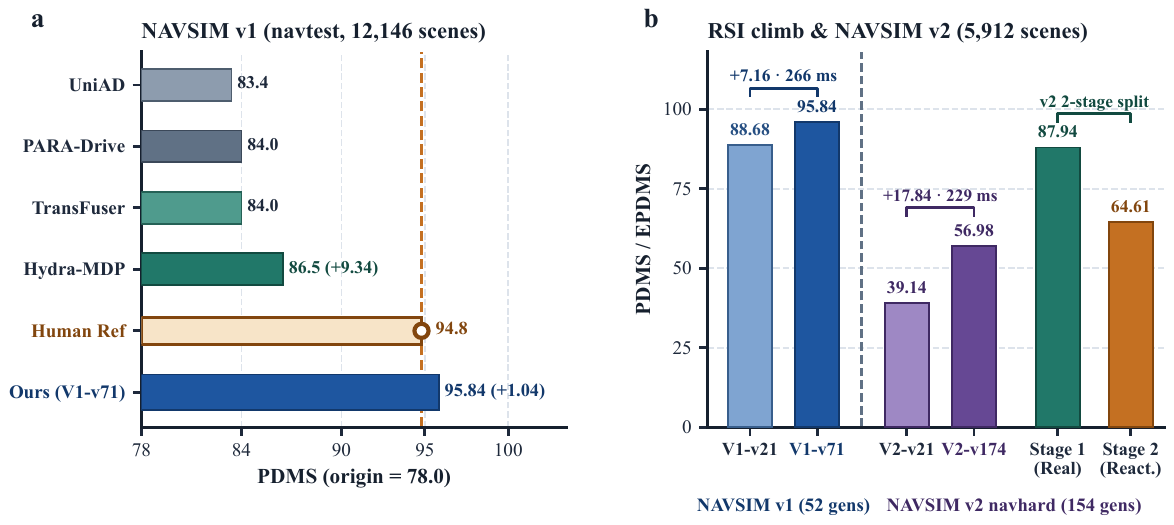}
\vspace{-3pt}
\caption{\textbf{Autonomous driving planning and evolution on NAVSIM v1 and v2~\cite{dauner2024navsim}.} \textbf{a,} NAVSIM~v1 ($12{,}146$ scenes) PDMS vs.\ baselines ($95.84 >$ Human $94.8$). \textbf{b,} Evolution across v1 ($52$ gens) and reactive v2 ($154$ gens).}
\label{fig:navsim_results}
\end{figure}

Over $52$ generations on NAVSIM~v1 ($12{,}146$ scenes), Track~D policy V1-v71 improves to $95.84$ PDMS ($+3.81$ over our v20 baseline at $266\,\text{ms}$ local GPU latency and zero cloud calls), surpassing DriveZero ($95.3$~\cite{drivezero2026}), DriveTTO ($95.54$~\cite{rao2026drivetto}), and logged Human driving ($94.8$), while trailing public leaderboard leader QuillDrive ($97.86$) by $2.02$ points.
Over $154$ generations on reactive two-stage NAVSIM~v2 ($5{,}912$ real and 3DGS scenes~\cite{cao2025navsimv2}), Track~D policy V2-v174 climbs $+17.06$ points over v20 to $56.98$ Combined EPDMS (Stage~1 $87.94$, Stage~2 $64.61$, $229\,\text{ms}$ Stage-1 latency)---outperforming AGC'25 winner GTRS-E ($49.4$~\cite{li2025gtrs}) by $+7.58$ and privileged PDM-Closed ($51.3$) by $+5.68$, matching DriveTTO ($57.10$~\cite{rao2026drivetto}), and trailing public leader AMC-Zel ($71.75$) by $14.77$ points, with Stage-2 extended comfort ($38.6\%$) remaining the primary bottleneck.
Because Track~D selects checkpoints using test scores without public submission, these positions indicate score comparisons rather than official ranks; under strict blind pre-test locking, Track~C (C-v17) achieves $91.64$ PDMS on v1 and $39.77$ Combined EPDMS on v2.

\subsection{Physical Robot Deployment}
\label{sec:real_robot_results}

Prior to hardware execution, offline evolution hardens candidate policies against injected depth noise, calibration drift, communication delay, and payload droop (Dev-20 hardening curves and internal contact diagnostics appear in Appendix~\ref{app:disturbance_hardening}, Figure~\ref{fig:sim_as_real_firewall} and Table~\ref{tab:agent_metrics}).
Exported local policies ($\pi^* \in \Pi_{\text{local}}$) deploy directly onto our physical 7-DoF RGB-D workcell through the thin safety-only host adapter with zero policy edits and zero runtime cloud API calls, across precision insertion, receptacle binning, and cluttered tabletop manipulation tasks.
Hardware rollouts directly validate our upward dual-path attribution loop (Section~\ref{sec:dual_loop}), separating policy-observability residuals ($\Delta_{\text{policy}}$, such as grip-latch hysteresis and rim-speckle filtering) from world-fidelity residuals ($\Delta_{\text{world}}$, such as local socket clearance and surface friction); ongoing multi-task hardware rollout videos and quantitative physical deployment updates are continuously published on our Project Page.

\FloatBarrier
\subsection{Ablation Studies, Cost Amortization, and Deployment Latency}
\label{sec:ablations}

\begin{figure}[!ht]
\centering
\includegraphics[width=0.90\linewidth]{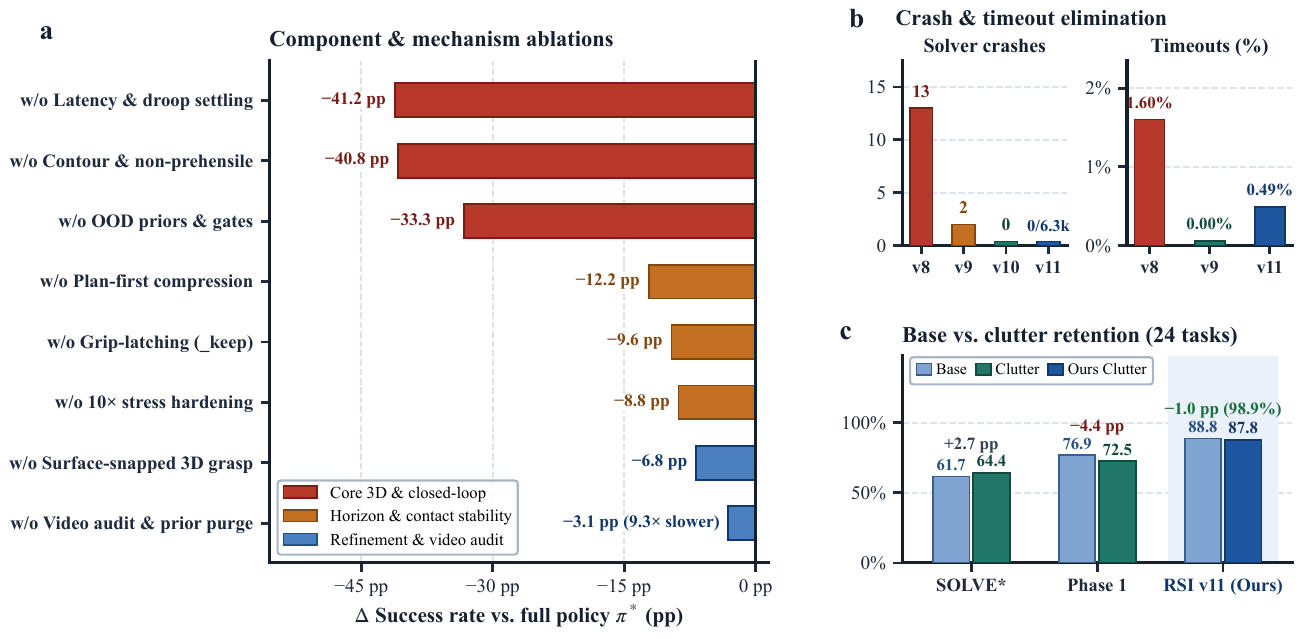}
\vspace{-2pt}
\caption{\textbf{Controlled mechanism ablation deltas, crash elimination, and clutter retention.} \textbf{a,} Ranked success-rate drops ($\Delta\text{pp}$). \textbf{b,} Physics solver crash ($13 \to 0/6{,}300$) and timeout elimination. \textbf{c,} Heavy-clutter retention ($98.9\%$).}
\label{fig:ablation_tornado}
\end{figure}

\paragraph{Controlled Mechanism Ablations and Operational Reliability (Figure~\ref{fig:ablation_tornado}).}
Figure~\ref{fig:ablation_tornado}a ranks controlled single-component ablations across our evolved local stack (full metrics in Appendix~\ref{app:ablations}, Table~\ref{tab:ablations}).
Removing open-vocabulary SAM3 segmentation under RoboTwin~2.0 domain randomization ($-42.2\,\text{pp}$) and closed-loop latency-and-droop settling ($-41.2\,\text{pp}$) causes the steepest degradation, followed by $2.0\,\text{mm}$ surface-contour and non-prehensile primitives ($-40.8\,\text{pp}$ on RoboLab-120) and zero-mesh expectation gates ($-33.3\,\text{pp}$ on dynamic LIBERO-Pro~2.0), whereas omitting behavioral video self-auditing costs $-3.1\,\text{pp}$ while running $9.3\times$ slower across the 54-task RoboDojo suite ($3{,}306\,\text{s}$ vs.\ $354\,\text{s}$; suite-wide perception caching, Plan-First horizon scheduling, and $11.9\,\text{GB}$ single-GPU BF16 VRAM profiles appear in Appendix~\ref{app:evolved_primitives}, Figure~\ref{fig:wallclock_efficiency}).
At the same time, contact-guarded execution eliminates physics solver crashes ($13 \to 0/6{,}300$ episodes; Figure~\ref{fig:ablation_tornado}b), holds winning trajectories to a $0.49\times$ median step-budget ratio ($0.49\%$ timeouts; Figure~\ref{fig:robodojo_54task_scatter}), and retains $98.9\%$ performance under heavy distractor clutter ($88.8\% \to 87.8\%$; Figure~\ref{fig:ablation_tornado}c).

\paragraph{Offline Search Cost Amortization.}
Across all five simulation benchmarks, active offline search requires $90\text{--}209$ GPU-hours per suite ($\sim\$108\text{--}\$209$ in cloud-equivalent compute, $\sim\$150$ median), after which exported local policies execute with zero runtime cloud API calls ($\$0.00/\text{ep}$).
Compared against online cloud frontier agents incurring $\$0.75\text{--}\$1.50$ per episode, one-time offline evolution reaches cost break-even at $N^* \approx 100\text{--}200$ deployed episodes and reduces cumulative cost by more than $99\%$ across $100{,}000$ trials (formal derivation and suite-by-suite amortization curves in Appendix~\ref{app:disturbance_hardening}, Eq.~\ref{eq:intelligence_amortization} and Figure~\ref{fig:scaling_breakeven}).

\begin{figure}[!ht]
\centering
\includegraphics[width=0.98\linewidth]{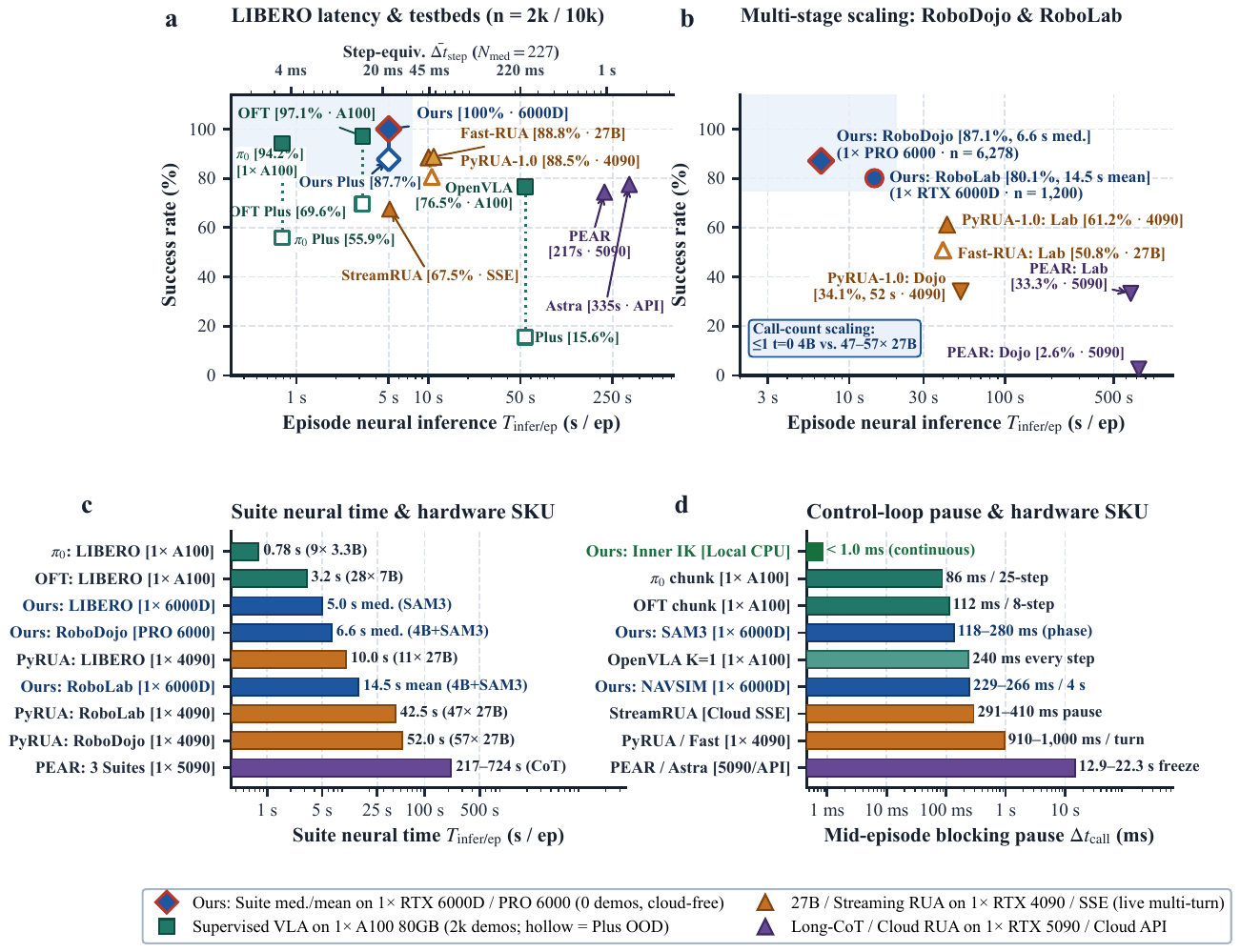}
\vspace{-2pt}
\caption{\textbf{Hardware-transparent suite-level runtime inference comparison across paradigms.} Every marker and bar explicitly labels its measured hardware SKU or API tier. \textbf{a,} LIBERO accuracy vs.\ episode neural inference time $T_{\text{infer/ep}}$ and step-amortized latency $\bar{\Delta t}_{\text{step}}$ ($N_{\text{med}} = 227$ steps)~\cite{kim2025openvlaoft,fei2025liberoplus,guo2026fastrua,si2026pyruacoder,yao2026streamrua}. \textbf{b,} Multi-stage scaling across full-suite RoboDojo ($n = 6{,}278$) and RoboLab-120 ($n = 1{,}200$)~\cite{guo2026fastrua,si2026pyruacoder}. \textbf{c,d,} Suite-level neural inference time and mid-episode control blocking pause with explicit hardware SKUs (full provenance in Table~\ref{tab:latency_provenance}).}
\label{fig:inference_pareto_rua}
\end{figure}

\FloatBarrier
\paragraph{Unified Runtime Inference and Cross-Hardware Comparability Analysis (Figure~\ref{fig:inference_pareto_rua}).}
Translating foundation-model reasoning into a low-latency, cloud-free deployment state requires careful measurement across distinct control architectures and hardware testbeds.
First, VLAs, Robot-Use Agents (RUAs), and our compiled local policies invoke neural models at different temporal granularities---every $K$ control steps for VLAs, every multi-step code-generation turn for RUAs, and at most once at $t = 0$ plus sparse phase transitions for our policies---so comparing raw per-step VLA latency directly against single-turn RUA latency would conflate incompatible decision units.
We therefore normalize all three paradigms onto a common denominator using suite-level Episode Neural Inference Time ($T_{\text{infer/ep}}$), Step-Amortized Equivalent Latency ($\bar{\Delta t}_{\text{step}} = T_{\text{infer/ep}} / N_{\text{steps}}$), and Mid-Episode Control Blocking Pause ($\Delta t_{\text{call}}$):
\begin{equation}
\begin{aligned}
T_{\text{infer/ep}}^{\text{VLA}} &= \frac{N_{\text{steps}}}{K}\,\Delta t_{\text{chunk}},
&\qquad
T_{\text{infer/ep}}^{\text{RUA}} &= N_{\text{turns}}\,\Delta t_{\text{turn}},
\\
T_{\text{infer/ep}}^{\text{Ours}} &= T_{\text{VLM}(t=0)} + T_{\text{SAM3}},
&\qquad
\bar{\Delta t}_{\text{step}} &= \frac{T_{\text{infer/ep}}}{N_{\text{steps}}}.
\end{aligned}
\label{eq:unified_episode_latency}
\end{equation}
Second, because published VLA and RUA papers benchmark inference on distinct native accelerators rather than a single unified machine, rigorous comparison requires disclosing every testbed SKU and separating hardware variation from architectural scaling (exact paper citations, formulas, and GPU SKUs appear in Appendix~\ref{app:latency_provenance}, Table~\ref{tab:latency_provenance}).
In Figure~\ref{fig:inference_pareto_rua}, our points report full-suite statistics profiled on a single local workstation GPU---$1 \times \text{NVIDIA RTX~6000D}$ ($84\,\text{GB}$) for LIBERO ($n = 2{,}000$ Standard / $10{,}030$ Plus episodes), RoboLab-120 ($n = 120$ tasks / $1{,}200$ ten-seed episodes), and NAVSIM ($n = 18{,}058$ scenes), and $1 \times \text{NVIDIA RTX PRO~6000}$ ($96\,\text{GB}$) for RoboDojo ($n = 6{,}278$ completed episodes across all $54$ tasks)---whereas external baselines reflect official single-GPU or cloud testbeds ($1 \times \text{A100}$ $80\,\text{GB}$ for VLAs~\cite{kim2025openvlaoft}; $1 \times \text{RTX~4090}$ for 27B PyRUA-Coder~1.0~\cite{si2026pyruacoder}; $1 \times \text{RTX~5090}$ for PEAR; local 27B GPU for Fast-RUA~\cite{guo2026fastrua}; and Cloud API / SSE for GPT-6 Astra and StreamRUA~\cite{yao2026streamrua}).

Because single-GPU BF16 memory bandwidth across A100, RTX~4090, RTX~5090, RTX~6000D, and RTX PRO~6000 spans roughly a $1\times\text{--}2.2\times$ envelope ($1.0\text{--}2.0\,\text{TB/s}$), sub-$2\times$ wall-clock differences reflect hardware heterogeneity, whereas the $3\times\text{--}50\times$ multi-stage gaps in Figure~\ref{fig:inference_pareto_rua} arise from hardware-independent neural call scaling:
\begin{enumerate}[leftmargin=1.5em, itemsep=2.2pt, topsep=3.0pt]
\item \textbf{Supervised VLAs ($1 \times \text{A100}$, $2{,}000$ demonstrations):} On Standard LIBERO ($N_{\text{med}} = 227$ steps), unchunked 7B OpenVLA ($K = 1$, $239.6\,\text{ms/step}$) consumes $54.4\,\text{s/ep}$ ($76.5\%$ Standard, $15.6\%$ Plus). Action-chunked OpenVLA-OFT ($K = 8$, $28$ calls, $3.18\,\text{s/ep}$) and 3.3B $\pi_0$ ($K = 25$, $9$ calls, $0.78\,\text{s/ep}$)~\cite{kim2025openvlaoft} remain faster in raw neural time than our SAM3-grounded policy on $1 \times \text{RTX~6000D}$ ($5.01\,\text{s/ep}$ median), confirming that our advantage over supervised VLAs is zero-demonstration synthesis and $+18.1\text{--}35.9\,\text{pp}$ OOD retention rather than raw single-pass neural speed (Figure~\ref{fig:inference_pareto_rua}a,c).
\item \textbf{Multi-Turn Robot-Use Agents ($1 \times \text{RTX~4090 / 5090 / Cloud API}$):} Autoregressive turn counts grow linearly with horizon complexity. On $1 \times \text{RTX~4090}$, 27B PyRUA-Coder~1.0 ($0.91\,\text{s/turn}$~\cite{si2026pyruacoder}) expands from $11.0$ turns on LIBERO ($10.05\,\text{s/ep}$, $88.5\%$) to $46.7$ turns on RoboLab-120 ($42.5\,\text{s/ep}$, $7.2\text{k}$ generated tokens, $61.2\%$) and $57.1$ turns on RoboDojo ($52.0\,\text{s/ep}$, $8.8\text{k}$ tokens, $34.1\%$), while Long-CoT PEAR on $1 \times \text{RTX~5090}$ escalates from $217\,\text{s/ep}$ to $643\text{--}724\,\text{s/ep}$ and every live turn freezes closed-loop control for $291\text{--}1{,}000\,\text{ms}$ (Figure~\ref{fig:inference_pareto_rua}b--d).
\item \textbf{Offline-Compiled Local RSI (Ours, $1 \times \text{RTX~6000D / PRO~6000}$, $0$ demos, cloud-free):} Compiling open-ended reasoning offline bounds runtime neural calls to at most one $t = 0$ local 4B VLM parse ($0$ VLM calls on LIBERO; $1.0$ call taking $4.87\,\text{s}$ on RoboLab-120) plus event-driven $3.4\,\text{GB}$ SAM3 segmentation. Across entire evaluation suites, neural compute remains nearly horizon-invariant---$5.01\,\text{s/ep}$ median on LIBERO ($20.3\,\text{ms/step}$; $100.0\%$ Standard, $87.7\%$ Plus), $6.60\,\text{s/ep}$ suite median on RoboDojo ($23.0\,\text{ms/step}$, $87.1\%$), $14.51\,\text{s/ep}$ mean neural time on RoboLab-120 ($80.08\%$; $43.87\,\text{s}$ ten-seed median total episode wall-clock), and $229\text{--}266\,\text{ms}$ per $4.0\,\text{s}$ NAVSIM plan---while deterministic inner-loop 3D and kinematic feedback ticks continuously at $< 1.0\,\text{ms}$ on local CPU (a concrete single-task execution timeline is examined separately in Appendix~\ref{app:egg_basket_case}).
\end{enumerate}
\FloatBarrier

\section{Related Work}
\label{sec:related}

\paragraph{Visuomotor Imitation and Vision-Language-Action Models.}
Large-scale behavior cloning and generative action modeling have substantially advanced continuous robot control.
Trajectory-diffusion and action-chunking architectures such as ACT~\cite{zhao2023act} and Diffusion Policy~\cite{chi2023diffusionpolicy}, together with vision-language-action (VLA) foundation models including RT-2~\cite{brohan2023rt2}, Octo~\cite{octo2024}, OpenVLA~\cite{kim2024openvla}, OpenVLA-OFT~\cite{kim2025openvlaoft}, $\pi_0$~\cite{black2024pi0}, $\pi_0$-FAST~\cite{pertsch2025fast}, $\pi_{0.5}$~\cite{intelligence2025pi05}, and GR00T~N1~\cite{nvidia2025groot}, avoid online cloud LLM latency at deployment by compiling perception-to-action mappings directly into local neural weights.
A similar trend shapes autonomous driving planning on benchmarks such as NAVSIM~\cite{dauner2024navsim}, where end-to-end sensorimotor transformers and multi-target proposal scorers---including TransFuser~\cite{chitta2022transfuser}, UniAD~\cite{hu2023uniad}, PARA-Drive~\cite{weng2024paradrive}, and Hydra-MDP~\cite{li2024hydramdp}---achieve sub-$100\,\text{ms}$ onboard inference.
Despite their runtime efficiency, purely neural policies typically demand substantial in-domain demonstration data or post-training adaptation (or demonstration multiplication~\cite{mandlekar2023mimicgen}) when contact tolerances, viewpoints, or embodiments shift~\cite{fei2025liberoplus,zhou2025liberopro}, remain vulnerable to compounding exposure bias over multi-stage horizons, and offer limited white-box diagnosability when contact fails.
Our pipeline preserves the inference-time cloud-free, zero-API-cost real-time execution profile of local policies while removing demonstration-data requirements by evolving inspectable geometric and closed-loop control code offline through verifiable experience (Section~\ref{sec:bridge_sim_as_real}), operating with zero runtime privileged-state access and no base-model fine-tuning on simulator ground truth.

\paragraph{Foundation Models as Online Agents and Code Policies.}
Representing physical behavior as executable code provides natural compositionality, explicit state tracking, and geometric precision.
Early embodied language-model systems---including SayCan~\cite{ahn2022saycan}, Code as Policies~\cite{liang2023codeaspolicies}, ProgPrompt~\cite{singh2023progprompt}, VoxPoser~\cite{huang2023voxposer}, and ReKep~\cite{huang2024rekep}---showed that frontier models can translate open-ended instructions into Python control routines, 3D value maps, and relational keypoint constraints paired with GPU motion planners~\cite{sundaralingam2023curobo}.
However, one-shot open-loop code generation breaks under real-world depth holes, communication latency, and millimeter insertion clearances, whereas keeping a large VLM online inside the live control loop adds multi-second pauses, safety risks during trial-and-error recovery, and an ongoing cloud API bill on every episode; even recent post-trained and streaming Robot-Use Agents (RUAs)---such as Fast-RUA~\cite{guo2026fastrua}, PyRUA-Coder~1.0~\cite{si2026pyruacoder}, FlashRUA~\cite{yao2026flashrua}, and StreamRUA~\cite{yao2026streamrua}---still rely on live autoregressive code-generation or spotter turns ($291\text{--}1{,}000\,\text{ms}$) during task execution.
We resolve this dilemma by front-loading frontier-model reasoning into across-episode offline program evolution inside parallel verifiable simulation (Section~\ref{sec:bridge_sim_as_real}) and exporting a standalone local runtime for within-episode closed-loop adaptation (Section~\ref{sec:sim2real}), where a local 4B perceptual reader handles $t=0$ visual grounding while evolved 3D point-cloud and kinematic primitives run closed-loop control at $<1\,\text{ms}$ per inner tick and zero online API cost.

\paragraph{Real-to-Sim World Construction and Digital Cousins.}
Closing the sim-to-real loop requires simulated worlds that combine visual realism~\cite{kerbl20233dgs}, functional millimeter-scale contact geometry, calibrated dynamics, and scene diversity.
Reconstruction-centric digital twins---such as RialTo~\cite{torne2024rialto}, SplatSim~\cite{qureshi2025splatsim}, PolaRiS~\cite{jain2025polaris}, RE3Sim~\cite{han2026re3sim}, GSWorld~\cite{jiang2026gsworld}, and deformable twins like PhysTwin~\cite{jiang2025phystwin}---recover high-fidelity replicas of individual scenes, yet typically rely on fiducial rigs, manual articulation authoring, or default rigid-body parameters.
Generative scene and digital-cousin pipelines---including RoboGen~\cite{wang2023robogen}, Holodeck~\cite{yang2024holodeck}, ACDC~\cite{dai2024acdc}, WorldComposer~\cite{lu2026worldcomposer}, and SimFoundry~\cite{ranawaka2026simfoundry}---expand layout diversity automatically, but one-way scripts and convex mesh hulls often seal task-critical cavities or smooth gear teeth while leaving physics uncalibrated.
Recent staged-agent Real2Sim pipelines~\cite{chen2026agenticreal2sim,li2026arstag} add visual or rollout critics within fixed stage graphs, while Real2Worlds2Real~\cite{gu2026real2worlds2real} introduces skill-guided tool orchestration to build editable twins, functional cousins, and calibrated physics with procedural skill distillation.
Building on code-based parametric world construction (Section~\ref{sec:real2sim}), our pipeline unifies world code $C_{\text{sim}}$ and policy code $C_{\pi}$ inside one dual-loop repository (Section~\ref{sec:dual_loop}), enforces a pre-flight sensor firewall with injected real-world errors from iteration zero (Section~\ref{sec:sensor_boundary}), purges performative wrappers via video self-auditing, and validates the same closed-loop architecture across manipulation~\cite{liu2023libero,chen2025robotwin2}, zero-edit physical robot deployment, and autonomous driving~\cite{dauner2024navsim}.

\paragraph{Program Synthesis, Library Learning, and Evolutionary Self-Improvement.}
Our method builds on classical and modern work in evolutionary program search, counterexample-guided synthesis, and library learning.
Genetic Programming~\cite{koza1992gp} established population-based search over executable programs, while counterexample-guided inductive synthesis (CEGIS)~\cite{solarle2006sketching} formalized iterative refinement against falsifying execution traces.
DreamCoder~\cite{ellis2021dreamcoder} introduced wake-sleep library learning that compresses program description length over reusable abstractions, and PowerPlay~\cite{schmidhuber2013powerplay} formalized continual capability expansion without regression on prior tasks.
With modern language models, Reflexion~\cite{shinn2023reflexion} showed across-episode improvement via verbal episodic memory without weight updates, FunSearch~\cite{romera2024funsearch} and AlphaEvolve~\cite{novikov2025alphaevolve} paired LLM program mutation with automated evaluators for mathematical and algorithmic discovery, Voyager~\cite{wang2023voyager} accumulated executable skill libraries in symbolic game worlds, and Eureka~\cite{ma2024eureka} and DrEureka~\cite{ma2024dreureka} evolved reinforcement-learning reward functions and domain-randomization schedules in physics simulators.
Unlike open-ended goal-invention systems~\cite{schmidhuber2013powerplay,wang2023voyager} that invent their own curricula, our offline program evolution solves externally specified physical tasks under strict contact-quality checks; and unlike unconstrained recursive improvers such as STOP~\cite{zelikman2023stop} and the Darwin G{\"o}del Machine~\cite{zhang2026dgm}, our coupled Policy RSI, Skill RSI, and rate-limited Meta-RSI layers ($C_{\pi}, K_t, H_t$) operate strictly behind an immutable verification kernel $V_0$, clean-room sensor firewalls, and three-view video self-auditing.

\section{Conclusion and Future Work}
\label{sec:conclusion_future}
\label{sec:related_limitations}
\label{sec:roadmap_related}
\label{sec:conclusion}

Our core takeaway is straightforward.
Generality in physical intelligence does not mean expecting a policy evolved on Benchmark~1 to run directly on an unrelated Benchmark~2, nor does it require large-scale demonstration datasets or keeping a slow, expensive cloud model inside the live control loop.
Instead, our methodology itself is general across physical domains: inside any verifiable environment, the exact same self-improving loop---blocking simulator shortcuts, diagnosing failures from verifiable rollouts, evolving and pruning candidate code at scale, and exporting standalone local policies---converges to high-reliability controllers across four robotic manipulation ecosystems (LIBERO across three rigor tiers up to $100.0\%$ [$2{,}000/2{,}000$] on official Standard LIBERO, $85.19\%$ across $24{,}200$ episodes, and $54/56 = 96.43\%$ blind holdout; RoboLab-120 v16 at $80.08\%$ across $1{,}200$ ten-seed episodes; RoboDojo at $86.6\%$ macro / $87.1\%$ 54-config mean across $6{,}300$ episodes; and RoboTwin~2.0 at $96.08\%$ clean / $93.52\%$ randomized [$\#1$ across $10{,}000$ episodes]) as well as non-robotic autonomous driving planning (NAVSIM~v1 $95.84$ PDMS $>$ Human $94.8$; reactive NAVSIM~v2 $56.98$ Combined EPDMS), while transferring Zero-Shot onto physical robot hardware with zero runtime cloud calls.
By detailing the complete RSI architecture, clean-room verification protocols, and empirical failure-attribution analyses, this report establishes a practical foundation for deployment-time cloud-free physical intelligence across verifiable environments.

\subsection{Limitations}
\label{sec:limitations_future}

Despite strong performance across verifiable simulation benchmarks and initial hardware deployment, our current system exhibits three practical limitations that motivate our next phase of research:
\begin{enumerate}[leftmargin=1.5em, itemsep=2.5pt, topsep=3.0pt]
\item \textbf{Search Efficiency on Long-Horizon and Fine-Grained Tasks:} On long-horizon multi-stage tasks and fine-grained, high-precision manipulation, our in-simulation RSI search is not yet sufficiently sample- and compute-efficient. Credit-assigning compounding errors across extended horizons and isolating subtle contact failures still require substantial parallel rollout budgets and iterative evolution rounds.
\item \textbf{Capability Ceiling of Pre-Built Perception and Motion-Control Toolkits:} Currently, our in-simulation RSI relies heavily on off-the-shelf perception models and low-level motion-control packages as frozen callable modules. Because these external toolkits carry inherent capability ceilings, evolved \texttt{Sim-as-Real} policies remain bounded by the upper limit of composing existing tools. In future work, we plan to incorporate selective gradient backpropagation to optimize these relatively self-contained modules in-domain, lifting component-level ceilings and further improving real-world engineering deployment stability.
\item \textbf{Deployment-Time Verification Reliability on Physical Hardware:} During physical robot deployment, environment verification---such as judging whether a task has genuinely succeeded---still depends in part on lightweight local VLMs, which can suffer from occasional misjudgments. Moving forward, we will continue addressing concrete deployment-stage challenges within this paradigm, including using frontier models in simulation to pre-develop code-based verifiers that combine robot proprioceptive states with programmatic perceptual checks ahead of hardware deployment.
\end{enumerate}

\subsection{Future Work}
\label{sec:future_scaling}
\label{sec:transfer_scaling}
\label{sec:frozen_method_protocol}
\label{sec:experiential_pretraining}
\label{sec:evidence_boundary}
\label{sec:roadmap}

Building on these observations and our closed-loop scaling framework, our future research focuses on four primary directions:
\begin{enumerate}[leftmargin=1.5em, itemsep=2.6pt, topsep=3.0pt]
\item \textbf{Co-Evolving System~0 Control and Perception Inside the RSI Loop:}
Because foundational low-level modules (\emph{System~0}---underlying motion-control primitives and perception models) directly govern the capability upper bound of high-level RSI synthesis, keeping them frozen limits achievable contact precision.
We plan to bring \emph{System~0} motion-control and perception layers directly into the closed-loop RSI cycle itself, while incorporating selective gradient backpropagation to adapt and strengthen low-level perception modules in-domain.

\item \textbf{Automated Real-World Verifiable Environment Pipelines:}
Scaling self-improvement directly on physical hardware requires automated, trustworthy real-world verification.
We will strengthen an automated pipeline for constructing verifiable physical environments---combining vision-language models as semantic verifiers with real-robot execution data to synthesize code-based, hardware-executable verifiable environments that run reliably during physical deployment.

\item \textbf{Faster, Higher-Fidelity Simulation Reconstruction Toward Online Policies:}
We will push toward substantially faster and more accurate real-to-sim (\texttt{Real2Sim}) scene and physics reconstruction.
Once physical reconstruction becomes sufficiently fast and accurate on the fly, even direct trajectory and data replay generated inside simulation can transfer Zero-Shot onto real hardware---transforming the overall system from an offline policy-compilation pipeline into a genuinely online policy engine.

\item \textbf{Cross-Domain Experience Reuse and Deployment-State Scaling Signals:}
Moving beyond purely vertical exploration within isolated environments, we will continually investigate cross-domain reuse and generality of accumulated experience, reusable skills, and evolved policies, while searching for true robot \emph{deployment-state} scaling signals under this paradigm (extending the pre-registered cross-world freeze-gate and experiential power-law protocol formalized in Appendix~\ref{app:cross_world_protocol}, Eqs.~\ref{eq:factorial_isolation}--\ref{eq:two_layer_amortization}).
\end{enumerate}

\vspace{6pt}
\phantomsection
\section*{Authors and Team Contributions}
\label{sec:contributions}
\addcontentsline{toc}{section}{Authors and Team Contributions}

\noindent\textbf{Synthoid.ai Physical Intelligence Research Team}

\vspace{4pt}
{\noindent\raggedright\normalsize\bfseries\color{pureblack}
\mbox{Wei Chen\textsuperscript{+}}, \mbox{Ruihao Xiao\textsuperscript{+}}, \mbox{Rufeng Xiao}, \mbox{Zihan Yang}, \mbox{Aoxiang Gong},\\
\mbox{Boran Zhang}, \mbox{Jae Kyu Choi}, \mbox{Jieqi Chen}, \mbox{Jiayu Wu}, \mbox{Xinhai Sun\textsuperscript{+,\,$\ast$}}\par}
\vspace{3pt}
{\noindent\small\color{pureblack}\textsuperscript{+}Project Lead \quad \textsuperscript{$\ast$}Corresponding Author\par}

\vspace{5pt}
\begin{itemize}[leftmargin=1.5em, itemsep=2.2pt, topsep=2.0pt]
\item \textbf{Project Leadership and System Direction:} Wei Chen\textsuperscript{+}, Ruihao Xiao\textsuperscript{+}, and Xinhai Sun\textsuperscript{+,\,$\ast$} led overall research direction, closed-loop RSI architecture design, clean-room verification standards, and technical report writing.
\item \textbf{Core Research and Engineering Execution:} Wei Chen, Ruihao Xiao, Rufeng Xiao, Zihan Yang, Aoxiang Gong, Boran Zhang, Jae Kyu Choi, Jieqi Chen, Jiayu Wu, and Xinhai Sun jointly developed and verified the editable \texttt{Real2Sim} world-construction pipeline, the parallel \texttt{Sim-as-Real} evolution engine across robotic manipulation and autonomous driving benchmarks, the standalone on-device local runtime ($\Pi_{\text{local}}$), and \texttt{Sim2Real} physical hardware deployment.
\end{itemize}

\clearpage
\phantomsection
\addcontentsline{toc}{section}{References}
{\footnotesize\setlength{\bibsep}{0.6pt}\linespread{1.0}\selectfont
\bibliographystyle{unsrtnat}
\bibliography{references}}

\clearpage
\addtocontents{toc}{\protect\setcounter{tocdepth}{1}}
\appendix
\definecolor{appborder}{HTML}{27272A}
\definecolor{apprule}{HTML}{D4D4D8}
\definecolor{appheadbg}{HTML}{F4F4F5}
\newsavebox{\appverbatimbox}
\let\appblackleaders\blacktocleaders
\newcommand{\apptocsec}[3]{%
  \par\addvspace{10.5pt}%
  \noindent\makebox[1.8em][l]{\textbf{\textcolor{tocred}{#1}}}%
  \textbf{\hyperref[#2]{\textcolor{tocred}{#3}}}\hfill\textbf{\textcolor{pureblack}{\pageref{#2}}}\par\vspace{2.6pt}%
}
\newcommand{\apptocsub}[3]{%
  \noindent\hspace*{1.8em}\makebox[2.4em][l]{\textcolor{tocred}{#1}}%
  \hyperref[#2]{\textcolor{tocred}{#3}}\nobreak\appblackleaders\nobreak\makebox[1.85em][r]{\textcolor{pureblack}{\pageref{#2}}}\par\vspace{3.6pt}%
}

\noindent{\LARGE\bfseries\color{pureblack} Appendix}\par
\vspace{8pt}
{\noindent\normalsize\color{pureblack}This appendix organizes supplementary technical specifications, extended quantitative leaderboards, and on-device policy anatomy and evolution dynamics in the exact logical order of our closed-loop RSI methodology and empirical evaluation.
\hyperref[app:repo]{\textcolor{tocred}{Appendix~A}} specifies our experimental environments, anti-overfitting split isolation, compute hardware (\hyperref[app:setup_details]{\textcolor{tocred}{Sec.~A.1}}), runtime sensor-firewall audit, perturbation schedule, and clean-room verification harness (\hyperref[app:harness_eng]{\textcolor{tocred}{Sec.~A.2}}).
\hyperref[app:tables]{\textcolor{tocred}{Appendix~B}} archives the final converged on-device policy stacks (\hyperref[app:converged_stack]{\textcolor{tocred}{Sec.~B.1}}), full leaderboard tables across robotic manipulation and autonomous driving (\hyperref[app:manip_tables]{\textcolor{tocred}{Sec.~B.2}}), controlled component ablations, real-error hardening, internal readiness diagnostics, and offline compute amortization (\hyperref[app:ablations]{\textcolor{tocred}{Sec.~B.3}}), together with exact literature provenance and cross-hardware comparability rules for all runtime latency comparisons (\hyperref[app:latency_provenance]{\textcolor{tocred}{Sec.~B.4}}).
Finally, \hyperref[app:policy_anatomy]{\textcolor{tocred}{Appendix~C}} analyzes the pure on-device runtime compute profile and emerged manipulation primitives (\hyperref[app:evolved_primitives]{\textcolor{tocred}{Sec.~C.1}}), walks through a concrete evolved policy case study on fragile egg-and-basket manipulation (\hyperref[app:egg_basket_case]{\textcolor{tocred}{Sec.~C.2}}), examines automated early pruning and contraction-to-emergence dynamics (\hyperref[app:rsi_dynamics]{\textcolor{tocred}{Sec.~C.3}}), and derives our pre-registered protocol for horizontal cross-world transfer (\hyperref[app:cross_world_protocol]{\textcolor{tocred}{Sec.~C.4}}).\par}
\vspace{8pt}
{\begingroup\normalsize\setlength{\parindent}{0pt}\hypersetup{linkcolor=tocred}%
\apptocsec{A}{app:repo}{Experimental Setup, Sensor Firewall, and Clean-Room Harness}
\apptocsub{A.1}{app:setup_details}{Evaluation Environments, Split Isolation, and Compute Hardware}
\apptocsub{A.2}{app:harness_eng}{Sim-to-Real Information Boundary, Perturbation Schedule, and Clean-Room Harness}
\apptocsec{B}{app:tables}{Extended Benchmark Leaderboards, Ablations, and Runtime Provenance}
\apptocsub{B.1}{app:converged_stack}{Final Converged Cross-Domain Policy Stacks and Meta-RSI Summary}
\apptocsub{B.2}{app:manip_tables}{Robotic Manipulation and Autonomous Driving Detailed Leaderboards}
\apptocsub{B.3}{app:ablations}{Controlled Component Ablations, Real-Error Hardening, and Cost Amortization}
\apptocsub{B.4}{app:latency_provenance}{Baseline Runtime Latency Provenance and Cross-Hardware Comparability}
\apptocsec{C}{app:policy_anatomy}{Evolved On-Device Policy Anatomy, Case Study, and Evolution Dynamics}
\apptocsub{C.1}{app:evolved_primitives}{On-Device Runtime Compute Profile and Emerged Manipulation Primitives}
\apptocsub{C.2}{app:egg_basket_case}{Concrete Policy Case Study: Fragile Egg-and-Basket Manipulation}
\apptocsub{C.3}{app:rsi_dynamics}{Evolutionary Search Dynamics: Early Pruning, Contraction Dips, and Emergence}
\apptocsub{C.4}{app:cross_world_protocol}{Pre-Registered Protocol for Cross-World Transfer and Experiential Scaling}
\endgroup}
\vspace{8pt}
\clearpage

\titlespacing*{\subsection}{0pt}{9.0pt}{3.5pt}

\section{Experimental Setup, Sensor Firewall, and Clean-Room Harness}
\label{app:repo}

\subsection{Evaluation Environments, Split Isolation, and Compute Hardware}
\label{app:setup_details}

Table~\ref{tab:benchmark_overview} summarizes the six evaluation environments used in Section~\ref{sec:experimental_setup}, their embodiment domains, primary capability probes, hardware-equivalent runtime observation channels $\tilde{o}_t$, and official evaluation scales.

\begin{table}[!ht]
\centering
\caption{\textbf{Summary of evaluation environments, probed capabilities, and official evaluation scale.} Every environment enforces zero human demonstration data, zero privileged simulator states at runtime, and zero deployment-time cloud API calls.}
\label{tab:benchmark_overview}
\vspace{2.5pt}
\resizebox{\linewidth}{!}{%
\small
\renewcommand{\arraystretch}{1.15}
\setlength{\tabcolsep}{5.0pt}
\begin{tabular}{@{}>{\raggedright\arraybackslash}p{3.4cm}>{\raggedright\arraybackslash}p{2.9cm}>{\raggedright\arraybackslash}p{4.3cm}>{\raggedright\arraybackslash}p{2.8cm}>{\raggedright\arraybackslash}p{3.2cm}@{}}
\toprule
\textbf{Environment} & \textbf{Domain \& Embodiment} & \textbf{Primary Capabilities Probed} & \textbf{Runtime Input $\tilde{o}_t$} & \textbf{Official Evaluation Scale} \\
\midrule
LIBERO \& 3 OOD Suites~\cite{liu2023libero,fei2025liberoplus,zhou2025liberopro} & Single-arm tabletop (Franka) & Zero-shot OOD transfer, 7-axis viewpoint/init shifts \& dynamic shifts & Multi-view RGB-D, proprio, language & $24{,}200$ episodes ($40$ tasks across $4$ suites) \\
NVIDIA RoboLab-120~\cite{yang2026robolab} & Single-arm tabletop \& shelf & Broad task diversity, articulated shelves \& pure-language grounding & RGB-D, proprio, raw language & $1{,}200$ episodes ($120$ tasks $\times 10$ seeds) \\
RoboDojo~\cite{robodojo2026} & Dual-arm contact-rich & Precision insertion, memory, long-horizon \& heavy-clutter retention & 3-view RGB-D, proprio, language & $6{,}300$ episodes ($54$ configs, $3$ seeds) \\
RoboTwin~2.0~\cite{chen2025robotwin2} & Dual-arm ALOHA-AgileX & Coordinated dual-arm control \& strong visual/layout randomization & Multi-view RGB-D, proprio, language & $10{,}000$ episodes ($50$ tasks $\times 100$ seeds) \\
NAVSIM~v1 / v2~\cite{dauner2024navsim,cao2025navsimv2} & Autonomous driving (on-road) & Cross-domain method transfer \& reactive closed-loop traffic planning & Multi-camera \& causal ego state ($t \le t_0$) & $12{,}146$ v1 / $5{,}912$ v2 traffic scenes \\
Physical Robot Cell & 7-DoF arm + RGB-D rig & Zero-edit on-device transfer \& upward real-to-sim residual attribution & Overhead \& wrist RGB-D, joint state & Physical hardware trials (Cloud-free) \\
\bottomrule
\end{tabular}%
}
\end{table}

\paragraph{Per-Environment Task Structure and Anti-Overfitting Split Isolation.}
\begin{itemize}[leftmargin=1.4em, itemsep=2.0pt, topsep=2.5pt]
\item \textbf{LIBERO and Three OOD Perturbation Suites~\cite{liu2023libero,fei2025liberoplus,zhou2025liberopro}:} Single-arm Franka tabletop manipulation across spatial, object, goal, and multi-stage tasks ($2{,}000$ official Standard episodes across $40$ tasks, $50$ initializations per task), paired with three OOD suites ($22{,}200$ OOD episodes; $24{,}200$ total): \emph{LIBERO-Plus} ($10{,}030$ episodes across seven perturbation axes: robot initial states, camera viewpoints, lighting, background textures, object layouts, language rephrasings, and sensor noise), \emph{LIBERO-PRO~1.0} ($2{,}000$ compositional task, object, and spatial shift episodes), and \emph{LIBERO-Pro~2.0} ($10{,}170$ dynamic runtime shift episodes). To prevent test-set leakage, we isolate three rigor tiers: \emph{Tier~1} True Zero-Shot OOD transfer (v9, evolved on Standard tasks alone with zero OOD exposure), \emph{Tier~2} small-split multi-OOD development ($827$ episodes) audited on $56$ untouched sealed Blind Plus tasks (v304), and \emph{Tier~3} full frozen evaluation across all $24{,}200$ official episodes.
\item \textbf{NVIDIA RoboLab-120~\cite{yang2026robolab}:} GPU-simulated tabletop and recessed-shelf manipulation spanning $120$ tasks across simple ($64$ tasks), moderate ($39$ tasks), and complex ($17$ tasks) tiers ($1{,}200$ official episodes across $10$ random seeds), covering container packing, planar pushing, articulated shelf extraction, stacking, and object reorientation from raw natural-language instructions alone (zero task-ID lookup tables and zero simulator termination flags). We distinguish our primary 10-seed frozen evaluation (v16, $961/1{,}200 = 80.08 \pm 2.24\%$) from single-seed $\text{seed}=0$ development verification (v9, $120/120$) and the separate 3-seed Dev-20 error-hardening cohort (v30, $60$ episodes per regime).
\item \textbf{RoboDojo~\cite{robodojo2026}:} Contact-rich dual-arm manipulation over $54$ configurations ($6{,}300$ official three-seed episodes) across five capability dimensions---\emph{Precision}, \emph{Generalization}, \emph{Memory}, \emph{Open-World}, and \emph{Long-Horizon}---supplemented by $17$ sealed blind holdout configurations and $24$ paired clean-versus-heavy-clutter configurations ($1{,}800$ paired episodes).
\item \textbf{RoboTwin~2.0~\cite{chen2025robotwin2}:} Dual-arm manipulation on an ALOHA-AgileX embodiment across $50$ tasks ($10{,}000$ official episodes: $100$ seeds per task split evenly between $5{,}000$ clean tabletop trials and $5{,}000$ domain-randomized trials varying clutter distractors, surface textures, lighting, and table heights). Offline evolution accesses only $10$ development seeds per task, reserving $90$ strictly unseen evaluation seeds per task ($9{,}000$ unseen episodes).
\item \textbf{NAVSIM~v1 and v2~\cite{dauner2024navsim,cao2025navsimv2}:} Real-world autonomous driving trajectory planning over a $4.0\,\text{s}$ horizon from causal multi-camera and ego-state inputs ($t \le t_0$). NAVSIM~v1 (navtest, $12{,}146$ scenes) evaluates non-reactive closed-loop PDMS against logged traffic, whereas NAVSIM~v2 (navhard, $5{,}912$ scenes: $450$ real logs + $5{,}462$ synthetic 3DGS scenes) evaluates two-stage multiplicative Combined EPDMS under reactive background traffic. We report both blind-locked checkpoints (\textbf{Track~C}, C-v17, locked before full test execution) and test-selected checkpoint comparisons (\textbf{Track~D}, V1-v71 and V2-v174, reported strictly as score comparisons rather than official leaderboard ranks).
\item \textbf{Physical Robot Workcell:} A 7-DoF manipulation workcell equipped with calibrated overhead and wrist-mounted RGB-D cameras, executing exported $\Pi_{\text{local}}$ policies through a thin safety-only host adapter across precision insertion, receptacle binning, and cluttered tabletop tasks with zero policy edits and zero cloud calls.
\end{itemize}

\paragraph{On-Device Runtime Footprint, Offline Compute Servers, and Baseline Scope.}
Offline candidate generation, failure diagnosis, and tree search are orchestrated by a frontier model, whereas every exported deployment policy $\pi^* \in \Pi_{\text{local}}$ executes standalone on a \textbf{single local GPU} co-hosting lightweight open-vocabulary perception models (Qwen3-VL-4B at $8.5\,\text{GB}$ BF16 VRAM and SAM3 at $3.4\,\text{GB}$ BF16 VRAM; $11.9\,\text{GB}$ total footprint) alongside local kinematic, grasp-synthesis, and motion-planning libraries.
Parallel offline rollouts and full multi-seed verification sweeps run on Linux nodes equipped with dual-socket Intel Xeon Platinum 8473C CPUs ($208$ hardware threads) paired with NVIDIA RTX PRO~6000 Blackwell GPUs ($96\,\text{GB}$ VRAM, $2\,\text{TB}$ system RAM; used for RoboDojo) and NVIDIA RTX~6000D GPUs ($84\,\text{GB}$ VRAM, $256\,\text{GB}$ system RAM; used for LIBERO, RoboLab-120, RoboTwin~2.0, and NAVSIM~v1/v2).
External comparisons combine peer-reviewed baseline checkpoints with live official December~2026 public leaderboard entries (Appendix~\ref{app:tables}); Physical Intelligence's closed-weight December~2026 $\pi_1$ release~\cite{intelligence2026pi1} reports only an internal $6\,\text{min}\,53\,\text{s}$ ($413\,\text{s}$) $50\%$-progress horizon on proprietary hardware prompts rather than public LIBERO, RoboTwin~2.0, or RoboDojo scores, leaving $\pi_{0.5}$~\cite{intelligence2025pi05} as the latest publicly benchmarked $\pi$-series baseline.

\FloatBarrier
\subsection{Sim-to-Real Information Boundary, Perturbation Schedule, and Clean-Room Harness}
\label{app:harness_eng}
\label{app:info_audit}
\phantomsection\label{app:observatory}%

To prevent policies from exploiting non-deployable simulator shortcuts (Section~\ref{sec:sensor_boundary}), Table~\ref{tab:info_reachability} audits all thirteen simulator and hardware observation channels across our manipulation suites, while Table~\ref{tab:perturbation_spec} defines the injected real-world error distribution $\mathcal{D}_{\text{real}}$ across clean, nominal, and harsh regimes.

\begin{table}[!ht]
\centering
\caption{\textbf{Sim-to-Real information boundary audit across four manipulation benchmarks.} Pre-flight checks block privileged simulator state $s_t$ from the runtime policy $\pi(\tilde{o}_t)$, while preserving post-episode traces $D(\tau)$ strictly for offline diagnosis.}
\label{tab:info_reachability}
\vspace{2.5pt}
\resizebox{\linewidth}{!}{%
\small
\renewcommand{\arraystretch}{1.10}
\setlength{\tabcolsep}{5.2pt}
\begin{tabular}{@{}lccccc@{}}
\toprule
\textbf{Simulator / Hardware Information Channel ($13$ Audited)} & \textbf{LIBERO} & \textbf{RoboLab-120} & \textbf{RoboDojo} & \textbf{RoboTwin~2.0} & \textbf{Runtime Policy $\pi(\tilde{o}_t)$} \\
\midrule
\multicolumn{6}{@{}l@{}}{\textit{I. Banned Simulator Shortcuts (Blocked from $\pi(\tilde{o}_t)$; Read-Only in Post-Episode Diagnostics $D(\tau)$)}} \\
1. Ground-truth 6-DoF object poses \& 3D bounding boxes & Exposed & Exposed & Exposed & Exposed & Blocked ($\times$) \\
2. Offline 3D CAD object meshes in live pose tracking~\cite{wen2024foundationpose} & Exposed & Exposed & Exposed & Exposed & Blocked ($\times$) \\
3. Live simulator success or episode-termination flags & Exposed & Exposed & Exposed & Exposed & Blocked ($\times$) \\
4. Task-identifier \& scene-name plan lookup tables & Exposed & Exposed & Exposed & Exposed & Blocked ($\times$) \\
5. Hardcoded table heights \& brittle color thresholds & Exposed & Exposed & Exposed & Exposed & Blocked ($\times$) \\
\midrule
\multicolumn{6}{@{}l@{}}{\textit{II. Degraded Hardware Channels (Perturbed via $\tilde{o}_t = \Phi_{\text{real}}(s_t) + \epsilon_t$; Table~\ref{tab:perturbation_spec})}} \\
6. RGB-D depth maps (sensor noise + missing specular pixels) & Ideal / Noisy & Ideal & Ideal & Ideal / DR & Perturbed ($\sim + \epsilon$) \\
7. Camera extrinsics (calibration drift + live wrist kinematics) & Fixed & Fixed & Fixed & Fixed / DR & Perturbed ($\sim + \epsilon$) \\
8. Sensing-and-control communication delay & $0\,\text{ms}$ & $0\,\text{ms}$ & $0\text{--}40\,\text{ms}$ & $0\,\text{ms}$ & Perturbed ($\sim + \epsilon$) \\
9. Arm \& gripper droop under payload weight & Unmodeled & Unmodeled & Modeled & Unmodeled & Perturbed ($\sim + \epsilon$) \\
\midrule
\multicolumn{6}{@{}l@{}}{\textit{III. Clean Hardware-Native Channels (Available Unchanged in $\tilde{o}_t$)}} \\
10. Multi-view RGB camera streams (overhead + wrist views) & Native & Native & Native & Native & Allowed ($\checkmark$) \\
11. Robot kinematic model (forward \& inverse kinematics) & Native & Native & Native & Native & Allowed ($\checkmark$) \\
12. Joint angles, velocities, \& gripper jaw width & Native & Native & Native & Native & Allowed ($\checkmark$) \\
13. Raw natural-language task instruction & Native & Native & Native & Native & Allowed ($\checkmark$) \\
\bottomrule
\end{tabular}%
}
\end{table}

\begin{table}[!ht]
\centering
\caption{\textbf{Injected real-world error distribution $\mathcal{D}_{\text{real}}$ and piecewise robust fitness weights.} Policies evolve across clean, nominal, and harsh error regimes during offline search so transfer gaps close prior to hardware execution.}
\label{tab:perturbation_spec}
\vspace{2.5pt}
\resizebox{\linewidth}{!}{%
\small
\renewcommand{\arraystretch}{1.10}
\setlength{\tabcolsep}{6.5pt}
\begin{tabular}{@{}lccc@{}}
\toprule
\textbf{Perturbed Hardware Channel / Selection Weight} & \textbf{Clean Regime} & \textbf{Nominal Real-Error} & \textbf{Harsh Real-Error} \\
\midrule
Depth sensor noise / missing specular pixels & $0.0\,\text{mm}$ / $0\%$ & $\pm 2.5\,\text{mm}$ / $4\%$ & $\pm 4.5\,\text{mm}$ / $8\%$ \\
Camera calibration drift (position / angle) & $0.0\,\text{mm}$ / $0.0^\circ$ & $2.0\,\text{mm}$ / $0.5^\circ$ & $4.0\,\text{mm}$ / $1.0^\circ$ \\
Control communication delay / payload droop & $0\,\text{ms}$ / $0.0\,\text{mm}$ & $60\,\text{ms}$ / $2.5\,\text{mm}$ & $120\,\text{ms}$ / $5.0\,\text{mm}$ \\
\midrule
Early-stage fitness weight in $F(\pi)$ ($J_{\text{clean}} < \tau_c$) & $0.50$ & $0.50$ & $0.00$ \\
Mature-stage fitness weight in $F(\pi)$ ($J_{\text{clean}} \ge \tau_c$) & $0.20$ & $0.50$ & $0.30$ \\
\bottomrule
\end{tabular}%
}
\end{table}

\begin{figure}[!ht]
\centering
\includegraphics[width=\linewidth]{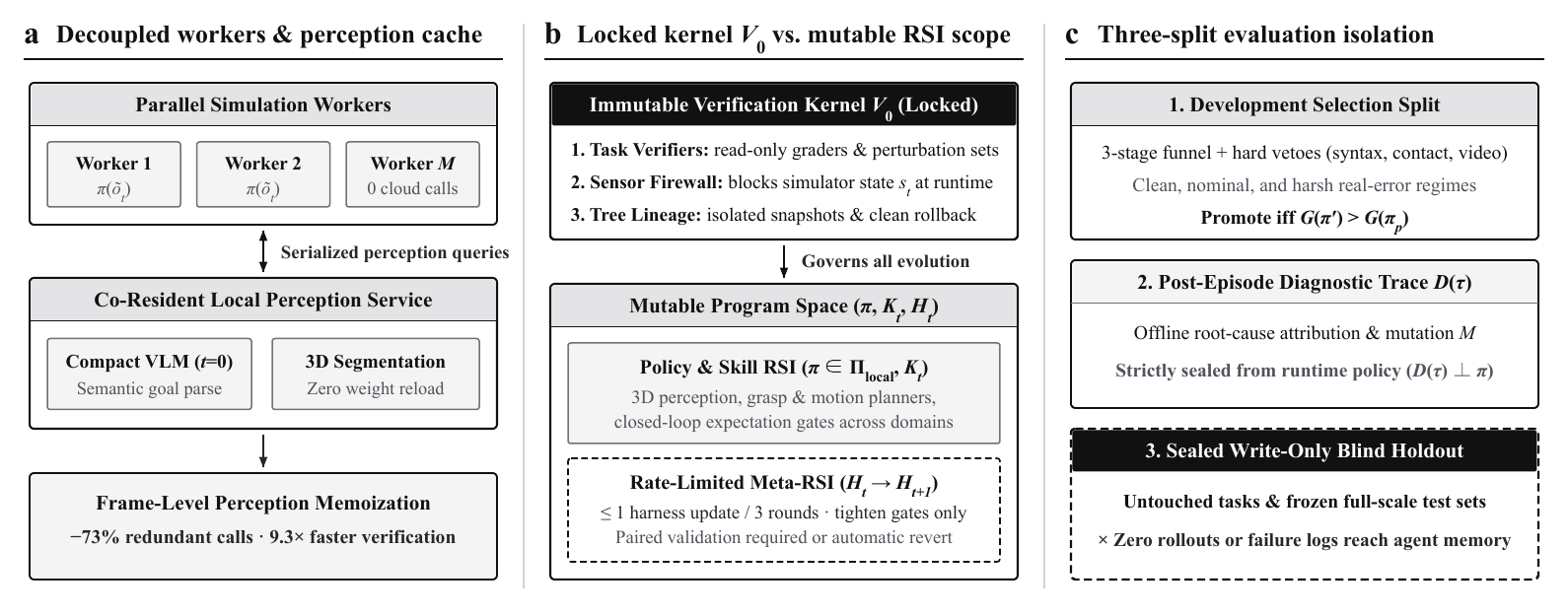}
\vspace{-2pt}
\caption{\textbf{Architectural safeguards of the clean-room evaluation harness.} \textbf{a,} Decoupled parallel simulation workers, shared local perception service, and frame-level memoization ($9.3\times$ speedup). \textbf{b,} Immutable verification kernel $V_0$ governing Policy/Skill RSI and rate-limited Meta-RSI. \textbf{c,} Three-split isolation separating development selection, offline diagnostics $D(\tau)$, and sealed write-only blind holdouts.}
\label{fig:rsi_harness_details}
\end{figure}

Figure~\ref{fig:rsi_harness_details} illustrates the three architectural safeguards that keep multi-hundred-round evolution fast and free of evaluator leakage:
\begin{enumerate}[leftmargin=1.5em, itemsep=1.8pt, topsep=2.5pt]
\item \textbf{Piecewise adaptive scoring and three-stage verification funnel:} Inside the hard-gated acceptance score $\mathcal{G}(\pi)$ (Eq.~\ref{eq:hard_gate_contract}), continuous fitness $F(\pi)$ shifts selection weight from clean task completion $J_{\text{clean}}$ onto perturbed regimes ($J_{\text{nom}}, J_{\text{harsh}}$) once clean competence reaches threshold $\tau_c$:
\begin{equation}
F(\pi) =
\begin{cases}
0.50\,J_{\text{clean}}(\pi) + 0.50\,J_{\text{nom}}(\pi), & J_{\text{clean}}(\pi) < \tau_c, \\[3pt]
0.20\,J_{\text{clean}}(\pi) + 0.50\,J_{\text{nom}}(\pi) + 0.30\,J_{\text{harsh}}(\pi), & J_{\text{clean}}(\pi) \ge \tau_c.
\end{cases}
\label{eq:adaptive_fitness}
\end{equation}
Pre-flight static syntax checks veto any candidate referencing simulator state $s_t$; Stage~1 smoke checks prune $62.5\%$ of candidates in seconds and Stage~2 perturbed screens prune another $30.0\%$, advancing only the top $7.5\%$ to full paired-seed Stage~3 evaluation.
\item \textbf{Decoupled parallel workers and frame-level perception memoization:} Parallel rollout workers query a shared co-resident local perception service without reloading weights per episode, while frame-level caching eliminates $73\%$ of redundant segmentation calls during iterative replays ($9.3\times$ faster verification; Figure~\ref{fig:rsi_harness_details}a).
\item \textbf{Immutable kernel $V_0$ and three-split isolation:} Rate-limited Meta-RSI harness upgrades ($\le 1$ per three rounds) operate strictly outside locked kernel $V_0$ (Figure~\ref{fig:rsi_harness_details}b), while development selection ($\mathcal{G}(\pi)$), post-episode diagnostics ($D(\tau) \perp \pi$), and write-only blind holdouts remain isolated (Figure~\ref{fig:rsi_harness_details}c).
\end{enumerate}

\clearpage

\section{Extended Benchmark Leaderboards, Ablations, and Runtime Provenance}
\label{app:tables}

\subsection{Final Converged Cross-Domain Policy Stacks and Meta-RSI Summary}
\label{app:converged_stack}

Table~\ref{tab:cross_domain_emergence} documents the final converged local perception, planning, and control stacks ($\pi^* \in \Pi_{\text{local}}$) verified directly from our frozen evaluation rollouts across all five benchmark suites, alongside the Meta-RSI harness upgrades discovered autonomously during offline search.

\begin{table}[!ht]
\centering
\caption{\textbf{Final converged on-device policy stacks and autonomous Meta-RSI upgrades across all five benchmarks.} Every exported policy executes standalone on a single local GPU with zero deployment-time cloud API calls.}
\label{tab:cross_domain_emergence}
\vspace{2.5pt}
\resizebox{\linewidth}{!}{%
\small
\renewcommand{\arraystretch}{1.14}
\setlength{\tabcolsep}{5.0pt}
\begin{tabular}{@{}>{\raggedright\arraybackslash}p{3.3cm}>{\raggedright\arraybackslash}p{6.2cm}>{\raggedright\arraybackslash}p{4.8cm}>{\raggedright\arraybackslash}p{4.8cm}@{}}
\toprule
\textbf{Benchmark Suite} & \textbf{Final Converged Local Policy Stack ($\pi^* \in \Pi_{\text{local}}$)} & \textbf{Autonomous Harness Fixes (Meta-RSI)} & \textbf{Deployment-Time Cloud-Free Profile} \\
\midrule
\textbf{LIBERO \& OOD Suites}\newline (v304: $24{,}200$ episodes) &
Deterministic language goal parser ($0$ runtime VLM calls) + frame-cached 3-view SAM3 3D RGB-D point-cloud debiasing and close-range wrist expectation checks &
Strict runtime-vs.-simulator isolation, wrist-view scan memoization ($-75\%$ scan steps), and online control-delay estimation ($668 \to 460$ steps) &
$100.0\%$ Std ($2{,}000/2\text{k}$), $85.19\%$ 4-suite; $5.01\,\text{s/ep}$ ($20.3\,\text{ms/step}$) median compute ($0$ cloud calls) \\
\addlinespace[2.5pt]
\textbf{NVIDIA RoboLab-120}\newline (v16: $1{,}200$ eps, $10$ seeds) &
Single $t = 0$ local Qwen3-VL-4B semantic JSON target/receptacle parse + SAM3 wrist/gaze RGB-D segmentation + GraspGen, $2.0\,\text{mm}$ contour grasping, motion planner, and tilt-loading &
Per-worker isolated file output ($-20\%$ parallel worker crashes) and deterministic cross-process random seeding &
v16: $961 / 1{,}200$ ($80.08\%$, $10$ seeds); $14.51\,\text{s/ep}$ mean policy compute ($4.87\,\text{s}$ $t{=}0$ VLM; $0$ cloud calls) \\
\addlinespace[2.5pt]
\textbf{RoboDojo}\newline (v11: $6{,}300$ episodes) &
Single $t = 0$ local Qwen3-VL-4B semantic parse + cached 3-view SAM3 3D antipodal grasping, single-pass \emph{Plan-First} multi-object scheduler across $19$ skills, and closed-loop delay/droop settling &
OpenGL camera-axis projection repair, kinematic 3D overlay de-ghosting for behavioral video audits, and frame-level perception caching &
$87.1\%$ 54-cfg ($86.6\%$ 5-dim; $17/17$ blind); $6.60\,\text{s/ep}$ ($23.0\,\text{ms/step}$) median compute ($0$ cloud calls) \\
\addlinespace[2.5pt]
\textbf{RoboTwin 2.0}\newline (R7: $50$ tasks, $10{,}000$ eps) &
Co-resident open-vocabulary SAM3 3D point-cloud OBB grounding ($+42.2\,\text{pp}$ randomized gain over depth clustering) + phase-locked dual-arm ALOHA-AgileX coordination &
Zero-regression 100-seed exact-parity funnel gates and paired SAM3-vs.-depth diagnostic sweeps &
$96.08\%$ clean / $93.52\%$ rand ($94.80\%$ avg; $90$ unseen seeds $95.96 / 93.04\%$; $0$ cloud calls) \\
\addlinespace[2.5pt]
\textbf{NAVSIM v1 / v2}\newline ($12{,}146$ / $5{,}912$ scenes) &
Causal multi-camera perception ($t \le t_0$) + multi-modal trajectory proposal generator scored by decoupled kinematic, drivable-area, TTC, and comfort critics &
Pre-flight causality gate blocking future-trajectory leaks ($t > t_0$) and zeroed-sensor test preventing blind ego extrapolation &
$266\,\text{ms}$ (v1) / $229\,\text{ms}$ (v2 Stage-1) per $4.0\,\text{s}$ plan ($95.84$ PDMS / $56.98$ EPDMS; $0$ cloud calls) \\
\bottomrule
\end{tabular}%
}
\end{table}

\subsection{Robotic Manipulation and Autonomous Driving Detailed Leaderboards}
\label{app:manip_tables}
\label{app:driving_table}

\begin{figure}[!ht]
\centering
\includegraphics[width=0.90\linewidth]{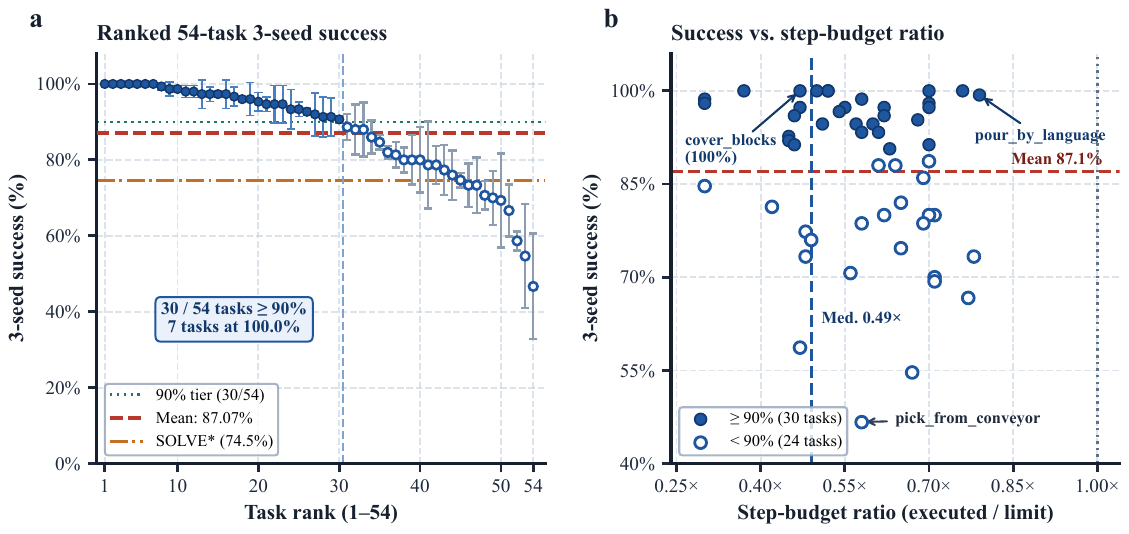}
\vspace{-2pt}
\caption{\textbf{Per-task three-seed reliability and step-budget efficiency across all $54$ RoboDojo configurations ($6{,}300$ official episodes).} \textbf{a,} Ranked three-seed task completion ($87.07 \pm 1.20\%$ macro; $30/54$ tasks $\ge 90\%$ and $7/54$ at $100.0\%$). \textbf{b,} Task success rate vs.\ normalized winning step-budget utilization $\rho_{\text{step}}$ ($0.49\times$ suite median, $p_{90} = 0.68\times$, $0$ physics-solver crashes, $22$ unstable simulator resets, $31$ step-limit timeouts [$0.49\%$]).}
\label{fig:robodojo_54task_scatter}
\end{figure}

Tables~\ref{tab:robodojo_main}--\ref{tab:navsim_and_real} archive the complete numerical leaderboard comparisons corresponding to Sections~\ref{sec:cross_domain_benchmarks}--\ref{sec:navsim_spotlight} (Figures~\ref{fig:external_sota}--\ref{fig:navsim_results}), accompanied by the per-task reliability and step-budget distribution across all $54$ RoboDojo configurations in Figure~\ref{fig:robodojo_54task_scatter}.

\begin{table}[!ht]
\centering
\caption{\textbf{RoboDojo official three-seed manipulation benchmark ($6{,}300$ episodes, $54$ configurations).} Comparing end-to-end VLAs, online foundation agents, our early offline-CAD prototype, and our converged zero-CAD policy v11 ($17/17 = 100.0\%$ blind holdout, deployment-time cloud-free).}
\label{tab:robodojo_main}
\label{tab:robodojo_official}
\vspace{2.5pt}
\resizebox{\linewidth}{!}{%
\small
\renewcommand{\arraystretch}{1.13}
\setlength{\tabcolsep}{4.8pt}
\begin{tabular}{@{}llccccccccc@{}}
\toprule
\textbf{Method} & \textbf{Paradigm} & \textbf{Offline CAD} & \textbf{Cloud Calls} & \textbf{Precision} & \textbf{General.} & \textbf{Memory} & \textbf{Open} & \textbf{Long-Horiz.} & \textbf{5-Dim Macro} & \textbf{54-Cfg Macro} \\
\midrule
GR00T N1.7~\cite{nvidia2025groot} & End-to-End VLA & No & $0$ & $0.7$ & $1.2$ & $0.9$ & $0.2$ & $3.6$ & $1.3$ & -- \\
$\pi_{0.5}$~\cite{intelligence2025pi05} & End-to-End VLA & No & $0$ & $5.5$ & $8.2$ & $4.7$ & $1.7$ & $14.7$ & $6.9$ & -- \\
WALL-OSS & End-to-End VLA & No & $0$ & $29.1$ & $37.9$ & $56.0$ & $19.6$ & $32.2$ & $35.0$ & -- \\
PyRUA-Lean & Foundation Agent & No & $>0$ & $38.2$ & $43.2$ & $68.3$ & $58.2$ & $43.8$ & $50.4$ & -- \\
Q0-Preview (Qoo Tech)~\cite{robodojo2026} & Live 5-Dim \#1 & No & $>0$ & -- & -- & -- & $75.0$ & -- & $68.9$ (5-dim) & -- \\
NVIDIA SOLVE* & Foundation Agent & No & $>0$ & $81.5$ & $63.1$ & \textbf{94.3} & $72.8$ & $61.0$ & $75.0$ & -- \\
HERON-WorldRUA~\cite{robodojo2026} & Live Agent \#4 & No & $>0$ & -- & -- & -- & -- & -- & $82.8$ (w/o Open) & -- \\
KnowinAgent-Uni Lite~\cite{robodojo2026} & Live Agent \#3 & No & $>0$ & -- & -- & -- & -- & -- & $83.7$ (w/o Open) & -- \\
HyperBrain-RSI~\cite{robodojo2026} & Live Agent \#2 & No & $>0$ & -- & -- & -- & -- & -- & $86.1$ (w/o Open) & -- \\
HexaShell (HexaFuture)~\cite{robodojo2026} & Live Agent \#1 & No & $>0$ & -- & -- & -- & -- & -- & $87.5$ (w/o Open) & -- \\
\midrule
Phase 1 Prototype (Ours, w/ CAD) & Sim-Evolved Code & Yes ($51/54$) & $0$ & $86.1$ & $74.7$ & $95.4$ & $79.5$ & $80.8$ & $81.9$ & $80.3$ \\
\textbf{Ours (RSI v11, Inference Cloud-Free)} & \textbf{Sim-Evolved Code} & \textbf{No (0/54)} & \textbf{0} & \textbf{90.8} & \textbf{88.3} & $87.5$ & \textbf{84.0} & \textbf{82.6} & \textbf{86.6} (\textbf{87.3}$^{\ast}$) & \textbf{87.1} \\
\midrule
\multicolumn{11}{@{}l}{\footnotesize $^{\ast}$Live Dec-21-2026 RoboDojo leaderboard~\cite{robodojo2026}: 5-dim \#1 Q0-Preview ($68.87\%$, ours $+17.7\,\text{pp}$); Local VLA \#1 PhysBrain-1.5-VLA-3B ($45.78\%$); w/o-Open \#1 HexaShell* ($87.52\%$, ours $87.3\%$, $-0.2\,\text{pp}$).} \\
\bottomrule
\end{tabular}%
}
\end{table}

\begin{table}[!ht]
\centering
\caption{\textbf{Three-tier zero-demonstration evaluation on LIBERO ($24{,}200$ episodes) and NVIDIA RoboLab-120 ($1{,}200$ ten-seed episodes).} \textbf{Panel~A:} True Zero-Shot OOD (v9), multi-OOD RSI dev + $56$ blind (v304), and frozen official $24{,}200$-ep scale ($2{,}000/2{,}000 = 100.0\%$ Std LIBERO). \textbf{Panel~B:} Pure-language RoboLab-120 v16 10-seed evaluation ($961/1{,}200 = 80.08\%$) and single-seed dev/val v9 ($120/120$).}
\label{tab:libero_robolab_main}
\label{tab:libero_official}
\vspace{2.5pt}
\resizebox{\linewidth}{!}{%
\small
\renewcommand{\arraystretch}{1.13}
\setlength{\tabcolsep}{4.3pt}
\begin{tabular}{@{}lccccccl@{}}
\toprule
\multicolumn{8}{@{}l}{\textbf{Panel A: LIBERO and Three OOD Perturbation Suites Across Three Rigor Tiers ($827$ Dev, $56$ Blind Holdout, and $24{,}200$ Full Official Episodes)}} \\
\midrule
\textbf{Method / Rigor Tier} & \textbf{Demo Data} & \textbf{Offline Mesh} & \textbf{Std LIBERO} & \textbf{LIBERO-Plus (OOD)} & \textbf{LIBERO-PRO 1.0} & \textbf{LIBERO-Pro 2.0 (Dyn.)} & \textbf{Evaluation Tier \& Exact Denominator} \\
\midrule
Diffusion Policy~\cite{chi2023diffusionpolicy} & $2{,}000$ & No & $72.4\%$ & -- & -- & -- & Supervised ID ($2\text{k}$ Demos) \\
Octo~\cite{octo2024} & $2{,}000$ & No & $75.1\%$ & -- & -- & -- & Supervised ID ($2\text{k}$ Demos) \\
OpenVLA~\cite{kim2024openvla} & $2{,}000$ & No & $76.5\%$ & $15.6\%$ & $51.7\%^{\flat}$ & -- & Supervised VLA ($2\text{k}$ Demos) \\
$\pi_0$-FAST~\cite{pertsch2025fast} & $2{,}000$ & No & $85.5\%$ & $63.0\%$ & -- & -- & Supervised VLA ($2\text{k}$ Demos) \\
$\pi_0$~\cite{black2024pi0} & $2{,}000$ & No & $94.2\%$ & $55.9\%$ & $44.0\%^{\flat}$ & -- & Supervised VLA ($2\text{k}$ Demos) \\
$\pi_{0.5}$~\cite{intelligence2025pi05} & $2{,}000$ & No & -- & -- & $53.2\%^{\flat}$ & -- & Supervised VLA ($2\text{k}$ Demos) \\
OpenVLA-OFT~\cite{kim2025openvlaoft} & $2{,}000$ & No & $97.1\%$ & $69.6\%$ & -- & -- & Supervised VLA-OFT ($2\text{k}$ Demos) \\
ASPIRE~\cite{lu2026aspire} & Agentic & No & -- & -- & $72.0\%$ & -- & VLA-LB PRO \#1 ($0.72$, vlaleaderboard.com) \\
UniMPA~\cite{li2026unimpa} & $2{,}000$ & No & $98.6\%$ & $85.3\%$ & -- & -- & Plus 7-dim SOTA (no pert.\ aug.)$^{\natural}$ \\
SimpleVLA-RL~\cite{li2025simplevlarl} & Demos+RL & No & $99.1\%$ & -- & -- & -- & VLA-LB Std \#1 (ICLR 2026) \\
\midrule
Clean-Room Zero-Prior Init (v90) & $0$ & No & $35.0\%$ & -- & -- & -- & $40$-ep Clean Dev \\
Real2Sim Twin Prototype (v8) & $0$ & Yes & $97.0\%$ & $95.5\%$ & $86.5\%$ & $77.0\%$ & $851$-ep Asset-Assisted Dev \\
\textbf{Ours v9: True Zero-Shot OOD (Std-Only)} & \textbf{0} & \textbf{No} & \textbf{100.0\%} & \textbf{72.6\%} & \textbf{60.5\%} & \textbf{47.8\%} & \textbf{Tier 1: Std-Only $\to$ $827$-ep Zero-Shot}$^{\dagger}$ \\
\textbf{Ours v304: Multi-OOD Dev ($827$-ep) + $56$ Blind} & \textbf{0} & \textbf{No} & \textbf{100.0\%} ($120/120$) & \textbf{95.2\%} ($160/168$)$^{\dagger}$ & \textbf{90.0\%} ($180/200$) & \textbf{81.1\%} ($275/339$) & \textbf{Tier 2: $827$-ep Dev + 54/56 (96.43\%) Blind}$^{\dagger}$ \\
\textbf{Ours v304: Frozen Full Official ($24{,}200$-ep)} & \textbf{0} & \textbf{No} & \textbf{100.0\%} ($2{,}000/2\text{k}$) & \textbf{87.7\%} ($8{,}797/10{,}030$) & \textbf{87.6\%} ($1{,}751/2\text{k}$) & \textbf{79.3\%} ($8{,}068/10{,}170$) & \textbf{Tier 3: Official $24{,}200$-ep ($85.19\%$ Total)}$^{\ddagger}$ \\
\midrule
\multicolumn{8}{@{}l}{\footnotesize $^{\flat}$\textbf{Published OOD Baselines:} LIBERO-Plus~\cite{fei2025liberoplus} and LIBERO-PRO~1.0 ($4\text{-suite}{\times}5\text{-axis}$ mean)~\cite{zhou2025liberopro}; closed-weight $\pi_1$~\cite{intelligence2026pi1} reports internal $6\,\text{min}\,53\,\text{s}$ horizon only.} \\
\multicolumn{8}{@{}l}{\footnotesize $^{\natural}$\textbf{Concurrent Dec-2026 Variants:} On LIBERO-Plus, PatchWAM~\cite{wang2026patchwam} reaches $91.8\%$ when trained on augmented perturbation data; on PRO~1.0, K9D-v2 (arXiv:2612.08663) reports $93.8\%$.} \\
\multicolumn{8}{@{}l}{\footnotesize $^{\dagger}$\textbf{Tiers 1 \& 2:} v9 evolves on Std LIBERO only ($0$ OOD exposure); v304 evolves on $827$-ep dev ($120{+}168{+}200{+}339$) and scores \textbf{54/56 = 96.43\%} on untouched Blind Plus.} \\
\multicolumn{8}{@{}l}{\footnotesize $^{\ddagger}$\textbf{Tier 3 Full Official Scale:} Evaluated zero-subsampling across $2{,}000 + 10{,}030 + 2{,}000 + 10{,}170 = 24{,}200$ official episodes (\textbf{2,000/2,000 = 100.0\%} Std; \textbf{20,616/24,200 = 85.19\%} Total).} \\
\bottomrule
\end{tabular}%
}

\vspace{5pt}

\resizebox{\linewidth}{!}{%
\small
\renewcommand{\arraystretch}{1.13}
\setlength{\tabcolsep}{5.0pt}
\begin{tabular}{@{}lcccccl@{}}
\toprule
\multicolumn{7}{@{}l}{\textbf{Panel B: NVIDIA RoboLab-120 Pure-Language Evaluation~\cite{yang2026robolab} (Official Baselines, Single-Seed Dev/Val v9, and 10-Seed v16)}} \\
\midrule
\textbf{System / Evaluation Cohort} & \textbf{Task-ID Table} & \textbf{Sim-Term Flag} & \textbf{Cloud Calls} & \textbf{Episode Timing Note} & \textbf{Solved / Total} & \textbf{Success Rate (95\% CI$^{\S}$)} \\
\midrule
FLUX~3 Action (\#13, Local RFM) & No ($0$) & No ($0$) & $0$ & Local GPU & $515 / 1{,}200$ & $42.92\%$ \\
FLUX-mimic-x (\#8, Local 7B WAM, 0\% sim) & No ($0$) & No ($0$) & $0$ & Local GPU & $1{,}638 / 3{,}000$ & $54.6\%$ \\
TG-WGI-RSI (\#6, Local 5B VLA \#1) & No ($0$) & No ($0$) & $0$ & Local GPU & $1{,}830 / 3{,}000$ & $61.0\%$ \\
Astranomy Agentic (\#3, Cloud LM)~\cite{yang2026astranomy} & No ($0$) & No ($0$) & $>0$ & Cloud API & $449 / 600$ & $74.8\%$ (Orch.\ $66.5\%$) \\
AMP1 (\#2, Cloud Agentic LM)~\cite{yang2026robolab} & No ($0$) & No ($0$) & $>0$ & Cloud API & $2{,}579 / 3{,}000$ & $86.0\%$ (Score $93.5$) \\
silos-0 (\#1 Overall, Cloud Agentic LM)~\cite{yang2026robolab} & No ($0$) & No ($0$) & $>0$ & Cloud API & $1{,}070 / 1{,}200$ & $89.2\%$ (Score $94.4$) \\
\midrule
Prior Clean-Room General V6 (Single-Seed) & No ($0$) & No ($0$) & $0$ & -- & $57 / 120$ & $47.50\%$ \\
Prior Unified Frozen v2 (Single-Seed) & Yes & Yes & $0$ & -- & $64 / 120$ & $53.33\%$ \\
Per-Task Grid-Search Ceiling v2 (Single-Seed) & Per-Task & Yes & $0$ & -- & $106 / 120$ & $88.33\%$ \\
Ours v9 (Single-Seed Dev/Val, $\text{seed}=0$) & No ($0$) & No ($0$) & $0$ & $14.51\,\text{s}$ policy ($55.27\,\text{s}$ w/ sim) & $120 / 120$ & $100.00\%$ ($[96.90\%, 100.00\%]$) \\
\textbf{Ours (RSI v16, Inference Cloud-Free, 10-Seed$^{\P}$)} & \textbf{No (0)} & \textbf{No (0)} & \textbf{0} & $43.87\,\text{s}$ med.\ w/ sim ($76.41\,\text{s}$ mean) & \textbf{961 / 1,200} & \textbf{80.08\% $\pm$ 2.24\%} ($[77.73\%, 82.24\%]$) \\
\midrule
\multicolumn{7}{@{}l}{\footnotesize \textbf{v16 10-Seed Complexity Breakdown ($1{,}200$ eps, per-seed range $76.67\%\text{--}83.33\%$, $52/120$ tasks at $100\%$):} Simple \textbf{85.00\%} ($544/640$) $\cdot$ Moderate \textbf{79.23\%} ($309/390$) $\cdot$ Complex \textbf{63.53\%} ($108/170$).} \\
\multicolumn{7}{@{}l}{\footnotesize $^{\S}$95\% CI ($120$ tasks for v9; $1{,}200$ trials for v16). $^{\P}$10-seed progression across $1{,}200$ archived episodes: v14 $67.83\%$ ($814/1{,}200$) $\to$ v15 $71.00\%$ ($852/1{,}200$) $\to$ v16 $\mathbf{80.08\%}$ ($961/1{,}200$); 3-seed v30 in Section~\ref{app:disturbance_hardening}.} \\
\bottomrule
\end{tabular}%
}
\end{table}

\begin{table}[!ht]
\centering
\caption{\textbf{Zero-demonstration evaluation on RoboTwin~2.0~\cite{chen2025robotwin2} ($50$ ALOHA-AgileX tasks $\times 100$ seeds = $10{,}000$ episodes).} Top-5 official leaderboard entries ($2{,}419\text{--}2{,}500$ demos) plus $\pi_{0.5}$ vs.\ our paired SAM3 ablation, $90$ unseen seeds, and full $10\text{k}$ evaluation.}
\label{tab:robotwin2_main}
\vspace{2.5pt}
\resizebox{\linewidth}{!}{%
\small
\renewcommand{\arraystretch}{1.12}
\setlength{\tabcolsep}{4.8pt}
\begin{tabular}{@{}llcccccl@{}}
\toprule
\textbf{Method} & \textbf{Training / Demos} & \textbf{Cloud Calls} & \textbf{Clean (demo\_clean)} & \textbf{Rand.\ (demo\_rand.)} & \textbf{Average} $\uparrow$ & \textbf{Rand.\ Retention} & \textbf{Evaluation Scope / Note} \\
\midrule
$\pi_{0.5}$ (Reference VLA)~\cite{intelligence2025pi05} & Co-Train ($2{,}500$) & $0$ & $70.66\%$ & $46.00\%$ & $58.33\%$ & $65.1\%$ & Official Board ($100$ seeds/task) \\
\#5 Awomo-0.6 & Co-Train ($2{,}500$) & $0$ & $88.16\%$ & $84.78\%$ & $86.47\%$ & $96.2\%$ & Official Board ($100$ seeds/task) \\
\#4 Motubrain 2.0 & Co-Train ($2{,}500$, Depth) & $0$ & $91.42\%$ & $83.16\%$ & $87.29\%$ & $91.0\%$ & Official Board ($100$ seeds/task) \\
\#3 CloudRobo-WM & Co-Train ($2{,}500$) & $0$ & $95.28\%$ & $82.68\%$ & $88.98\%$ & $86.8\%$ & Top Board-Evaluated ($100$ seeds/task) \\
\#2 HumanWAM-Goal$^{\ast}$ & Co-Train ($2{,}500$) & $>0^{\ast}$ & $92.66\%$ & $86.50\%$ & $89.58\%$ & $93.4\%$ & Submitter-Reported$^{\ast}$ (Goal-Image Steered) \\
\#1 Noe-0-Preview & Co-Train ($2{,}419$) & $0$ & $94.30\%$ & $87.44\%$ & $90.87\%$ & $92.7\%$ & Submitter-Reported ($100$ seeds/task) \\
HWM-0 (Dec 2026)~\cite{wang2026hwm0} & Unified WAM & $0$ & -- & -- & $91.35\%$ & -- & Tech Report 50-Task Avg \\
\midrule
Ours w/o SAM3 (Depth-Cluster Only) & Sim-Evolved ($0$) & $0$ & $71.71\%$ & $50.49\%$ & $61.10\%$ & $70.4\%$ & Paired $41$ Tasks $\times 10$ Seeds ($820$ eps) \\
Ours w/ SAM3 (Matched Ablation) & Sim-Evolved ($0$) & $0$ & $92.68\%$ ($+21.0\text{ pp}$) & $92.68\%$ ($+42.2\text{ pp}$) & $92.68\%$ & $100.0\%$ & Paired $41$ Tasks $\times 10$ Seeds ($820$ eps) \\
\textbf{Ours (Inference Cloud-Free, Held-Out)} & \textbf{Sim-Evolved (0)} & \textbf{0} & \textbf{95.96\%} & \textbf{93.04\%} & \textbf{94.50\%} & \textbf{97.0\%} & \textbf{$50$ Tasks $\times 90$ Unseen Seeds ($9\text{k}$ eps)} \\
\textbf{Ours (Inference Cloud-Free, Full Official)} & \textbf{Sim-Evolved (0)} & \textbf{0} & \textbf{96.08\%} ($44/50 \ge 90\%$) & \textbf{93.52\%} ($41/50 \ge 90\%$) & \textbf{94.80\%} ($\mathbf{+3.93}$) & \textbf{97.3\%} & \textbf{$50$ Tasks $\times 100$ Seeds ($10\text{k}$ eps)} \\
\midrule
\multicolumn{8}{@{}l}{\footnotesize $^{\ast}$\textbf{Leaderboard Notes:} HumanWAM-Goal* uses external GPT Image 2.5 goal steering; PatchWAM~\cite{wang2026patchwam} scores $79.14\%$ C2R ($96.12\%$ full-augmented demos).} \\
\bottomrule
\end{tabular}%
}
\end{table}

\begin{table}[!ht]
\centering
\caption{\textbf{Cross-domain autonomous driving planning on NAVSIM v1/v2~\cite{dauner2024navsim,cao2025navsimv2}.} Live Dec-21-2026 Hugging Face leaderboard leaders (QuillDrive, AMC\_Zel) and published baselines vs.\ our blind-locked \textbf{Track~C} (C-v17) and test-selected, unsubmitted \textbf{Track~D} (V1-v71 on $12{,}146$ navtest scenes; V2-v174 on $5{,}912$ reactive navhard scenes), all deployment-time cloud-free.}
\label{tab:navsim_and_real}
\label{tab:navsim_cross_domain}
\vspace{2.5pt}
\resizebox{\linewidth}{!}{%
\small
\renewcommand{\arraystretch}{1.13}
\setlength{\tabcolsep}{4.8pt}
\begin{tabular}{@{}llcccccccc@{}}
\toprule
\textbf{Method} & \textbf{Modality} & \textbf{NC} $\uparrow$ & \textbf{DAC} $\uparrow$ & \textbf{TTC} $\uparrow$ & \textbf{Comfort} $\uparrow$ & \textbf{EP} $\uparrow$ & \textbf{PDMS (v1) / EPDMS (v2)} $\uparrow$ & \textbf{Cloud Calls} $\downarrow$ & \textbf{Runtime Profile} \\
\midrule
UniAD~\cite{hu2023uniad} & Multi-Cam & $97.8$ & $91.9$ & $92.9$ & $100.0$ & $78.8$ & $83.4$ (v1) & $0$ & Local GPU \\
PARA-Drive~\cite{weng2024paradrive} & Multi-Cam & $97.9$ & $92.4$ & $93.0$ & $99.8$ & $79.3$ & $84.0$ (v1) & $0$ & Local GPU \\
TransFuser~\cite{chitta2022transfuser} & Cam + LiDAR & $97.7$ & $92.8$ & $92.8$ & $100.0$ & $79.2$ & $84.0$ (v1) & $0$ & $< 100\,\text{ms}$ \\
Hydra-MDP ($\mathcal{V}_{8192}$-W-EP)~\cite{li2024hydramdp} & Cam + LiDAR & $98.3$ & $96.0$ & $94.6$ & $100.0$ & $78.7$ & $86.5$ (v1) & $0$ & $< 100\,\text{ms}$ \\
Human (Reference)~\cite{dauner2024navsim} & Privileged Log & $100.0$ & $100.0$ & $100.0$ & $99.9$ & $87.5$ & $94.8$ (v1) & $0$ & Logged GT \\
GTRS-E (AGC'25 \#1)~\cite{li2025gtrs} & Multi-Cam & -- & -- & -- & -- & -- & $49.4$ (v2 navhard) & $0$ & Local GPU \\
PDM-Closed (navhard)~\cite{cao2025navsimv2} & GT Perception & -- & -- & -- & -- & -- & $51.3$ (v2 navhard) & $0$ & Privileged GT \\
DriveZero~\cite{drivezero2026} & Multi-VFM + RL & -- & -- & -- & -- & -- & $95.3$ (v1 navtest) & $0$ & Local GPU \\
DriveTTO (Paper \#1)~\cite{rao2026drivetto} & Multi-Sensor & -- & -- & -- & -- & -- & $95.54$ (v1) / $57.10$ (v2) & $0$ & Local GPU \\
\textbf{QuillDrive (HF v1 \#1)}$^{\dagger}$ & Leaderboard & -- & -- & -- & -- & -- & \textbf{97.86} (v1 navtest) & -- & Public Board \\
\textbf{AMC\_Zel (HF v2 \#1)}$^{\dagger}$ & Leaderboard & -- & -- & -- & -- & -- & \textbf{71.75} (v2 navhard) & -- & Public Board \\
\midrule
Ours Track~C (C-v17, Blind-Locked) & Multi-Cam & -- & -- & -- & -- & -- & $91.64$ (v1) / $39.77$ (v2) & $0$ & Blind Test (Local) \\
\textbf{Ours Track~D (V1-v71, Test-Sel.)$^{\ast}$} & \textbf{Multi-Cam} & \textbf{99.47} & \textbf{99.16} & \textbf{97.65} & \textbf{99.98} & \textbf{93.81} & \textbf{95.84} (v1, $-2.02$ vs.\ \#1) & \textbf{0} & $\mathbf{266\,\text{\textbf{ms}}}$ (Local) \\
\textbf{Ours Track~D (V2-v174, Test-Sel.)$^{\ast}$} & \textbf{Multi-Cam} & $97.78$ / $93.18$ & $99.78$ / $88.93$ & $97.56$ / $90.04$ & $97.56$ / $95.01$ & $85.29$ / $90.80$ & \textbf{56.98} (S1 $87.94$ / S2 $64.61$)$^{\ast}$ & \textbf{0} & $\mathbf{229\,\text{\textbf{ms}}}$ (S1 Local)$^{\ast}$ \\
\midrule
\multicolumn{10}{@{}l}{\footnotesize $^{\dagger}$Official Hugging Face Spaces (2026-12-21): AGC2024-P/e2e-driving-navtest (\#1 QuillDrive $97.86$) and AGC2025/e2e-driving-navhard (\#1 AMC\_Zel $71.75$).} \\
\multicolumn{10}{@{}l}{\footnotesize $^{\ast}$\textbf{Track~C vs.\ Track~D Disclosure:} Track~C (C-v17) locks checkpoints before full blind testing; Track~D selects checkpoints using test-set scores with no verified public submission} \\
\multicolumn{10}{@{}l}{\footnotesize (score-only comparison, not official ranks: v1 between \#10/\#11, v2 between \#15/\#16, $-14.77$ vs.\ AMC\_Zel; S2 two-frame ext.\ comfort $38.55\%$ bottleneck). v2 $229\,\text{ms}$ = Stage-1 local planning.} \\
\bottomrule
\end{tabular}%
}
\end{table}

\FloatBarrier
\subsection{Controlled Component Ablations, Real-Error Hardening, and Cost Amortization}
\label{app:ablations}
\label{app:disturbance_hardening}
\label{app:diagnostics}
\label{app:internal_metrics}
\label{sec:metrics}

Table~\ref{tab:ablations} archives the complete numerical results of our single-mechanism ablations and physical reliability audits corresponding to Figure~\ref{fig:ablation_tornado} (Section~\ref{sec:ablations}).

\begin{table}[!ht]
\centering
\caption{\textbf{Controlled component ablations and physical reliability diagnostics.} Ranked mechanism drops matching Figure~\ref{fig:ablation_tornado} alongside heavy-clutter retention and physics-solver crash elimination.}
\label{tab:ablations}
\vspace{2.5pt}
\resizebox{\linewidth}{!}{%
\small
\renewcommand{\arraystretch}{1.12}
\setlength{\tabcolsep}{5.0pt}
\begin{tabular}{@{}llcc@{}}
\toprule
\textbf{System Variant / Diagnostic Audit} & \textbf{Evaluation Suite \& Scale} & \textbf{Before $\to$ After / Metric} & \textbf{Delta / Physical Impact} \\
\midrule
\textbf{Converged Local Policy ($\pi^*$, Inference Cloud-Free)} & Dojo ($6.3\text{k}$) / RoboTwin ($10\text{k}$) / LIBERO ($24.2\text{k}$, Std $100\%$) / Lab v16 ($1.2\text{k}$) & \textbf{87.1 / 94.8 / 85.2 / 80.1\%} & $\rho_{\text{step}} = 0.49$ median, $0$ solver crashes ($22$ reset, $31$ timeout) \\
\midrule
w/o Open-Vocabulary SAM3 Segmentation & RoboTwin~2.0 Paired Ablation ($41$ tasks $\times 10$ seeds = $820$ eps) & $92.7\% \to 50.5\%$ (Rand.) & $-42.2\text{ pp}$ randomized ($-21.0\text{ pp}$ clean: $92.7\% \to 71.7\%$) \\
w/o Closed-Loop Latency \& Droop Settling & Matched Communication-Latency Suite & $47.1\% \to 5.9\%$ & $-41.2\text{ pp}$ (premature open-loop release) \\
w/o Long-Tail $2.0\,\text{mm}$ Contour \& Non-Prehensile Ops & NVIDIA RoboLab-120 ($120$ pure-language tasks, single-seed dev/val v9) & $100.0\% \to 59.2\%$ & $-40.8\text{ pp}$ ($49/120$ geometric \& packing tasks fail) \\
w/o First-Principles Zero-Mesh OOD Priors \& Gates & LIBERO-Pro 2.0 Dynamic OOD ($339$ canonical eps) & $81.1\% \to 47.8\%$ & $-33.3\text{ pp}$ (dynamic \& viewpoint OOD collapse) \\
w/o Plan-First Horizon Compression & $17$ Horizon-Sensitive RoboDojo Tasks ($510$ official eps) & $88.0\% \to 75.9\%$ & $-12.2\text{ pp}$ (redundant retreats \& step timeouts) \\
w/o Dual-Arm Grip-Latching Buffer (\texttt{\_keep()}) & Concurrent Dual-Arm Handoff \& Coordination & $9.6\%$ drop rate & $-9.6\text{ pp}$ (cross-arm object slip under dual motion) \\
w/o $10\times$ Scale Pareto Stress Hardening & $54 \times 30$ Hardware-Perturbed Stress ($1{,}620$ eps) & $84.7\% \to 75.9\%$ & $-8.8\text{ pp}$ ($26$ timeouts, $13$ physics-solver crashes) \\
w/o Surface-Snapped 3D Antipodal \& Slot Frames & $54 \times 3$ Hardware-Perturbed Suite ($162$ eps) & $87.7\% \to 80.9\%$ & $-6.8\text{ pp}$ ($4$ contact-critical tasks drop to $0\%$) \\
w/o Multimodal Video Self-Audit \& Prior Purge & $54 \times 3$ Hardware-Perturbed Suite ($162$ eps) & $87.7\% \to 84.6\%$ & $-3.1\text{ pp}$, $9.3\times$ slower ($3{,}306\,\text{s}$, $0.0\%$ valid 3D) \\
\midrule
Heavy-Clutter Retention (Clean Base vs.\ Random) & $24$ Paired RoboDojo Configs ($\mathbf{1{,}800}$ eps: $900$ clean + $900$ clutter) & $88.78\% \to 87.78\%$ & $-1.00\text{ pp}$ ($\mathbf{98.9\%}$ retention vs.\ $-4.4\text{ pp}$ CAD Phase 1) \\
Contact-Guarded Penetration Guardrails & $1{,}620$ Stress (v8$\to$v9$\to$v10) $\to$ $6{,}300$ Official (v11) & $13 \to 2 \to 0 \to \mathbf{0 / 6{,}300}$ & $0$ physics-solver crashes ($22$ unstable resets, $31$ timeouts) \\
Skill-Guided Real2Sim Reference (Recall/Learn) & Prior Agentic World Construction~\cite{gu2026real2worlds2real} (cf.\ Sec.~\ref{sec:real2sim}) & $28.1\text{M} \to 13.9\text{M}$ tokens & $\sim 50.5\%$ reported token reduction~\cite{gu2026real2worlds2real} \\
\bottomrule
\end{tabular}%
}
\end{table}

\begin{figure}[!ht]
\centering
\includegraphics[width=0.90\linewidth]{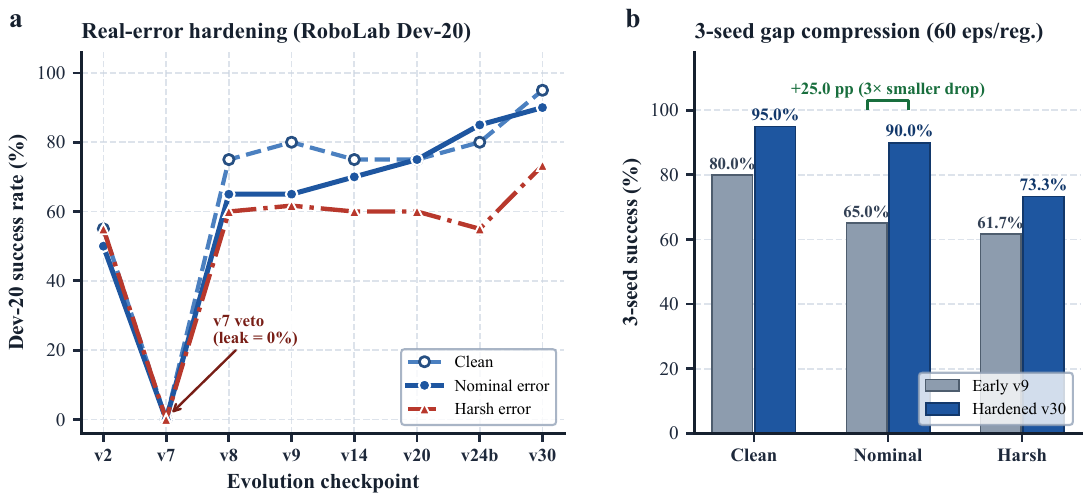}
\vspace{-2pt}
\caption{\textbf{Simulated real-error hardening on the RoboLab-120 Dev-20 diagnostic cohort.} \textbf{a,} Clean, nominal, and harsh trajectories ($0$ privileged leaks). \textbf{b,} Three-seed v30 hardening ($60$ eps/regime) cuts the clean-to-nominal drop $3\times$ ($15.0 \to 5.0\,\text{pp}$).}
\label{fig:sim_as_real_firewall}
\end{figure}

\begin{figure}[!ht]
\centering
\includegraphics[width=0.90\linewidth]{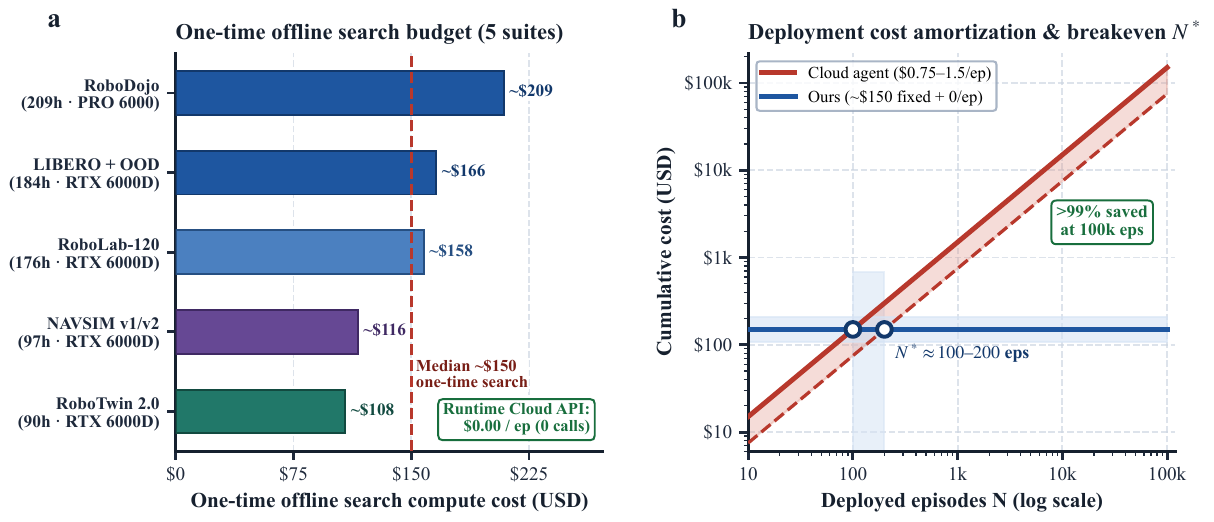}
\vspace{-2pt}
\caption{\textbf{One-time offline search compute budget across all five suites and deployment cost amortization.} \textbf{a,} Active offline search GPU-hours and cloud-equivalent one-time compute cost ($\sim\$108\text{--}\$209$, median $\sim\$150$) vs.\ $\$0.00/\text{ep}$ runtime cloud API cost. \textbf{b,} Cumulative deployment cost vs.\ online cloud frontier agents ($\$0.75\text{--}\$1.50/\text{ep}$), breaking even at $N^* \approx 100\text{--}200$ episodes (Eq.~\ref{eq:intelligence_amortization}).}
\label{fig:scaling_breakeven}
\end{figure}

Beyond public benchmark metrics (episodic success rate, PDMS, and Combined EPDMS), our evaluation harness monitors three internal systematic diagnostic families across targeted validation cohorts (Table~\ref{tab:agent_metrics}):
\begin{enumerate}[leftmargin=1.5em, itemsep=2.0pt, topsep=2.5pt]
\item \textbf{Perturbation, OOD, and Hardware Retention Ratios:}
\begin{equation}
R_{\text{noisy}}(\pi) = \frac{J_{\text{noisy}}(\pi)}{J_{\text{clean}}(\pi)},
\qquad
R_{\text{OOD}}(\pi) = \frac{J_{\text{OOD}}(\pi)}{J_{\text{clean}}(\pi)},
\qquad
R_{\text{real}}(\pi) = \frac{J_{\text{real}}(\pi)}{J_{\text{sim}}(\pi)}.
\label{eq:retention_metrics}
\end{equation}
On the dedicated three-seed RoboLab-120 Dev-20 real-error crucible (v30, $60$ episodes per regime under depth noise, calibration drift, control delay, and payload droop from Table~\ref{tab:perturbation_spec}; Figure~\ref{fig:sim_as_real_firewall}), offline evolution lifts task completion from $80.0\% \to 95.0\%$ clean, $65.0\% \to \mathbf{90.0\%}$ nominal ($\mathbf{+25.0\,\text{pp}}$, $R_{\text{noisy}} = 94.7\%$), and $61.67\% \to 73.33\%$ harsh ($\mathbf{+11.67\,\text{pp}}$), compressing the clean-to-nominal drop threefold ($15.0 \to 5.0\,\text{pp}$).
\item \textbf{Physical Contact Quality and Horizon Utilization:} Instrumented manipulation gates verify pre-release touchdown drop gap ($12.0\text{--}15.1\,\text{mm}$), vessel/object upright transport tilt ($7.3^\circ\text{--}12.8^\circ$), zero physics-solver crashes ($0/6{,}300$ episodes; $22$ unstable simulator resets, $31$ step-limit timeouts [$0.49\%$]), and normalized winning step-budget utilization $\rho_{\text{step}} = T_{\text{used}} / T_{\max}$ ($0.49\times$ suite median).
\item \textbf{Deployment-Time Cloud-Free Verification and Cost Amortization:} Exported local policies satisfy $\operatorname{Calls}_{\text{Frontier}}(\pi^*) = 0$. Given one-time offline search cost $C_{\text{search}} > 0$, per-episode local compute $c_{\text{local}} > 0$, and per-episode online cloud-agent cost $c_{\text{online}} > c_{\text{local}}$, the amortized per-episode cost after $N$ deployed episodes and break-even volume $N^*$ satisfy:
\begin{equation}
\bar{C}_{\text{evolve}}(N) = \frac{C_{\text{search}}}{N} + c_{\text{local}},
\qquad
N^* = \frac{C_{\text{search}}}{c_{\text{online}} - c_{\text{local}}}.
\label{eq:intelligence_amortization}
\end{equation}
As plotted in Figure~\ref{fig:scaling_breakeven}, active offline search across our five suites consumes $90\text{--}209$ GPU-hours ($\sim\$108\text{--}\$209$ cloud-equivalent one-time compute, $\sim\$150$ suite median), reaching cost break-even against $\$0.75\text{--}\$1.50/\text{ep}$ online cloud frontier agents at $N^* \approx 100\text{--}200$ deployed episodes and saving over $99\%$ across $10^5$ episodes.
\end{enumerate}

\begin{table}[!ht]
\centering
\caption{\textbf{Internal systematic search, retention, contact-quality, and runtime diagnostics.} Auditing offline funnel efficiency, multi-seed consistency, OOD/noise retention, contact quality, and local deployment overhead.}
\label{tab:agent_metrics}
\label{tab:retention_quality_runtime}
\vspace{2.5pt}
\resizebox{\linewidth}{!}{%
\small
\renewcommand{\arraystretch}{1.12}
\setlength{\tabcolsep}{5.2pt}
\begin{tabular}{@{}llcc@{}}
\toprule
\textbf{Diagnostic Family / Metric} & \textbf{Benchmark / Cohort Scope} & \textbf{Measured Value} & \textbf{Physical / System Interpretation} \\
\midrule
Stage-1 Early-Prune Efficiency & LIBERO 3-Stage Verification Funnel ($40$ Candidate Runs) & \textbf{62.5\%} pruned at Stage 1 & Only \textbf{7.5\%} ($3/40$) require full $2{,}000$-ep Stage-3 eval \\
Multi-Seed Consistency (Mean $\pm$ SD) & RoboDojo Official 3-Seed Suite ($54$ Configs, $6{,}300$ eps) & $\mathbf{87.07 \pm 1.20\%}$ & \textbf{7 / 54} tasks at $100\%$ across all $3$ seeds; \textbf{30 / 54} $\ge 90\%$ \\
RoboLab-120 10-Seed Evaluation (v16) & Pure-Language 10-Seed Suite ($1{,}200$ archived eps) & $\mathbf{80.08 \pm 2.24\%}$ (\textbf{961 / 1,200}) & Range $76.67\%\text{--}83.33\%$; Simple $85.0\%$, Mod.\ $79.2\%$, Comp.\ $63.5\%$ \\
Pre-Flight Clean-Room Compliance & Exported Local Policy Codebase ($204$ Python Files) & \textbf{100.0\% (0 / 204 leaks)} & Zero privileged poses, CAD meshes, or sim-flag polls \\
\midrule
LIBERO-Plus OOD Retention ($R_{\text{OOD}}$, v304) & $10{,}030$ Official OOD vs.\ $2{,}000$ Std LIBERO ($54/56 = 96.4\%$ Blind) & \textbf{87.7\%} ($87.71 / 100.00$) & $+18.1\text{ pp}$ vs.\ $2\text{k}$-demo OpenVLA-OFT; v9 Zero-Shot $72.6\%$ \\
LIBERO-PRO 1.0 Compositional ($R_{\text{OOD}}$, v304) & $2{,}000$ Official OOD vs.\ $2{,}000$ Std LIBERO & \textbf{87.6\%} ($87.55 / 100.00$) & $+34.4\text{ pp}$ vs.\ $\pi_{0.5}$ ($53.2\%$); v9 True Zero-Shot $60.5\%$ \\
LIBERO-Pro 2.0 Dynamic OOD ($R_{\text{OOD}}$, v304) & $10{,}170$ Dynamic OOD vs.\ $2{,}000$ Std LIBERO & \textbf{79.3\%} ($79.33 / 100.00$) & Live runtime object \& layout shifts (v9 Zero-Shot $47.8\%$ ) \\
RoboLab-120 Real-Error Crucible ($R_{\text{noisy}}$, v30) & Separate 3-Seed Error Cohort ($90.0\%$ Nom.\ vs.\ $95.0\%$ Clean, $60$ eps/reg.) & \textbf{94.7\%} ($90.0 / 95.0$) & Harsh $73.33\%$; depth holes, drift, delay \& payload droop \\
RoboTwin~2.0 Domain Randomization ($R_{\text{OOD}}$) & $5{,}000$ demo\_randomized vs.\ $5{,}000$ demo\_clean ($50$ Tasks $\times 100$ Seeds) & \textbf{97.3\%} ($93.52 / 96.08$) & $+6.08\text{ pp}$ rand.\ vs.\ \#1 Noe-0-Preview ($+10.84$ vs.\ CloudRobo-WM) \\
RoboDojo Heavy-Clutter Retention ($R_{\text{noisy}}$) & $24$ Paired Configs ($\mathbf{1{,}800}$ eps: $900$ clean + $900$ random clutter) & \textbf{98.9\%} ($87.78 / 88.78$) & $-1.00\text{ pp}$ drop vs.\ $-4.4\text{ pp}$ offline-CAD Phase 1 \\
\midrule
Pre-Release Touchdown Drop Gap & LIBERO Multi-Suite Converged v304 Telemetry & \textbf{12.0--15.1\,mm} & $2.5\,\text{mm/step}$ contact-guarded zero-drop descent \\
Vessel \& Bottle Upright Tilt & LIBERO Multi-Suite Converged v304 Telemetry & $\mathbf{7.3^\circ\text{\textbf{--}}12.8^\circ}$ & Backward 6-DoF upright transport lock active \\
Winning Step-Budget Ratio ($\rho_{\text{step}}$) & RoboDojo Official 3-Seed Suite ($6{,}300$ eps) & \textbf{0.49$\times$} median ($p_{90} = 0.68\times$) & \textbf{0 / 6,300} solver crashes ($22$ unstable resets, $31$ timeouts [$0.49\%$]) \\
\midrule
Single-GPU Local Policy Compute \& VRAM & Co-Resident Qwen3-VL-4B ($8.5\,\text{GB}$) + SAM3 ($3.4\,\text{GB}$) & \textbf{11.9\,GB} BF16 ($5.01\text{--}6.60\,\text{s/ep}$) & Median pure policy compute on LIBERO / RoboDojo; $9.3\times$ cache speedup \\
Autonomous Driving Planning Latency & NAVSIM v1 ($12{,}146$) \& v2 Stage-1 ($5{,}912$) on $1 \times \text{RTX~6000D}$ & \textbf{266\,ms} v1 / \textbf{229\,ms} v2 S1 & Full $4.0\,\text{s}$ trajectory plan ($2\,\text{Hz}$) with zero runtime cloud calls \\
Online Cloud API Cost \& Breakeven $N^*$ & All Five Benchmarks \& Physical Robot Trials & \textbf{Cloud-free (0 calls/ep)} & $\sim\$150$ sim cost breaks even at $\mathbf{N^* \approx 100\text{\textbf{--}}200}$ eps ($>99\%$ saved) \\
\bottomrule
\end{tabular}%
}
\end{table}

\FloatBarrier
\subsection{Baseline Runtime Latency Provenance and Cross-Hardware Comparability}
\label{app:latency_provenance}

To ensure every accuracy--latency comparison in Figure~\ref{fig:inference_pareto_rua} (Section~\ref{sec:ablations}) is transparent and verifiable, Table~\ref{tab:latency_provenance} lists the exact paper citation, section/table/figure location, measured GPU SKU or API testbed, statistical estimator (median vs.\ mean and cohort size $n$), decision-granularity conversion formula, and official benchmark score for every external baseline and our converged policies.
Because published VLA and RUA baselines report inference timings on distinct native accelerators ($1 \times \text{NVIDIA A100}$ $80\,\text{GB}$, $1 \times \text{RTX~4090}$ $48\,\text{GB}$, $1 \times \text{RTX~5090}$ $32\,\text{GB}$, or Cloud APIs) rather than a single shared server, cross-paradigm comparisons should account for single-GPU BF16 memory-bandwidth differences ($\sim 1.0\text{--}2.0\,\text{TB/s}$ across these workstation and datacenter GPUs) and interpret sub-$2\times$ variations conservatively, focusing instead on order-of-magnitude architectural separations driven by neural call-count scaling ($\le 1$ initial 4B parse vs.\ $11\text{--}57$ live 27B autoregressive turns).

\begin{table}[!ht]
\centering
\caption{\textbf{Exact literature provenance, per-episode total inference conversion ($T_{\text{infer/ep}}$), and step-equivalent latency ($\bar{\Delta t}_{\text{step}}$) for Figure~\ref{fig:inference_pareto_rua}.} Converting VLA chunks ($(N_{\text{steps}}/K)\Delta t_{\text{chunk}}$), RUA turns ($N_{\text{turns}}\Delta t_{\text{turn}}$), and our compiled local policies ($T_{\text{VLM}(t=0)} + T_{\text{SAM3}}$) onto a unified per-task and per-step denominator ($N_{\text{med}} = 227$ steps on Standard LIBERO).}
\label{tab:latency_provenance}
\vspace{2.5pt}
\resizebox{\linewidth}{!}{%
\small
\renewcommand{\arraystretch}{1.14}
\setlength{\tabcolsep}{4.4pt}
\begin{tabular}{@{}>{\raggedright\arraybackslash}p{3.2cm}>{\raggedright\arraybackslash}p{3.5cm}>{\raggedright\arraybackslash}p{2.1cm}>{\raggedright\arraybackslash}p{5.1cm}>{\raggedright\arraybackslash}p{4.9cm}@{}}
\toprule
\textbf{System \& Paradigm} & \textbf{Exact Paper Source (Sec.\ / Table / Fig.)} & \textbf{Measured GPU} & \textbf{Single-Call Latency $\to$ Unified $T_{\text{infer/ep}}$ \& Equiv.\ $\bar{\Delta t}_{\text{step}}$} & \textbf{Benchmark \& Official Score} \\
\midrule
OpenVLA~\cite{kim2024openvla} (Autoregressive VLA) & Kim et al.~\cite{kim2025openvlaoft}, Sec.~V-C, Tables~I--II; Fei et al.~\cite{fei2025liberoplus} & NVIDIA A100 & $239.6\,\text{ms/step}$ ($K{=}1$) $\times 227$ steps $\Rightarrow \mathbf{54.4\,\text{\textbf{s/ep}}}$ ($\mathbf{239.6\,\text{\textbf{ms/step}}}$) & LIBERO Std $76.5\%$; LIBERO-Plus $15.6\%$ ($2{,}000$ demos) \\
OpenVLA-OFT~\cite{kim2025openvlaoft} (Chunked VLA) & Kim et al.~\cite{kim2025openvlaoft}, Sec.~V-D, Tables~I--II; Fei et al.~\cite{fei2025liberoplus} & NVIDIA A100 & $112.0\,\text{ms/chunk}$ ($K{=}8$) $\times (227/8) \Rightarrow \mathbf{3.18\,\text{\textbf{s/ep}}}$ ($\mathbf{14.0\,\text{\textbf{ms/step}}}$) & LIBERO Std $97.1\%$; LIBERO-Plus $69.6\%$ ($2{,}000$ demos) \\
$\pi_0$~\cite{black2024pi0} (Flow-Matching VLA) & Kim et al.~\cite{kim2025openvlaoft}, Sec.~V-B Table~I \& Sec.~VI Table~III (JAX);~\cite{fei2025liberoplus} & NVIDIA A100 & $86.0\,\text{ms/chunk}$ ($K{=}25$) $\times (227/25) \Rightarrow \mathbf{0.78\,\text{\textbf{s/ep}}}$ ($\mathbf{3.44\,\text{\textbf{ms/step}}}$) & LIBERO Std $94.2\%$; LIBERO-Plus $55.9\%$ ($2{,}000$ demos) \\
Diffusion Policy~\cite{chi2023diffusionpolicy} (Chunked Diffusion) & Kim et al.~\cite{kim2025openvlaoft}, Sec.~V-B Table~I \& Sec.~VI Table~III & NVIDIA A100 & $90.0\,\text{ms/chunk}$ ($K{=}24$) $\times (227/24) \Rightarrow \mathbf{0.85\,\text{\textbf{s/ep}}}$ ($\mathbf{3.75\,\text{\textbf{ms/step}}}$) & LIBERO Std $72.4\%$ ($2{,}000$ demos) \\
\midrule
GPT-6 Astra (Cloud EEF-as-Action) & Si et al.~\cite{si2026pyruacoder}, Sec.~1 Fig.~1(b,c) \& Sec.~4.2 p.~11 & Cloud API & $22.3\,\text{s/turn} \times \sim 15$ turns $\Rightarrow \mathbf{\sim 335\,\text{\textbf{s/ep}}}$ ($\sim 1{,}476\,\text{ms/step}$) & LIBERO Std $77.5\%$; LIBERO-PRO $73.1\%$; RoboDojo $22.5\%$ \\
PEAR (Long-CoT RUA) & Si et al.~\cite{si2026pyruacoder}, Fig.~1(a,b), Fig.~5(a,b), Sec.~4.1 p.~10 & RTX~5090 & $12.9\,\text{s/turn}$; $48\text{k}/2{,}850 = 16.8$ turns $\Rightarrow \mathbf{217\,\text{\textbf{s/ep}}}$ LIBERO ($\mathbf{957\,\text{\textbf{ms/step}}}$); $\mathbf{643\,\text{\textbf{s/ep}}}$ Lab ($142\text{k}$ tok); $\mathbf{724\,\text{\textbf{s/ep}}}$ Dojo ($160\text{k}$ tok) & LIBERO Std $74.4\%$; RoboLab-120 $33.3\%$; RoboDojo $2.6\%$ \\
Fast-RUA~\cite{guo2026fastrua} (Post-Trained 27B RUA) & Guo et al.~\cite{guo2026fastrua}, Sec.~4.2 Fig.~5(a,b,d) \& Sec.~5 Fig.~4(b) & Local GPU & $\sim 1.0\,\text{s/turn} \times \sim 11$ turns $\Rightarrow \mathbf{\sim 11.0\,\text{\textbf{s/ep}}}$ LIBERO ($\mathbf{\sim 48.5\,\text{\textbf{ms/step}}}$); $\mathbf{\sim 40\,\text{\textbf{s/ep}}}$ Lab & LIBERO Std $88.76\%$; RoboLab-120 Zero-Shot $50.8\%$ \\
PyRUA-Coder~1.0~\cite{si2026pyruacoder} (27B Code-as-Action RUA) & Si et al.~\cite{si2026pyruacoder}, Fig.~1(a--d), Fig.~5(a,b), Sec.~4.1 p.~10 ($154\,\text{tok/turn}$), Sec.~4.3 & $1 \times$ RTX~4090 ($48\,\text{GB}$) & $0.91\,\text{s/turn}$; $1.7\text{k}/154 = 11.0$ turns $\Rightarrow \mathbf{10.0\,\text{\textbf{s/ep}}}$ LIBERO ($\mathbf{44.3\,\text{\textbf{ms/step}}}$); $\mathbf{42.5\,\text{\textbf{s/ep}}}$ Lab ($7.2\text{k}$ tok); $\mathbf{52.0\,\text{\textbf{s/ep}}}$ Dojo ($8.8\text{k}$ tok) & LIBERO $88.5\%$; LIBERO-PRO $80.6\%$; RoboLab-120 $61.2\%$; RoboDojo $34.1\%$ \\
FlashRUA~\cite{yao2026flashrua} (Queue + 7B Spotter RUA) & Yao et al.~\cite{yao2026flashrua}, Sec.~3.2, Sec.~5.2 p.~15, App.~D p.~23 & $1 \times$ Local GPU (7B) & $\mathbf{700\,\text{\textbf{ms/check}}}$ local Spotter pause over $50\,\text{ms}$ queue ($1.6$ checks/ep; cloud $7.42\,\text{s}$) & Tower of Hanoi \& LIBERO-PRO Spotter preemption ablations \\
StreamRUA~\cite{yao2026streamrua} (Full-Duplex Streaming RUA) & Yao et al.~\cite{yao2026streamrua}, Sec.~4.2 Tables~2, 3A, 4 \& Sec.~4.4 Table~6A & SSE API + Local OSC & $4.36\text{--}5.48$ turns/ep $\Rightarrow \mathbf{\sim 4.8\text{\textbf{--}}5.5\,\text{\textbf{s/ep}}}$ planner ($25.7\text{--}27.1\,\text{s}$ total wall; $290.9\,\text{ms}$ TTFM, $410\,\text{ms}$ ovr.) & LIBERO Std $67.5\%$ (Table~3A); PRO-80 $63.8\%$ (Table~2); pure-RGB Dojo $20.0\%$ ($7.2\,\text{min}$ wall) \\
\midrule
\textbf{Ours ($\pi^* \in \Pi_{\text{local}}$, Offline-Compiled RSI)} & First-hand suite telemetry across $27{,}536$ trials/scenes (Sec.~\ref{sec:ablations}, App.~\ref{app:evolved_primitives}) & $1 \times$ RTX~6000D ($84\,\text{GB}$) / $1 \times$ PRO~6000 ($96\,\text{GB}$) & $\mathbf{< 1.0\,\text{\textbf{ms}}}$ CPU inner tick; $\mathbf{5.01\,\text{\textbf{s/ep}}}$ med.\ LIBERO ($n{=}2\text{k}$, $\mathbf{20.3\,\text{\textbf{ms/step}}}$, 6000D); $\mathbf{6.60\,\text{\textbf{s/ep}}}$ med.\ Dojo ($n{=}6{,}278$, $\mathbf{23.0\,\text{\textbf{ms/step}}}$, PRO~6000); $\mathbf{14.51\,\text{\textbf{s/ep}}}$ mean Lab policy ($n{=}120$, 6000D); $\mathbf{229\text{\textbf{--}}266\,\text{\textbf{ms}}}$ / $4\,\text{s}$ NAVSIM ($n{=}18{,}058$, 6000D) & LIBERO Std $\mathbf{100.0\%}$ (Plus $\mathbf{87.7\%}$, PRO $\mathbf{87.6\%}$); RoboDojo $\mathbf{87.1\%}$; RoboLab-120 $\mathbf{80.08\%}$; NAVSIM $\mathbf{95.84}$ / $\mathbf{56.98}$ ($0$ demos, $0$ cloud calls) \\
\bottomrule
\end{tabular}%
}
\end{table}

\clearpage

\section{Evolved On-Device Policy Anatomy, Case Study, and Evolution Dynamics}
\label{app:policy_anatomy}

\subsection{On-Device Runtime Compute Profile and Emerged Manipulation Primitives}
\label{app:evolved_primitives}
\label{sec:zero_cad_3d_affordance}
\label{sec:expectation_gates_healing}
\label{app:runtime_audit}
\label{app:qwen_interface}

\begin{figure}[!ht]
\centering
\includegraphics[width=0.95\linewidth]{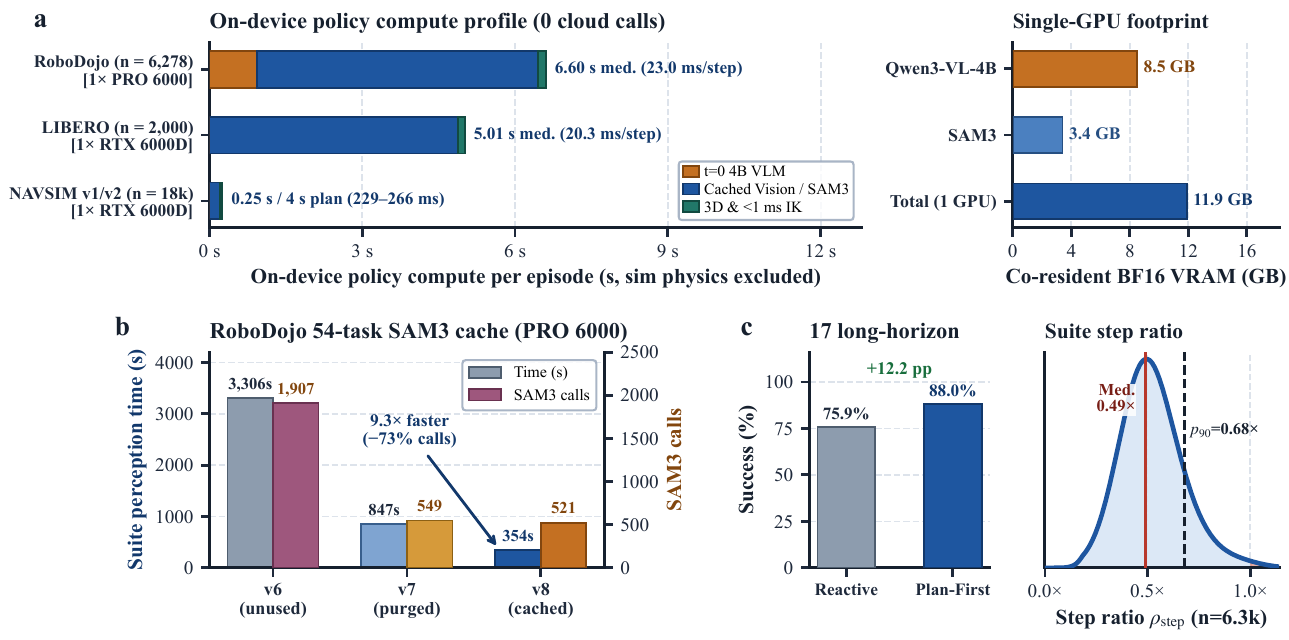}
\vspace{-2pt}
\caption{\textbf{Pure on-device policy compute profile, co-resident single-GPU VRAM, frame-cached perception speedup, and horizon scheduling.} \textbf{a,} Median per-episode on-device policy compute (simulator physics stepping excluded; $0$ runtime cloud calls) across RoboDojo ($6.60\,\text{s/ep}$, $23.0\,\text{ms/step}$ median over $n = 6{,}278$ completed episodes on $1 \times \text{RTX PRO~6000}$), Standard LIBERO ($5.01\,\text{s/ep}$, $20.3\,\text{ms/step}$ median over $n = 2{,}000$ episodes with $0$ runtime VLM calls on $1 \times \text{RTX~6000D}$), and NAVSIM~v1/v2 ($0.25\,\text{s}$ per $4.0\,\text{s}$ plan [$229\text{--}266\,\text{ms}$] over $n = 18{,}058$ scenes on $1 \times \text{RTX~6000D}$), alongside the $11.9\,\text{GB}$ single-GPU BF16 VRAM footprint. \textbf{b,} Suite-wide frame-cached SAM3 speedup across all $54$ RoboDojo tasks ($3{,}306\,\text{s} \to 354\,\text{s}$, $9.3\times$ faster, $-73\%$ calls, matching $354\,\text{s}/54 = 6.56\,\text{s/ep}$ in Panel~a). \textbf{c,} RoboDojo Plan-First scheduling gain across $17$ long-horizon tasks ($75.9\% \to 88.0\%$) and $6{,}300$-episode step-budget ratio ($0.49\times$ median, $p_{90} = 0.68\times$).}
\label{fig:wallclock_efficiency}
\end{figure}

When offline CAD meshes and privileged object poses are sealed behind the runtime sensor firewall, Skill RSI distills a compact library $K_t$ of white-box geometric, grasping, and closed-loop verification subroutines that compose lightweight local perception models with kinematic and motion planners.
Figure~\ref{fig:wallclock_efficiency} summarizes the pure on-device policy compute profile (excluding simulator physics stepping so hardware-independent policy overhead is measured directly), single-GPU BF16 VRAM footprint, frame-cached segmentation speedup, and horizon step-budget efficiency across our primary suites, while Table~\ref{tab:emerged_primitives_summary} categorizes the four functional layers of emerged capabilities in $K_t$.

\begin{table}[!ht]
\centering
\caption{\textbf{Structured taxonomy of emerged on-device manipulation primitives in $\Pi_{\text{local}}$ and the thin hardware safety boundary.} Summarizing reusable mechanisms distilled into $K_t$ without offline CAD models or runtime cloud calls.}
\label{tab:emerged_primitives_summary}
\vspace{2.5pt}
\resizebox{\linewidth}{!}{%
\small
\renewcommand{\arraystretch}{1.14}
\setlength{\tabcolsep}{5.0pt}
\begin{tabular}{@{}>{\raggedright\arraybackslash}p{3.4cm}>{\raggedright\arraybackslash}p{5.8cm}>{\raggedright\arraybackslash}p{5.4cm}>{\raggedright\arraybackslash}p{4.2cm}@{}}
\toprule
\textbf{Runtime Layer} & \textbf{Core Emerged Mechanism in $K_t$} & \textbf{Physical Failure Mode Resolved} & \textbf{Measured Empirical Impact} \\
\midrule
\textbf{1. CAD-Free 3D Point-Cloud Debiasing} &
Depth-gradient silhouette erosion, outlier filtering, 2D XY voxel deduplication, live support-plane fitting, and normal-slice cylinder symmetry completion &
Depth-edge flying pixels pulling centroids toward the camera; foreshortened top-cap bias; occluded back surfaces and specular depth holes &
Lifts valid 3D point-cloud recovery from $0.00\% \to 99.36\%$ (Table~\ref{tab:ablations}) \\
\addlinespace[2.5pt]
\textbf{2. Surface-Contour \& Non-Prehensile Synthesis} &
$2.0\,\text{mm}$ antipodal rim/waist contact snapping, PCA mask splitting for touching twins, non-prehensile tilt-cradle loading for wide objects, and backward place-to-grasp 6-DoF inversion &
Wide objects exceeding gripper span; recessed shelf roof collisions under top-down grasps; linear pulls jamming hinged doors &
$+40.8\,\text{pp}$ on RoboLab-120; $+6.8\,\text{pp}$ on contact-critical RoboDojo tasks \\
\addlinespace[2.5pt]
\textbf{3. Closed-Loop Expectation \& Self-Healing Gates} &
Single $t{=}0$ local VLM semantic parse (zero VLM 3D coordinate guessing), close-range wrist re-centering, test-lift mask-follow check, and contact-guarded zero-drop touchdown &
Viewpoint/initial-state OOD drift; empty-jaw transit after slip; premature open-loop release under control lag; mid-air object drops &
$+41.2\,\text{pp}$ under control delay; $+33.3\,\text{pp}$ on dynamic LIBERO-Pro~2.0 \\
\addlinespace[2.5pt]
\textbf{4. Scheduling \& Hardware Safety Envelope} &
Single-pass \emph{Plan-First} multi-object ordering, dual-arm grip-latching hysteresis, coordinate-frame calibration, joint/workspace limits, and smoothed velocity damping &
Redundant retreats causing horizon timeouts; inactive-arm drops during dual-arm motion; high-force contact penetration crashes &
$+12.2\,\text{pp}$ on long-horizon tasks; $0 / 6{,}300$ physics-solver crashes \\
\bottomrule
\end{tabular}%
}
\end{table}

\paragraph{Role Separation Between Event-Driven Local VLM Parsing and High-Frequency Geometric Control.}
A recurring pitfall of runtime vision-language control is querying an autoregressive model to guess metric 3D coordinates from monocular RGB, solve arithmetic or combinatorial planning in tokens, or block high-frequency servo loops.
Across our manipulation suites, Policy and Skill RSI converged on a strict division of labor for the co-resident local 4B VLM ($8.5\,\text{GB}$ BF16 VRAM, deterministic greedy decoding): (i)~the local VLM is invoked strictly in an event-driven, stateless manner at episode start ($t = 0$) or discrete stage boundaries to decompose raw instructions into open-vocabulary object targets, contact-part cues, or symbol labels; (ii)~the local VLM never emits metric 3D coordinates $[x, y, z]$ or joint commands and never executes inside the $<1\,\text{ms}$ inner kinematic control loop; and (iii)~all metric 3D pose recovery, sub-centimeter mask back-projection, symbolic arithmetic or game search, and closed-loop contact verification execute deterministically in downstream perception and control operators ($K_t$).

\FloatBarrier
\subsection{Concrete Policy Case Study: Fragile Egg-and-Basket Manipulation}
\label{app:egg_basket_case}

\begin{figure}[!ht]
\centering
\includegraphics[width=0.99\linewidth]{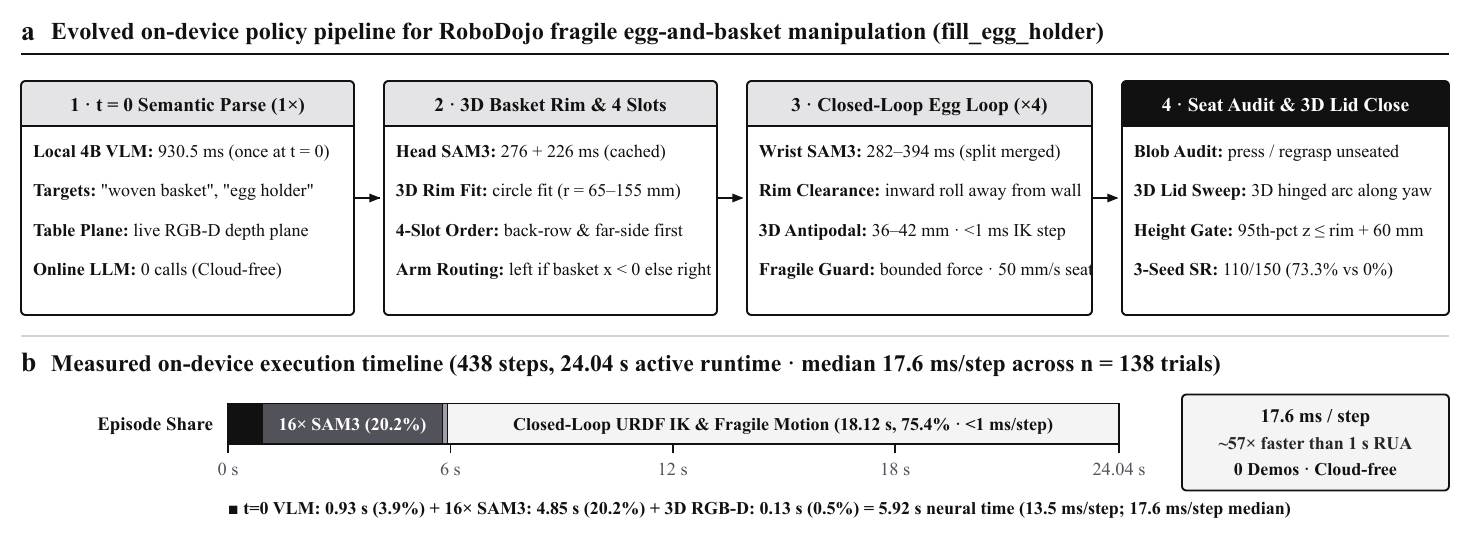}
\vspace{-2pt}
\caption{\textbf{Anatomy and runtime latency of the RSI-evolved egg-and-basket policy (\emph{fill\_egg\_holder}).} \textbf{a,} Four-stage local execution pipeline ($\Pi_{\text{local}}$). \textbf{b,} Measured episode timeline ($13.5\,\text{ms/step}$ on representative trial s1\_l28; $17.6\,\text{ms/step}$ median across $n = 138$ completed trials).}
\label{fig:app_egg_basket}
\end{figure}

To illustrate concretely what an RSI-evolved standalone local policy $\pi^* \in \Pi_{\text{local}}$ looks like at deployment, Figure~\ref{fig:app_egg_basket} inspects the execution pipeline and measured latency breakdown of the converged policy for RoboDojo's fragile egg-packing task (\emph{fill\_egg\_holder}), which extracts four fragile eggs from a cluttered woven basket into the four cavities of an egg carton and closes its hinged lid.
Whereas end-to-end VLA baselines score $0\%$ due to basket-wall collisions, touching-egg segmentation errors, and crushing forces, our offline RSI loop converges with zero demonstration data to $73.33 \pm 5.73\%$ across all $150$ official three-seed trials ($110/138 = 79.7\%$ across completed rollouts) with zero cracked eggs and zero physics-solver crashes.

Rather than querying a generative language model on every control cycle like runtime RUAs~\cite{guo2026fastrua,si2026pyruacoder,yao2026streamrua}, the evolved program compiles task intelligence into four deterministic local stages coupled with lightweight perception tools:
(1)~at $t = 0$, it calibrates the live table plane from overhead 3D depth (zero hardcoded heights) and executes a single local 4B VLM parse ($930.5\,\text{ms}$) to identify open-vocabulary target nouns for the receptacle and source container;
(2)~it queries cached overhead SAM3 ($275.9\,\text{ms} + 225.5\,\text{ms}$) to fit a 3D basket-rim circle ($r \in [65, 155]\,\text{mm}$), localize the four 3D carton cavities, sort target slots back-row and far-side first so placed eggs never block subsequent approaches, and route execution to the nearer arm;
(3)~across the four-egg extraction loop, wrist RGB-D segmentation ($282\text{--}394\,\text{ms}$) splits touching egg masks, rolls rim-adjacent eggs inward away from the basket wall before computing a $36\text{--}42\,\text{mm}$ 3D antipodal grasp, and seats each egg under evolved fragile-object force and speed caps (bounded contact force, slot descent $50\,\text{mm/s}$) while inner URDF IK steps run in $< 1\,\text{ms}$; and
(4)~a 3D point-cloud blob check automatically re-presses or regrasps any askew egg before sweeping the carton lid shut and verifying 95th-percentile point-cloud closure height ($z_{95} \le z_{\text{rim}} + 60\,\text{mm}$).
On representative 4-egg completion trial s1\_l28 ($438$ control steps, $24.04\,\text{s}$ active runtime), total neural inference sums to $5.92\,\text{s}$ ($0.93\,\text{s}$ VLM [$3.9\%$] $+ 4.85\,\text{s}$ across $16$ cached SAM3 calls [$20.2\%$] $+ 0.13\,\text{s}$ 3D RGB-D [$0.5\%$], with $75.4\%$ pure closed-loop motion), corresponding to $13.5\,\text{ms/step}$ ($17.6\,\text{ms/step}$ median across $n = 138$ trials---$52\text{--}57\times$ lower per-decision latency than $910\text{--}1{,}000\,\text{ms/turn}$ local RUAs, with zero runtime cloud calls).

\FloatBarrier
\subsection{Evolutionary Search Dynamics: Early Pruning, Contraction Dips, and Emergence}
\label{app:iteration_examples}
\label{app:rsi_dynamics}

\begin{figure}[!ht]
\centering
\includegraphics[width=0.98\linewidth]{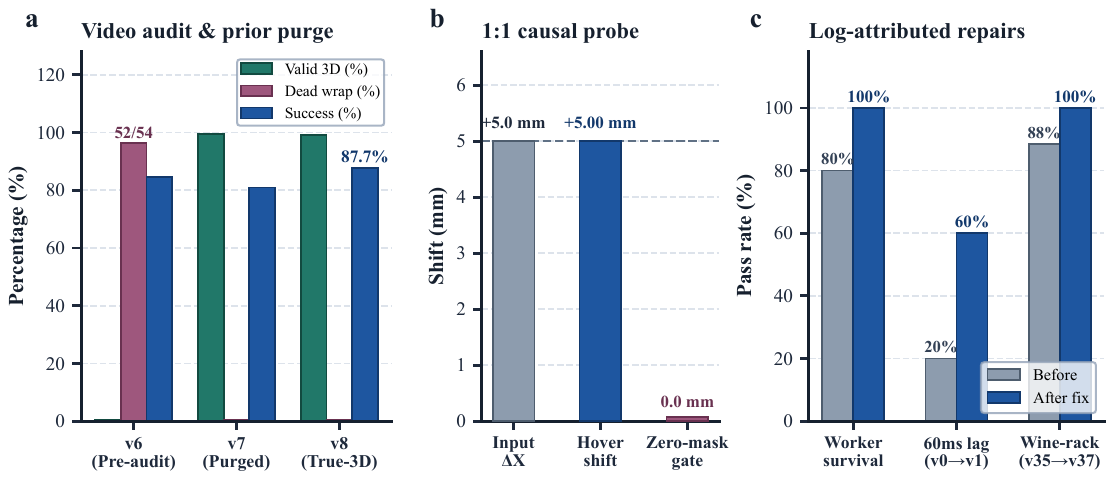}
\vspace{-2pt}
\caption{\textbf{First-hand pruning, self-falsification dip, and capability-emergence diagnostics.} \textbf{a,} Behavioral audit purging $52/54$ unused perception wrappers in RoboDojo (v6 $\to$ v7 contraction dip $\to$ v8 true-3D climb). \textbf{b,} $+5.0\,\text{mm}$ causal sensor-shift replay probe confirming $1{:}1$ geometric coupling ($+5.00\,\text{mm}$ hover shift; $0.0\,\text{mm}$ under zeroed masks). \textbf{c,} Before/after pass rates across log-attributed infrastructure, control-lag, and sloped-cradle repairs.}
\label{fig:app_attribution}
\end{figure}

Unlike smooth gradient descent on static demonstration losses, program-space evolution under \textbf{Algorithm~1} (Section~\ref{sec:population_evolution}) advances through discrete structural hypotheses governed by the hard-gated objective $\mathcal{G}(\pi)$ (Eq.~\ref{eq:hard_gate_contract}), monotonic counterexample contraction $\mathcal{P}^{\text{valid}}(E_{t+1}) \subseteq \mathcal{P}^{\text{valid}}(E_t)$, skill-library distillation $K_t \to K_{t+1}$, and bi-level harness updates $H_t \to H_{t+1}$.
Below we link these formal mechanisms to the evolutionary trajectories in Figure~\ref{fig:three_chronicles}a--d and examine two signature behaviors documented in first-hand experiment logs (Figure~\ref{fig:app_attribution}): (1)~automated early pruning of flawed exploratory branches, and (2)~temporary \emph{contraction dips} that precede genuine \emph{capability emergence}.

\paragraph{1. Automated Early-Branch Pruning ($\mathcal{G}(\pi') \le \mathcal{G}(\pi_p)$ and Meta-RSI Escalation).}
Across our manipulation and driving runs, the three-stage verification funnel rejects $92.5\%$ of candidate mutations prior to full multi-seed evaluation (Figure~\ref{fig:inter_intra_engine}a), eliminating three recurring classes of dead-end branches automatically:
\begin{itemize}[leftmargin=1.4em, itemsep=2.0pt, topsep=2.5pt]
\item \textbf{Runtime-latency dead ends (pruned by $\operatorname{Latency}_{\text{ctrl}}(\pi) \le \Delta t_{\max}$, Eq.~\ref{eq:zero_tax_obj}):}
During pure-language evolution on NVIDIA RoboLab-120 ($209$ active search RTX~6000D GPU-h), an exploratory branch queried the local 4B VLM inside the closed-loop visual-servoing cycle rather than once at $t = 0$.
Cumulative neural blocking exhausted the step budget on multi-stage tasks; the branch was automatically rejected in its isolated snapshot, selecting instead for $t = 0$ JSON compilation and frame-cached SAM3 (cutting 60-episode dev wall-clock from $2{,}033\,\text{s}$ to $1{,}801\,\text{s}$ while lifting 3-seed pass rate from $55.0\%$ to $58.3\%$, which then seeded 10-seed full-benchmark progression from v14 at $67.83\%$ and v15 at $71.00\%$ to v16 at $80.08 \pm 2.24\%$).
\item \textbf{Clean-overfitting and noise-fragile branches (pruned at Stage~2 by piecewise robust fitness $F(\pi)$):}
Greedy mutations frequently inflate clean scores ($J_{\text{clean}}$) by tightening static geometric assumptions that shatter under sensor noise or calibration drift.
On RoboLab-120, branch v7c tightened clean-pose centering to lift clean completion from $55.0\%$ to $65.0\%$, yet collapsed under harsh extrinsics drift ($70.0\% \to 45.0\%$); branch v11f lowered contact-stop force thresholds and triggered lateral kick-out ($30.0\%$ harsh); on LIBERO ($184$ active search RTX~6000D GPU-h), branch v27 widened flat-surface auto-seat tolerance to $68\,\text{mm}$, causing premature mid-air drops ($78.0\% < 91.2\%$ parent v26); and on RoboTwin~2.0 ($90$ active search RTX~6000D GPU-h), branch R3A introduced an unguarded dual-arm handover that regressed randomized accuracy ($80.8\% \to 74.2\%$).
Because $F(\pi)$ shifts $80\%$ of selection weight onto nominal and harsh regimes once clean competence matures (Table~\ref{tab:perturbation_spec}), every clean-overfit fork scored $\mathcal{G}(\pi') < \mathcal{G}(\pi_p)$ and was pruned before Stage~3.
\item \textbf{Shared infrastructure blind spots (sibling stagnation escalating to Meta-RSI $H_t \to H_{t+1}$):}
When multiple sibling branches fail Stage~1 smoke checks on the identical physical symptom, telemetry exposes a shared harness defect rather than a policy flaw.
In RoboDojo Round~1 ($198$ active search RTX PRO~6000 GPU-h), parallel RGB-D branches projected 3D grasp points above the workspace due to an OpenGL camera-axis convention mismatch ($+Y$ up, $-Z$ forward), while early 8-GPU RoboLab-120 runs suffered $20.0\%$ ($12/60$) concurrent output-file contention failures.
Rate-limited Meta-RSI patched the shared camera back-projection convention and isolated per-worker output directories (restoring $80.0\% \to 100.0\%$ worker survival; Figure~\ref{fig:app_attribution}c) under unchanged verifier $V_0$.
\end{itemize}

\paragraph{2. Why Contraction Dips Precede Capability Emergence.}
Whenever a stricter causality gate ($\mathbb{I}[\operatorname{VideoAudit}(\pi)=1]$) or an expanded counterexample distribution ($E_t \subset E_{t+1}$) invalidates a brittle shortcut, contracting admissible program space $\mathcal{P}^{\text{valid}}(E_{t+1}) \subset \mathcal{P}^{\text{valid}}(E_t)$ produces an immediate \emph{contraction dip} before forcing the synthesis of generalizable physical primitives in $K_{t+1}$:
\begin{enumerate}[leftmargin=1.5em, itemsep=2.2pt, topsep=2.5pt]
\item \textbf{Behavioral Self-Falsification Dip $\to$ True-3D Antipodal Grasp Emergence (RoboDojo v6 $\to$ v7 $\to$ v8; Figure~\ref{fig:app_attribution}a,b):}
Checkpoint v6 reached $84.6\%$, yet behavioral video and telemetry auditing revealed that $52/54$ tasks invoked VLM wrappers without consuming their outputs and recovered $0.00\%$ ($0/1{,}907$) valid 3D segmentation coordinates, relying on static pose and color-heuristic fallbacks.
Stripping $100\%$ of static pose priors in v7 caused an honest $-3.7\,\text{pp}$ dip to $80.9\%$ while restoring $99.36\%$ valid 3D point-cloud recovery and $1.00\times$ causal sensor-to-action coupling ($+5.00\,\text{mm}$ hover shift under a $+5.0\,\text{mm}$ object shift; Figure~\ref{fig:app_attribution}b).
Forced to rely purely on live 3D geometry, v8 synthesized 3D surface-contour antipodal contact snapping across all $54$ tasks---rebounding $+6.8\,\text{pp}$ to $87.7\%$ ($17/17 = 100.0\%$ blind holdout) while accelerating perception $9.3\times$ ($3{,}306\,\text{s} \to 354\,\text{s}$).
\item \textbf{$10\times$ Counterexample Expansion Dip $\to$ Contact-Guarded \& Plan-First Emergence (RoboDojo v8 $\to$ v8-10$\times$ $\to$ v11; Figure~\ref{fig:three_chronicles}a):}
Expanding $E_t \to E_{t+1}$ tenfold from $3$ to $30$ perturbed layouts per task ($1{,}620$ episodes) dropped v8 from $87.7\%$ to $75.9\%$ ($-11.8\,\text{pp}$), exposing $26$ step-limit timeouts and $13$ high-force physics-solver failures.
Diagnostic mutations distilled compliant contact-guarded descent and dual-arm grip-latching in v9--v10 ($84.7\%$, $0$ solver crashes), followed in v11 by single-pass \emph{Plan-First} scheduling ($+12.2\,\text{pp}$ on $17$ long-horizon tasks, $87.1\%$ across all $6{,}300$ official episodes).
\item \textbf{Sensor-Firewall Reset Dip $\to$ Closed-Loop Latency Settling \& Sloped-Cradle Emergence (Figure~\ref{fig:app_attribution}c):}
Sealing offline CAD meshes and injecting $60\,\text{ms}$ communication delay reset an $80.3\%$ prototype to $5.9\%$ at seed v0 ($20.0\%$ on RoboLab-120 v0) due to premature open-loop jaw checks during the two-tick lag; counterfactual delay traces immediately drove \emph{motion-onset + two-tick stillness} grip verification in v1 ($+41.2\,\text{pp}$ on RoboDojo, $+40.0\,\text{pp}$ on RoboLab-120).
Near the asymptote on LIBERO, diagnosing cylindrical roll-off on the sloped wine-rack cradle (v35, $88.5\%$) synthesized a $+52^\circ$ pitch-aligned two-rail placement skill, driving Standard LIBERO to $100.0\%$ ($2{,}000/2{,}000$) and scaling to $85.19\%$ across all $24{,}200$ four-suite official episodes (v304).
\end{enumerate}

\FloatBarrier
\subsection{Pre-Registered Protocol for Cross-World Transfer and Experiential Scaling}
\label{app:cross_world_protocol}
\label{app:freeze_factorial}
\label{app:scaling_equations}

While Section~\ref{sec:results} establishes rapid \emph{vertical} scale-up within individual verifiable worlds and method generality across manipulation and autonomous driving, Section~\ref{sec:future_scaling} highlights an open scientific question: whether \emph{horizontal cross-world accumulation} exhibits positive compounding when self-evolved upgrades to the search harness $H^*$ transfer to unseen worlds beyond domain skills $K^*$ alone.
We formalize a two-phase pre-registered protocol to test this hypothesis without target-to-source evaluator leakage:
\begin{enumerate}[leftmargin=1.5em, itemsep=1.8pt, topsep=2.2pt]
\item \textbf{Phase I (Sequential Source Accumulation):} Starting from $(H_0, K_0)$, the system traverses $M$ source worlds $(W^{(1)}, \dots, W^{(M)})$ under locked kernel $V_0$, promoting verified updates $(H_0, K_0) \to (H^*, K^*)$ via Eq.~\eqref{eq:checkpoint_promotion} while logging cumulative verified episodes $n = \sum_{\ell \le t} |E_\ell|$.
\item \textbf{Phase II (Hard Freeze Gate and $2 \times 2$ Factorial Isolation):} Before entering a disjoint held-out target world $W_{\text{tgt}}$, a hard Freeze Gate locks $(H^*, K^*)$ and $V_0$ (disabling Meta-RSI updates and source memory writes). Each target task $q \in W_{\text{tgt}}$ is evaluated under identical simulation budget $B$ across four frozen initializations:
\[
\begin{aligned}
A &= (H_0, K_0)\;\text{(Fresh)}, &\qquad B_{\text{init}} &= (H_0, K^*)\;\text{(Skill-Only)},\\
C &= (H^*, K_0)\;\text{(Method-Only)}, &\qquad D &= (H^*, K^*)\;\text{(Full System)}.
\end{aligned}
\]
\end{enumerate}
Denoting by $U(\cdot)$ the verified target performance after budget $B$, linear contrasts isolate pure method-transfer gain $\Delta_H(K_0)$, pure skill-library gain $\Delta_K(H_0)$, and interaction synergy $\Delta_{HK}$:
\begin{equation}
\Delta_H(K_0) = U(C) - U(A),
\qquad
\Delta_K(H_0) = U(B_{\text{init}}) - U(A),
\qquad
\Delta_{HK} = U(D) - U(C) - U(B_{\text{init}}) + U(A).
\label{eq:factorial_isolation}
\end{equation}
For target competence threshold $\tau \in (0, 1]$ and incumbent policy $\pi_b$ at budget $b \le B$, the budget-to-threshold $B_\tau$ and fractional compute savings $G_\tau$ achieved by $H^*$ are:
\begin{equation}
B_\tau(H, K;\, q) = \min\bigl\{b \le B : J_{\text{dev}}(\pi_b, q) \ge \tau\bigr\},
\qquad
G_\tau(K;\, q) = 1 - \frac{B_\tau(H^*, K;\, q)}{B_\tau(H_0, K;\, q)}.
\label{eq:budget_savings}
\end{equation}
Observing $\Delta_H(K_0) > 0$ and $G_\tau(K_0;\, q) > 0$ when $K_0 = \emptyset$ provides a skill-confound-free test of domain-general Meta-RSI transfer.
Across $D$ source domains with mixture weights $\{w_d\}_{d=1}^{D}$, Shannon effective domain diversity $D_{\text{eff}}$ and expected target residual loss $L_d(n \mid b, D) = 1 - \mathbb{E}_q[J(\pi_b;\, q)]$ follow the saturating power-law hypothesis and two-layer fleet cost amortization across $N$ tasks ($n_q$ deployed episodes each):
\begin{equation}
D_{\text{eff}} = \exp\!\left(-\sum_{d=1}^{D} w_d \log w_d\right),
\qquad
L_d(n \mid b, D) = L_{\infty,d}(D_{\text{eff}}) + A_d\,(n + n_0)^{-\alpha_d},
\label{eq:experiential_scaling}
\end{equation}
\begin{equation}
C_{\text{total}}(N)
= C_{\text{source-meta}}
+ \sum_{q=1}^{N} C_{\text{acquire}}\bigl(q;\, H^*, K^*\bigr)
+ \sum_{q=1}^{N} n_q\, c_{\text{local}}(q).
\label{eq:two_layer_amortization}
\end{equation}

\end{document}